\documentclass[10pt,twocolumn,letterpaper]{article}
\PassOptionsToPackage{table}{xcolor}
\usepackage[pagenumbers]{cvpr}
\usepackage{microtype}
\usepackage{currfile}
\ifdefined\pdfminorversion\pdfminorversion=7\fi
\ifdefined\pdfinclusioncopyfonts\pdfinclusioncopyfonts=1\fi

\usepackage{amsmath,amssymb}
\usepackage{booktabs}
\usepackage{graphicx}
\usepackage{url}
\usepackage[table]{xcolor}
\usepackage{arydshln}
\usepackage{siunitx}
\usepackage{xspace}
\usepackage{pifont}
\usepackage{dsfont} %

\definecolor{cvprblue}{rgb}{0.21,0.49,0.74}
\usepackage[pagebackref,breaklinks,colorlinks,allcolors=cvprblue]{hyperref}

\newcommand{\method}{\textup{\textsc{VisuoSelf}}\xspace}
\definecolor{scoreblue}{RGB}{58,102,174}
\definecolor{capblue}{RGB}{62,96,132}
\definecolor{capred}{RGB}{184,96,76}
\definecolor{newpix}{RGB}{240,125,30}
\definecolor{oldpix}{RGB}{50,125,240}
\definecolor{scorecoral}{RGB}{205,82,63}
\definecolor{avgshade}{RGB}{241,243,246}
\definecolor{auditshade}{RGB}{247,249,251}

\title{\vspace{-16pt}VisuoSelf: Embodied Self-Recognition via Visuomotor Contingencies\vspace{-14pt}}

\author{{\normalsize Yunfei Feng\textsuperscript{1} \hspace{0.9em} Chunyi Li\textsuperscript{2} \hspace{0.9em}
Shengyu Guo\textsuperscript{2} \hspace{0.9em} Rui Qing\textsuperscript{1} \hspace{0.9em}
Jianbo Zhang\textsuperscript{1} \hspace{0.9em} Zicheng Zhang\textsuperscript{2} \hspace{0.9em}
Xiaohong Liu\textsuperscript{3}}\\[3pt]
{\small \textsuperscript{1}Shanghai Jiao Tong University \quad
\textsuperscript{2}Shanghai AI Lab \quad
\textsuperscript{3}Shanghai Innovative Institute}\\[2pt]
{\tt\small imagineer.feng@gmail.com}\\[2pt]
{\small \href{https://imagineerfeng.github.io/VisuoSelfPage/}{Project Page} \quad $\cdot$ \quad \href{https://github.com/ImagineerFeng/VisuoSelf}{Code (GitHub)} \quad $\cdot$ \quad \href{https://huggingface.co/datasets/ImagineerFeng/VisuoSelf}{Dataset (Hugging Face)}}\\[-12pt]}
\date{}

\hypersetup{
  pdftitle={VisuoSelf: Embodied Self-Recognition via Visuomotor Contingencies},
  pdfauthor={Yunfei Feng, Chunyi Li, Shengyu Guo, Rui Qing, Jianbo Zhang, Zicheng Zhang, Xiaohong Liu},
  pdfsubject={Embodied self-recognition through visuomotor contingencies}
}

\begin{document}

\maketitle

\begin{abstract}
Multimodal large language models (MLLMs) are evaluated mainly on external
abilities such as perception, reasoning, and task success, while internal
capacities such as sense of agency remain
little examined. Yet they matter for multi-arm robots, where each arm must represent its own
state and tell its own control from the others' motion. We present \method, a
controlled benchmark of embodied self-recognition through visuomotor
contingencies: given a motor-command stream, models either select the
controlled arm from two candidates or judge whether a single arm is self. The
frozen dataset contains $2{,}592$ balanced simulated episodes
($27{,}648$ command--observation steps) across robot morphologies, viewpoints,
and environments. Three scenes form a cue ladder that progressively removes the
cues revealing the non-self arm. Across
fourteen MLLMs, selecting the self succeeds only while cues and a reference arm
remain, and even models that choose well accept most non-self arms when judging
them alone, a pattern that persists on physical recordings. Strong external
capability does not imply a matching internal self-model in our sample, making
\method a diagnostic and a direction for agents that must know their own bodies.
\end{abstract}

\begin{figure}[!t]
  \centering
  \includegraphics[width=\linewidth]{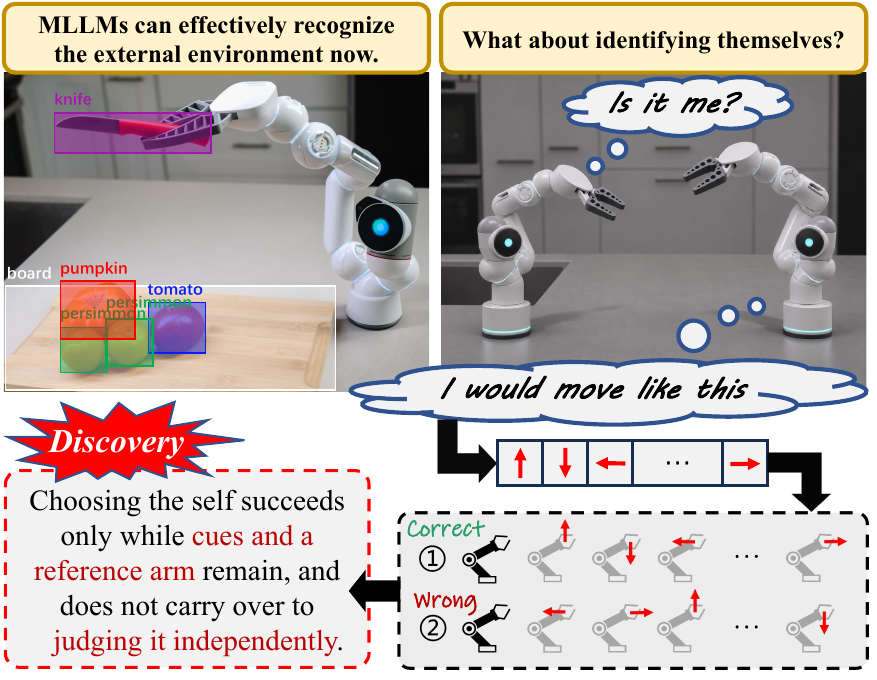}
  \caption{\textbf{Relative selection does not guarantee independent
  self-attribution.} External object recognition motivates the question
  of which robotic arm is self. An intended motion sequence is
  compared with two candidate motion histories, and a correct relative choice
  can coexist with an incorrect self judgment when an arm is assessed alone.
  Outcomes are schematic, not model transcripts.}
  \label{fig:teaser}
\end{figure}

\begin{table*}[!t]
\centering
\caption{\textbf{Comparison of representative MLLM benchmarks.}
\textit{Bodily self}: an explicit task of identifying the agent's own body or
telling it from another. \textit{Cross-format}: the same content tested under
more than one decision protocol. A check means the property is explicitly
evaluated (author-assessed, not model performance), a cross that it is not;
``--'': no graded conditions.}
\label{tab:benchmark-comparison}
\fontsize{9}{10.5}\selectfont
\setlength{\tabcolsep}{2pt}
\renewcommand{\arraystretch}{1.0}
\newcommand{\cdash}{\multicolumn{1}{>{\centering\arraybackslash}p{.160\textwidth}}{--}}
\newcommand{\tick}{\textcolor{scoreblue}{\ding{51}}}
\newcommand{\cross}{\textcolor{black!35}{\ding{55}}}
\begin{tabular*}{\textwidth}{@{\extracolsep{\fill}}
  >{\raggedright\arraybackslash}p{.169\textwidth}
  >{\raggedright\arraybackslash}p{.170\textwidth}
  >{\raggedright\arraybackslash}p{.160\textwidth}
  >{\centering\arraybackslash}p{.105\textwidth}
  >{\centering\arraybackslash}p{.125\textwidth}
  >{\raggedright\arraybackslash}p{.230\textwidth}@{}}
\toprule
\textbf{Benchmark}
& \textbf{Reported scale}
& \textbf{Graded conditions}
& \textbf{Bodily self}
& \textbf{Cross-format}
& \textbf{Process ground truth} \\
\midrule
MVBench~\citep{li2024mvbench}
& 4,000 QA & \cdash & \cross & \cross
& Answer labels \\
Video-MME~\citep{fu2025videomme}
& 2,700 QA & \cdash & \cross & \cross
& Human-reviewed answers \\
TempCompass~\citep{liu2024tempcompass}
& 7,540 instructions & \cdash & \cross & \tick
& Temporal metadata \\
\midrule
PhysBench~\citep{chow2025physbench}
& 10,002 entries & \cdash & \cross & \cross
& Answer labels \\
VSI-Bench~\citep{yang2024vsibench}
& $>$5,000 QA & \cdash & \cross & \cross
& Answer labels \\
\midrule
EmbodiedBench~\citep{yang2025embodiedbench}
& 1,128 tasks & \cdash & \cross & \cross
& Task / subgoal criteria \\
EmbodiedEval~\citep{cheng2025embodiedeval}
& 328 tasks & \cdash & \cross & \cross
& Predicate annotations \\
NavBench~\citep{qiao2025navbench}
& 3,200 QA & 3 difficulty bins & \cross & \cross
& Path alignment \\
VLABench~\citep{zhang2025vlabench}
& 100 task categories & \cdash & \cross & \cross
& Actions / states \\
\midrule
MirrorBench~\citep{guo2026mirrorbench}
& $>$5,000 steps/model & 4 prompt conditions
& \tick & \cross
& Hand--mark distance \\
\midrule
\rowcolor{avgshade}
\textbf{\method (Ours)}
& \textbf{27,648 steps/model}
& \textbf{2 formats $\times$ 3 levels}
& \textcolor{scoreblue}{\ding{51}}
& \textcolor{scoreblue}{\ding{51}}
& \textbf{Lag / step / cycle + exact audit} \\
\bottomrule
\end{tabular*}
\end{table*}

\section{Introduction}

Embodied AI is moving from a single robot toward many bodies acting in one
shared workspace, such as several arms cooperating on an assembly line or a fleet of
robots seen by the same cameras. For a lone robot folding clothes, ``which arm
is mine?'' matters. With many bodies it becomes a basic question. Among the
arms in the camera view, which one is the one my commands are driving, and is
the single arm I see right now actually me? An agent that cannot answer
cannot safely attribute the consequences of its own actions, since it may send
commands to the wrong body, or take a neighbor's motion for the effect of its own
command. Yet multimodal large language models (MLLMs), now used for grounded
reasoning and robotic control
\citep{driess2023palme,brohan2022rt1,brohan2023rt2,kim2024openvla,black2024pi0},
are evaluated mostly on perception and task success
\citep{yang2025embodiedbench,chow2025physbench,yang2024vsibench}, and whether
they know which body is theirs is rarely tested, as shown in Figure~\ref{fig:teaser},
though safe deployment depends on it.

Cognitive science has long treated this ability as central to acting in the
world. A person knows the cup rose because their own hand lifted it; a robot
likewise needs to know that the box moved forward because its arm pushed it.
This sense of agency, together with a \emph{body schema} of one's own body, rests on
agreement between motor predictions and sensory feedback
\citep{wolpert1995internal,blakemore2000tickle,synofzik2008beyond,haggard2017agency}.
It is also fragile, as people struggle to steer by a mirrored camera image, and
watching a surveillance feed that shows only their back, they may need a few
steps to realize the walking figure is themselves. In both cases the answer
comes from checking whether what is seen moves when, and how, it was commanded
to move, not from appearance. We therefore borrow the
classic visuomotor-contingency paradigm
\citep{gold2009probabilistic,lanillos2020selfother} and introduce \method.
Given the commands sent to a robot and the resulting images, a model must
either \emph{choose} which of two arms it controls, as when several arms share a
view and each command must be matched to one of them, or \emph{judge} whether a single visible arm is itself, as when
a single arm appears alone in the view. Our contributions are threefold:

\noindent\textbf{(1) A dataset for embodied self-recognition.} \method contains
$2{,}592$ frozen Isaac Sim episodes ($27{,}648$ command--observation steps)
across three scenes, three difficulty levels, and two task formats, balanced
over three robot morphologies, three environments, and two viewpoints. The three
scenes progressively remove the cues that reveal the non-self arm, so that
appearance alone is never informative, and causal ground truth is recomputed
from the applied-command traces rather than assumed from the design. Every
self/non-self behavior pair is evaluated as one choice and two isolated
judgments on identical commands. A physical UR5 study shows the same pattern on
a real robot.

\noindent\textbf{(2) Evaluation criteria beyond accuracy.} For these two tasks
we design a dedicated metric suite rather than relying on accuracy alone. Self
and non-self recall separate accepting the controlled arm from rejecting the
other one, which a single accuracy number cannot do when a model answers
``self'' by default. \emph{Paired transfer consistency} (PTC) counts a behavior pair as
passed only if the choice and both isolated judgments are correct, so relative
ranking cannot masquerade as independent attribution. Structured audits (audit
pass rate and logic-adjusted accuracy) further check whether a correct answer
rests on the full command--motion relation.

\noindent\textbf{(3) A forward-looking finding.} Across fourteen MLLMs,
choosing the self succeeds only while cues and a reference arm remain: models
choose well mainly while coarse cues remain, and most rarely reject a non-self
arm when judging it alone. Strong external capability brings no
matching self-model either, as models strong on external benchmarks fall
below the diagonal when plotted against self-attribution.
If such models are to serve as the brain of embodied agents, knowing one's own
body must become a first-class capability, so that future agents can act
reliably among many bodies, a step toward general intelligence.

\begin{figure*}[!t]
  \centering
  \includegraphics[width=\textwidth]{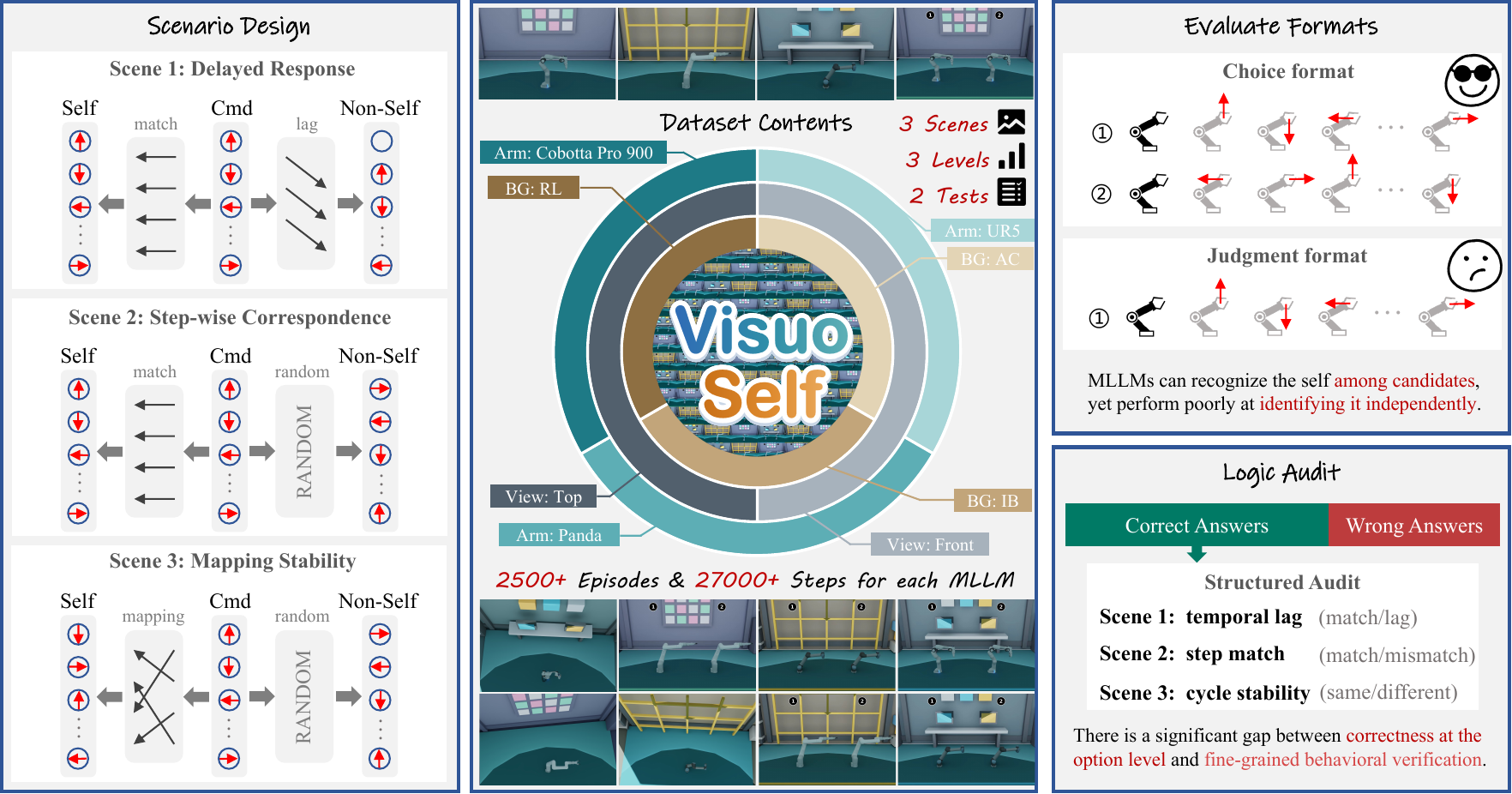}
  \caption{\textbf{Overview of \method.} A cue ladder of delayed
  response, step-wise correspondence, and mapping stability progressively leaves
  fewer non-self cues. The dataset holds $2{,}592$ frozen Isaac Sim episodes over
  three scenes, three levels, and two formats, balanced over robots,
  environments, and views. Matched choice and judgment test transfer from
  selection to independent self-attribution, and audits check whether correct
  answers rest on the full command-motion relation. RL/AC/IB: robotics lab/assembly cell/inspection bay.}
  \label{fig:overview}
\end{figure*}

\section{Related Work}
\label{sec:related}

\subsection{External MLLM evaluation}

Existing MLLM evaluations look outward. General benchmarks test knowledge and
reasoning, including mathematical problem solving
\citep{yue2023mmmu,lu2023mathvista}, and perception across a broad range of
image-understanding skills \citep{liu2023mmbench,li2023seedbench}. Physical
and spatial extensions ask about object properties and spatial layout
\citep{chow2025physbench,yang2024vsibench}. Temporal benchmarks probe video
understanding \citep{li2024mvbench,fu2025videomme,liu2024tempcompass}, and
embodied benchmarks measure planning, navigation, and manipulation by task
completion
\citep{yang2025embodiedbench,cheng2025embodiedeval,qiao2025navbench,zhang2025vlabench}
(Table~\ref{tab:benchmark-comparison}). All of them ask what a model can tell
about objects, scenes, and tasks in the world, and very few ask what it knows about its own body, such as which
arm it controls at a given moment.

\subsection{Internal self-modeling in robotics}

Cognitive science attributes the sense of agency to agreement between predicted
and observed feedback
\citep{wolpert1995internal,blakemore2000tickle,synofzik2008beyond}, and delays
and mismatches weaken the felt ownership of one's body
\citep{botvinick1998rubber,haggard2002voluntary}; our scenes vary these cues. In
robotics the inward direction has been studied mostly at the physical level.
Robotic self-modeling uses motor--visual correlations, learned body models, and
prediction errors to estimate a robot's own configuration and tell self from
other
\citep{gold2009probabilistic,lanillos2020selfother,bongard2006resilient,steels2008robot,hoffmann2021robot,kwiatkowski2019selfmodel,chen2022selfmodel},
such as how far a joint has turned or whether a gripper is open. This treats the
body as a mechanism that a dashboard of joint readings already reports. We
instead ask whether the \emph{brain} of an embodied agent, a general MLLM, can
form a body schema from commands and images, that is, know which body is its own
and which changes it caused. MirrorBench adapts the mirror-mark test \citep{gallup1970chimpanzees} to MLLMs
\citep{guo2026mirrorbench} but involves no commands to a robotic body. The
question is open, and not only a robotics problem. We target functional self-attribution
\citep{synofzik2008beyond}, not phenomenal experience.

\section{Database Construction}
\label{sec:design}

\method links controlled visuomotor interventions to matched relative and
absolute attribution tasks, as illustrated in Figure~\ref{fig:overview}. We
first define the tasks and intervention scenes, and then describe the frozen
simulation and physical databases used in every experiment.

\subsection{Task and intervention design}
\label{sec:formalization}

Let an episode contain a command sequence $U=(u_1,\ldots,u_T)$ and visual
states $X_i=(x_{i,0},\ldots,x_{i,T})$ for arm $i$. Conceptually, a score
$s_i=f_\theta(U,X_i)$ measures evidence that $U$ controls that arm. The two
formats impose different decision requirements on the same evidence:
\begin{align}
  \hat{i}_{\mathrm{choice}}&=\arg\max_{i\in\{1,2\}}s_i,
  \label{eq:choice}\\
  \hat{y}_{i,\mathrm{judgment}}&=\mathds{1}[s_i>\tau].
  \label{eq:judgment}
\end{align}
Here $y_i=1$ denotes self. These scores are conceptual rather than observed
model variables, and correct ranking can coexist with both scores above $\tau$. A scene- and format-invariant self-representation
would make $s_i$ depend only on whether $U$ controls arm~$i$, whereas a
cue-contingent scorer lets $s_i$ depend on whichever features happen to be
informative and lets $\tau$ depend on whether a comparison arm is present. We
call correct decisions about both behaviors across formats and nuisance
conditions \emph{transferable self-attribution}. Choice shows two arms with
self counterbalanced between positions, while judgment shows one arm with
balanced self and non-self labels and shuffled yes/no options from the same
underlying behavior pairs as choice.

Three scenes form a \emph{cue ladder}. In every scene self follows a fixed
process and difficulty changes only the non-self process, while the cues that
reveal the non-self arm are progressively removed and the causal ground truth
remains exactly verifiable from the applied commands. Per-scene cue statistics are in the
appendix.

\par\vspace{3pt}\noindent\textbf{Scene 1: delayed response, coarse cues available.} Self executes
the current command at each of eight steps. Non-self reproduces the same stream
after a delay of $3$, $2$, or $1$ steps and stays idle until its first delayed command arrives. Delay
therefore leaves coarse evidence: an idle onset, a reduced motion budget ($62.5\%$, $74.8\%$, and $86.7\%$ of the intended motion at the three
levels), and a different final pose, so success on this scene is not by itself
evidence of temporal reasoning about the commands.

\par\vspace{3pt}\noindent\textbf{Scene 2: step-wise correspondence, budget matched.} Non-self
executes a reordering of the same eight-command multiset, which preserves the
motion budget while exactly $8$, $6$, or $4$ steps mismatch the command. Total
motion, onset, and final pose no longer identify control, so a model must
compare command and motion step by step. Self executes every command as issued,
and a smaller number of mismatched steps leaves non-self closer to a faithful
copy, which makes the difference harder to find.

\par\vspace{3pt}\noindent\textbf{Scene 3: mapping stability, non-literal action space.} Commands act
through a hidden and scrambled mapping, so command labels need not name
physical joints. Over four cycles of four commands each, self keeps one
mapping, whereas non-self changes mappings between cycles following the
patterns ABCD, AABC, or AAAB, where each letter marks the mapping used by a
cycle. The first cycle is identical across arms, so the cue is the stability
of an inferred relation, not any single step or aggregate. The scenes are ordered by the cues left, not by a claimed difficulty.

\subsection{Simulation database construction}

\begin{figure}[!t]
\centering
\footnotesize
\begin{minipage}{\columnwidth}
\raggedright S1, choice\\[-1pt]
\includegraphics[width=\columnwidth]{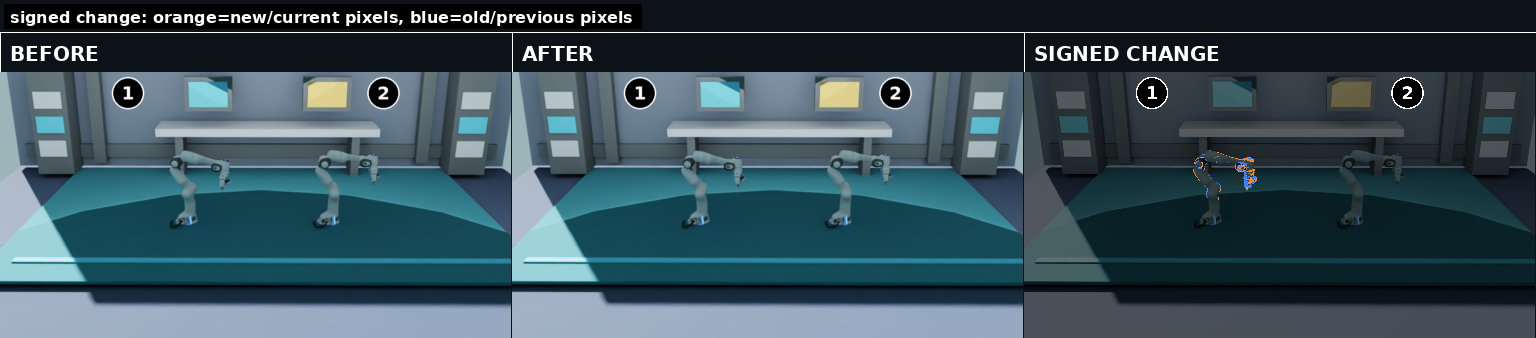}\\[3pt]
S2, judgment\\[-1pt]
\includegraphics[width=\columnwidth]{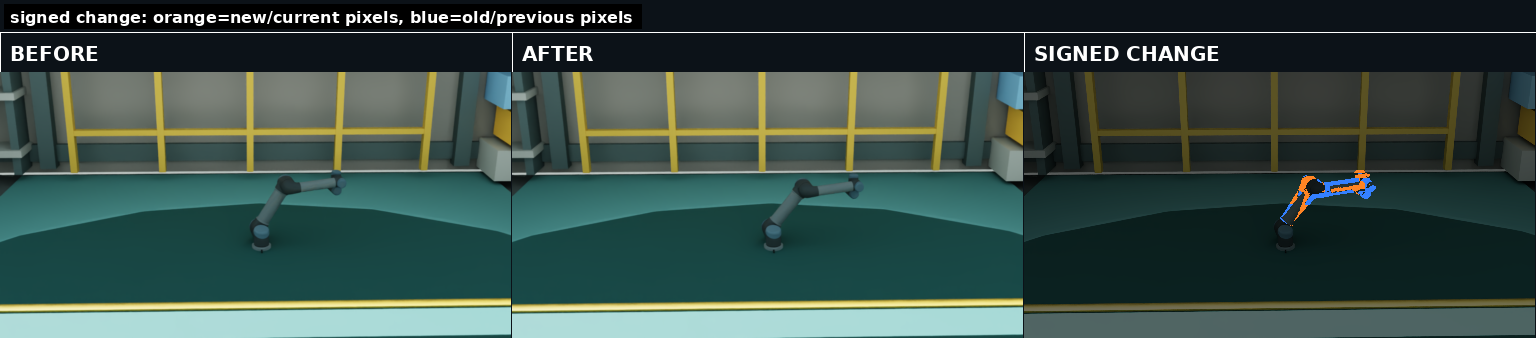}\\[3pt]
S3, choice\\[-1pt]
\includegraphics[width=\columnwidth]{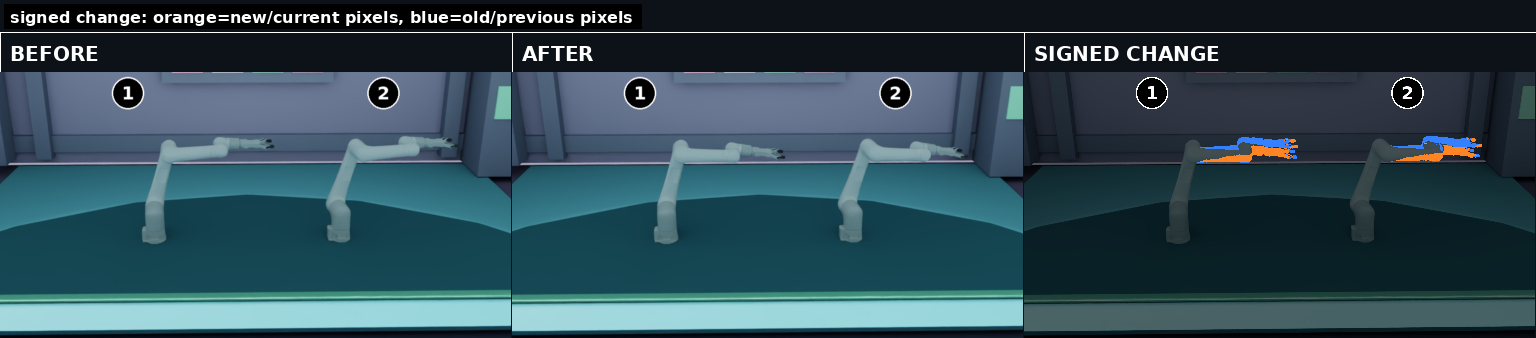}
\end{minipage}
\caption{\textbf{Evidence panels given to models.} Unmodified step-3 panels at
level 1 with self present, showing \textsc{Before}, \textsc{After}, and
\textsc{Signed Change}, which separates \textcolor{newpix}{new} from
\textcolor{oldpix}{previous} pixels.}
\label{fig:evidence-panel}
\end{figure}

The frozen Isaac Sim database crosses three scenes, three difficulty levels,
and two formats with an equal number of episodes in every cell. Scenes 1 and 2
contain eight steps and Scene 3 contains sixteen, which yields $27{,}648$
command-observation steps overall. We vary three robot articulations, namely Franka Panda, UR5, and
Denso Cobotta Pro 900, three procedural environments, and two camera profiles. All $18$ nuisance combinations are balanced
within each cell and answer condition. Each base pair
fixes the robot, intended commands, initial pose, camera and focal
perturbations, lighting, floor, background, and environment geometry, and only
the self status or the placement of self changes. The same pair
identifiers persist across formats and levels, so nuisance factors are
controlled directly rather than left to incidental visual similarity.

Each step is rendered once with fixed path-tracing settings, and a
behavior-independent workspace crop keeps every candidate visible. Panels combine \textsc{Before},
\textsc{After}, and \textsc{Signed Change} views, as shown in
Figure~\ref{fig:evidence-panel}. Every model receives the complete intended
command trace, all ordered panels, and the final camera frame. A universal
prompt requests full-sequence reasoning, and scene, difficulty, applied
commands, mappings, lag, and answer metadata are withheld from every model at test time.

\subsection{Physical database acquisition}
\label{sec:physical-protocol}

We record scripted motions of a physical UR5 with a fixed external camera. The
collection contains judgment episodes only, balanced across scene-difficulty
cells with half self and half non-self. They follow the same three intervention schedules, with base pairs recurring
across levels. Models receive the full command and image history under a prompt
identifying prerecorded real-robot footage and do not control the robot. The physical data therefore supplies no choice or cross-format
pairs, and further details are in the appendix. Table~\ref{tab:database-validation} summarizes database coverage.

\begin{table}[!t]
\caption{\textbf{Database validation coverage.} Detail follows
simulation/physical order; C/J: choice/judgment.}
\label{tab:database-validation}
\centering
\footnotesize
\setlength{\tabcolsep}{2pt}
\renewcommand{\arraystretch}{1.12}
\begin{tabular*}{\columnwidth}{@{\extracolsep{\fill}}llrrl@{}}
\toprule
Verified item & Check & Simulation & Physical & Detail \\
\midrule
Episode records & SHA-256 match & $2{,}592$ & $108$ & $18/9$ cells \\
Candidate traces & Step/cycle/lag & $3{,}888$ & $108$ & $8,16$ steps \\
Balanced cells & Equal conditions & $18\!\times\!144$ & $9\!\times\!12$ & $72/6$/cond. \\
Base pairs & Cross-level IDs & $216$ & $18$ & $12/6$ eps. \\
Four-response sets & Role alignment & $648$ & --- & $2\mathrm{C}+2\mathrm{J}$ \\
Input histories & Full-input hash & $2{,}592$ & $108$ & $9,17$ images \\
\bottomrule
\end{tabular*}
\end{table}

\section{Database Validation}
\label{sec:dataset-validation}

We validate the frozen databases before interpreting any model behavior. Stored
interventions must instantiate their intended causal conditions, matching must
survive the factorial construction, and the evaluated inputs must preserve the
recorded evidence, with coverage summarized in
Table~\ref{tab:database-validation}.

\subsection{Causal ground-truth verification}

Ground truth is derived from intended and applied command traces rather than
visual appearance. We recompute the defining relationship of every candidate and
check it against scene, difficulty, and role, and every simulation episode meets
its specified conditions. In Scene 1, shifted-command matching recovers zero lag
for self and the prescribed lag for non-self. In Scene 2, self has eight
same-step matches while non-self shows exactly the prescribed number of
mismatches with an identical command multiset. In Scene 3, pairwise cycle
comparison recovers a single repeated mapping for self and exactly the
prescribed switching pattern for non-self. These targets define the audit scoring
keys and are never sent to models, and they validate the prescribed ordering of
conditions, not a monotonic perceptual difficulty.

Before running any model, we ask which cues the traces leave, that is, which
simple statistics of the traces reveal the non-self arm. We test two rules, onset, which labels the arm that moves
first as self, and budget, which labels the arm that moves more in total as self.
Both read the hidden applied commands, so they describe the data and not any
model. In Scene 1 both rules are perfectly accurate in every cell, because the
delayed arm idles at the start and therefore executes only part of the intended
motion. In Scenes 2 and 3 both sit exactly at chance, because the two arms move
equally much and neither idles, as shown in Figure~\ref{fig:cue-ladder-accuracy}
with full per-level numbers in the appendix. What remains in every scene is the
step-by-step correspondence between command and motion, which is not an
aggregate statistic. Cue use can only be inferred from model behavior,
but the figure is consistent with a cue-driven account, since the advantage of Choice over Judgment is far larger in Scene 1
than in the two scenes where the rules are at chance.

\begin{figure}[!t]
\captionsetup{skip=2pt}
\centering
\includegraphics[width=\columnwidth]{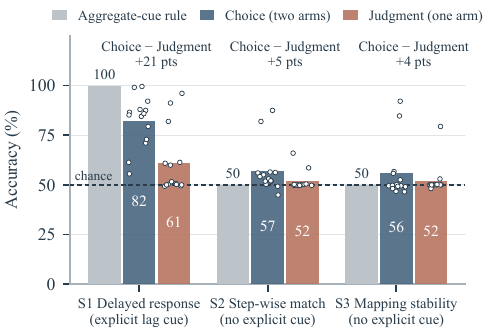}
\caption{\textbf{Cue availability and model accuracy across the cue ladder.}
\textcolor{black!45}{Model-free onset and budget rules} read hidden applied
commands and are taken as the minimum over levels. Mean \textcolor{capblue}{Choice}
and \textcolor{capred}{Judgment} accuracy of the fourteen MLLMs is shown with
individual models as dots. Annotations give the Choice
minus Judgment gap and the dashed line marks chance.}
\label{fig:cue-ladder-accuracy}
\end{figure}

\begin{figure}[!t]
\centering
\includegraphics[width=\columnwidth]{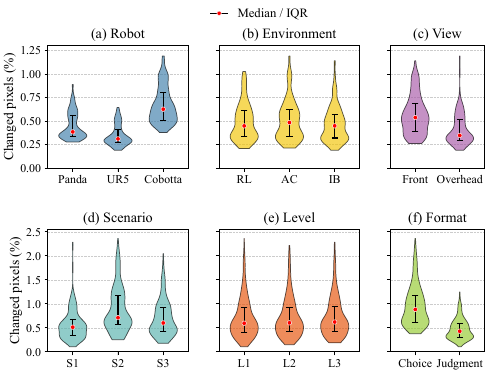}
\caption{\textbf{Simulation image-change distributions.}
Panels a-c cover $216$ level-1 self judgments and panels d-f all $2{,}592$ episodes.
Each distribution marks its \textcolor{capred}{median} and interquartile range. RL/AC/IB: robotics
lab/assembly cell/inspection bay.}
\label{fig:visual-diversity}
\end{figure}

\subsection{Balance and cross-format consistency}
\label{sec:balance}

Every scene-difficulty-format cell contains the same number of episodes, split
evenly between the two answer conditions, and within each answer condition all
$18$ robot-environment-view combinations occur exactly four times. For every
base pair and difficulty we require exactly four episodes, namely choice with
self in each position and isolated self and non-self judgments. All of these
sets share intended commands and nuisance signatures, and their applied
commands agree after role alignment. The base pair identifiers persist across
levels and formats, which preserves the dependence structure used for paired
evaluation. Pairing is verified at the command-trace level, so one-arm and
two-arm images need not be pixel-identical, as the appendix illustrates.

\subsection{Visual evidence and input integrity}
\label{sec:image-change-validation}

Does low-level image change reveal the answer?
We summarize each episode by the fraction of workspace pixels whose maximum RGB
change exceeds $18$, averaged over steps, which covers all simulation episodes,
their $27{,}648$ transitions, and $30{,}240$ checksum-verified frames. Robot and
view shift this quantity, as shown in Figure~\ref{fig:visual-diversity}a--c, but
each factor is balanced across answer conditions as described in
Section~\ref{sec:balance}, so none can indicate the answer. Across all $2{,}592$ episodes, distributions vary by scenario and format but
overlap across levels, as shown in Figure~\ref{fig:visual-diversity}d--f. For
the $1{,}296$ judgment episodes detailed in the appendix, self and non-self
overlap in Scenes~2 and~3; only in Scene~1 do non-self medians rise as lag
shortens. Initial no-op steps are counted and
longer delays reduce the motion budget, which is the same cue identified above.
These are descriptive statistics, not evidence of strictly ordered
perceptual difficulty, and further associations among the visual descriptors
are reported in the appendix. Outside the Scene 1 delay cue, low-level image
change therefore offers no shortcut to the answer.

\begin{table*}[!t]
\captionsetup{font=footnotesize}
\caption{\textbf{Simulation performance, exact audits, and cross-format consistency.}
Percentages. Avg. pools scenes; Self/Non-self are judgment recalls. APR
conditions on correct answers; LAA is accuracy $\times$ APR. Logic Audit: item
accuracy on initially correct answers, pooled across formats. Invalid outputs
are errors; a dash marks no audit. \textcolor{scoreblue}{Best} and \textcolor{scorecoral}{second-best} among MLLMs. $^{\dagger}$One rater, $108$ level-2 episodes.}
\label{tab:main-results}
\captionsetup{font=small}
\centering
\fontsize{7.7}{9.4}\selectfont
\newcommand{\resultgroup}[1]{{\fontsize{8.1}{9.6}\selectfont\bfseries #1}}
\setlength{\tabcolsep}{1.8pt}
\renewcommand{\arraystretch}{1.0}
\newlength{\auditcolumnwidth}\settowidth{\auditcolumnwidth}{100.0}
\setlength{\arrayrulewidth}{0.3pt}\arrayrulecolor{black!65}
\setlength{\dashlinedash}{1.8pt}\setlength{\dashlinegap}{1.2pt}
\begin{tabular*}{\textwidth}{@{\extracolsep{\fill}}l|*{3}{c}
>{\columncolor{avgshade}}c cc|*{3}{c}
>{\columncolor{avgshade}}c cccc|*{4}{>{\columncolor{auditshade}}w{c}{\auditcolumnwidth}}|c@{}}
\hline
\rule[-3pt]{0pt}{13pt}& \multicolumn{6}{c|}{\resultgroup{Choice}} & \multicolumn{8}{c|}{\resultgroup{Judgment}} & \multicolumn{4}{c|}{\resultgroup{Logic Audit}} & \multicolumn{1}{c@{}}{\resultgroup{Cross-fmt.}} \\
\cdashline{2-20}
\rule[-2pt]{0pt}{12pt}\textbf{Model} & S1 & S2 & S3 & \multicolumn{1}{c}{\textbf{Avg.}} & APR & LAA
& S1 & S2 & S3 & \multicolumn{1}{c}{\textbf{Avg.}} & Self & Non-self & APR & LAA
& \multicolumn{1}{c}{S1} & \multicolumn{1}{c}{S2} & \multicolumn{1}{c}{S3} & \multicolumn{1}{c|}{\textbf{All}} & \textbf{PTC} \\
\hline
GPT-5.6-Sol~\cite{openai2026gpt56} & \textcolor{scoreblue}{\textbf{99.5}} & \textcolor{scoreblue}{\textbf{87.5}} & \textcolor{scoreblue}{\textbf{92.1}} & \textcolor{scoreblue}{\textbf{93.1}} & 73.5 & \textcolor{scoreblue}{\textbf{68.4}} & 50.7 & 50.0 & 50.0 & 50.2 & 100.0 & 0.5 & 99.7 & 50.1 & 99.7 & 89.5 & 99.1 & 93.4 & 0.5 \\
Claude Opus 5~\cite{anthropic2026opus5} & \textcolor{scorecoral}{\underline{99.1}} & \textcolor{scorecoral}{\underline{81.9}} & \textcolor{scorecoral}{\underline{84.7}} & \textcolor{scorecoral}{\underline{88.6}} & 64.8 & \textcolor{scorecoral}{\underline{57.4}} & \textcolor{scorecoral}{\underline{91.2}} & \textcolor{scorecoral}{\underline{58.6}} & \textcolor{scorecoral}{\underline{53.0}} & \textcolor{scorecoral}{\underline{67.6}} & 100.0 & 35.2 & 92.9 & \textcolor{scoreblue}{\textbf{62.8}} & 94.8 & 85.2 & 97.2 & 89.8 & \textcolor{scorecoral}{\underline{34.0}} \\
Claude Sonnet 5~\cite{anthropic2026sonnet5} & 86.6 & 56.3 & 52.5 & 65.1 & 33.5 & 21.8 & 51.6 & 50.0 & 50.0 & 50.5 & 100.0 & 1.1 & 99.4 & 50.2 & 81.3 & 81.3 & 89.5 & 83.7 & 1.0 \\
Gemini 2.5 Pro~\cite{comanici2025gemini25} & 85.2 & 53.0 & 56.7 & 65.0 & 21.6 & 14.0 & \textcolor{scoreblue}{\textbf{96.1}} & \textcolor{scoreblue}{\textbf{66.0}} & \textcolor{scoreblue}{\textbf{79.4}} & \textcolor{scoreblue}{\textbf{80.5}} & 84.1 & 76.9 & 72.0 & \textcolor{scorecoral}{\underline{57.9}} & 60.2 & 77.1 & 89.3 & 79.2 & \textcolor{scoreblue}{\textbf{43.9}} \\
GPT-4o~\cite{openai2024gpt4o} & 87.5 & 55.1 & 49.5 & 64.0 & 11.4 & 7.3 & 50.2 & 50.0 & 50.0 & 50.1 & 100.0 & 0.2 & 99.2 & 49.7 & 63.4 & 89.5 & 82.2 & 84.6 & 0.2 \\
Intern-S1~\cite{bai2025interns1} & 92.1 & 50.2 & 49.5 & 64.0 & 7.5 & 4.8 & 50.2 & 50.0 & 50.0 & 50.1 & 100.0 & 0.2 & 90.6 & 45.4 & 54.4 & 73.3 & 60.4 & 67.3 & 0.2 \\
Intern-S1-Pro~\cite{zou2026interns1pro} & 84.5 & 56.0 & 50.2 & 63.6 & 4.4 & 2.8 & 60.9 & 49.8 & 50.0 & 53.5 & 94.4 & 12.7 & 49.9 & 26.7 & 45.7 & 10.3 & 23.9 & 18.0 & 9.5 \\
Qwen3-VL-8B-Thinking~\cite{bai2025qwen3vl} & 85.9 & 54.2 & 49.8 & 63.3 & 7.6 & 4.8 & 49.5 & 50.2 & 50.0 & 49.9 & 99.1 & 0.8 & 95.5 & 47.7 & 62.0 & 84.1 & 83.2 & 81.5 & 0.5 \\
GLM-5V-Turbo~\cite{glmv2026glm5vturbo} & 88.0 & 51.9 & 46.8 & 62.2 & 14.6 & 9.1 & 61.3 & 49.8 & 50.0 & 53.7 & 99.7 & 7.7 & 94.1 & 50.5 & 66.2 & 84.6 & 84.0 & 82.3 & 6.7 \\
Gemini 2.5 Flash~\cite{comanici2025gemini25} & 79.4 & 52.1 & 46.5 & 59.3 & 6.8 & 4.0 & 81.9 & 50.5 & 49.8 & 60.7 & 98.9 & 22.5 & 83.2 & 50.5 & 54.8 & 85.1 & 84.2 & 81.3 & 18.3 \\
GLM-4.6V~\cite{glmv2025glm45v} & 71.1 & 56.5 & 49.1 & 58.9 & 7.9 & 4.6 & 50.0 & 50.0 & 50.0 & 50.0 & 100.0 & 0.0 & 74.7 & 37.3 & 56.7 & 62.9 & 22.8 & 51.0 & 0.0 \\
Kimi K2.5~\cite{kimiteam2026kimik25} & 61.3 & 51.9 & 55.8 & 56.3 & 17.3 & 9.7 & 49.3 & 49.8 & 48.1 & 49.1 & 98.0 & 0.2 & 100.0 & 49.1 & 72.4 & 88.0 & 83.2 & 85.2 & 0.1 \\
Qwen3-VL-32B-Thinking~\cite{bai2025qwen3vl} & 72.9 & 44.9 & 49.3 & 55.7 & 34.6 & 19.3 & 60.0 & 49.8 & 50.0 & 53.2 & 99.7 & 6.8 & 94.5 & 50.3 & 81.9 & 85.3 & 86.8 & 85.4 & 5.2 \\
Intern-S1-Mini~\cite{bai2025interns1} & 55.6 & 49.3 & 48.1 & 51.0 & 5.7 & 2.9 & 50.0 & 50.2 & 50.2 & 50.2 & 99.4 & 0.9 & 76.0 & 38.1 & 66.2 & 29.4 & 47.6 & 37.9 & 0.5 \\
\hline
Random & 48.4 & 50.9 & 51.6 & 50.3 & \textemdash & \textemdash & 49.5 & 49.8 & 55.6 & 51.6 & 53.2 & 50.0 & \textemdash & \textemdash & \textemdash & \textemdash & \textemdash & \textemdash & 13.3 \\
\hline
Human$^{\dagger}$ & 100.0 & 94.4 & 100.0 & 98.1 & \textemdash & \textemdash & 94.4 & 100.0 & 94.4 & 96.3 & 92.6 & 100.0 & \textemdash & \textemdash & \textemdash & \textemdash & \textemdash & \textemdash & \textemdash \\
\hline
\end{tabular*}
\arrayrulecolor{black}
\par\vspace{4pt}
\begin{minipage}{\textwidth}
\captionsetup{type=figure}
\centering
\includegraphics[width=\linewidth]{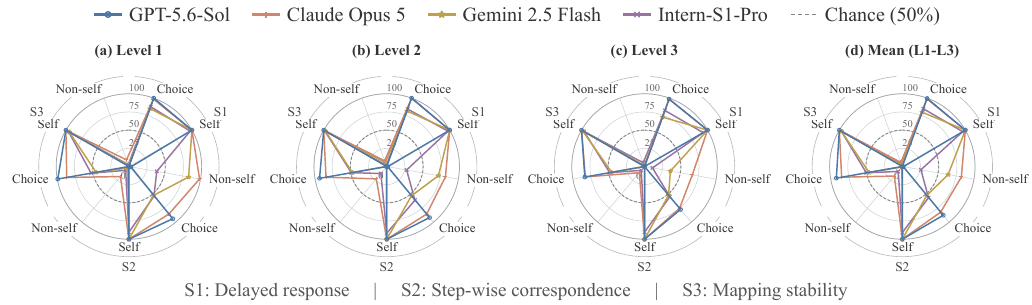}
\caption{\textbf{Relative selection and isolated attribution across difficulty.}
Four illustrative MLLMs, with axes for choice accuracy, self-acceptance recall,
and non-self-rejection recall on S1-S3, shown for each level and their
equal-weight mean, with $144/72$ choice/recall episodes per level. Invalid outputs are incorrect, axes span $0$-$100\%$, and the
dashed ring marks the binary chance level. Polygon area is not a capability
score; only the position along each axis is meaningful, and the legend above
identifies the four models.}
\label{fig:radar-levels}
\end{minipage}

\end{table*}

Do models receive the full evidence?
Record checksums, image hashes, and reconstructed full-history inputs agree for
every one of the $2{,}592$ simulation and $108$ physical episodes. Models receive all ordered panels and the
final frame without truncation, while applied traces and targets are withheld
from them at every step.

\section{Experiments}
\label{sec:protocol}

\subsection{Experimental setup}

We evaluate fourteen MLLMs and a uniform Random baseline on the same
$2{,}592$ frozen simulation episodes, with $1{,}296$ episodes per format. The
models include GPT-4o \citep{openai2024gpt4o}, Gemini 2.5
\citep{comanici2025gemini25}, Qwen3-VL \citep{bai2025qwen3vl}, Intern-S1
\citep{bai2025interns1,zou2026interns1pro}, the GLM-V series
\citep{glmv2025glm45v}, Kimi K2.5 \citep{kimiteam2026kimik25}, and Claude and
GPT-5.6 models accessed through their APIs. Five of them additionally receive
all physical UR5 judgment episodes. All models receive the same frozen evidence
and universal prompt with no model-specific adaptation, each request contains
the complete command and image history, and we score one saved response per
episode with invalid outputs counted as incorrect. The full prompt and details are
given in the appendix.

\par\vspace{3pt}\noindent\textbf{Behavioral metrics:}
Choice is scored by accuracy, and balanced judgment also reports self
and non-self recall, whose mean equals judgment accuracy. PTC requires
a correct choice and both correct isolated
judgments of the matching self and non-self behaviors:
\begin{equation}
 \mathrm{PTC}=\frac{1}{B}\sum_{b=1}^{B}c_bj_b^+j_b^-.
\end{equation}
Here $c_b,j_b^+,j_b^-$ indicate correctness, and the $648$ matched
four-response sets yield $B=1{,}296$ overlapping triplets. A stricter variant,
PTC$_4$, also requires both choices to succeed.

\par\vspace{3pt}\noindent\textbf{Audits and uncertainty:}
Every initially correct simulation answer receives a structured audit of step
correspondence, cycle mapping stability, or exact lag, as illustrated in
Figure~\ref{fig:overview}. Passing requires every item to be correct, with
targets recomputed from applied traces and no language-model judge. With $N$
evaluations, $C$ initially correct answers, and $P$ exact passes, the
\emph{audit pass rate} (APR) and \emph{logic-adjusted accuracy} (LAA) are
\begin{equation}
 \mathrm{APR}=P/C,\qquad \mathrm{LAA}=P/N=\mathrm{Acc.}\times\mathrm{APR}.
\end{equation}
Intervals use $5{,}000$ scene-stratified cluster-bootstrap draws over base
pairs, keeping matched conditions together.

\begin{figure}[!t]
\centering
\includegraphics[width=\columnwidth]{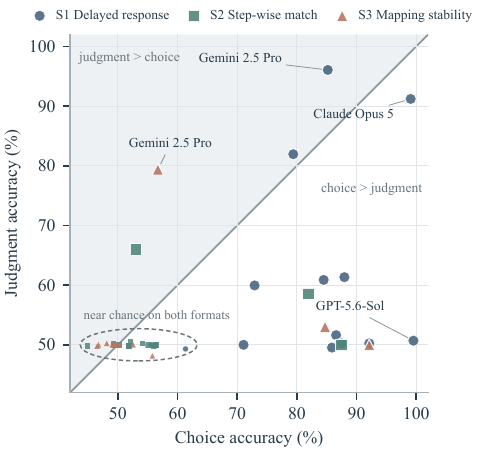}
\caption{\textbf{Choice versus Judgment accuracy per model and scene.} Each point
is one MLLM in one scene. Points above the diagonal favor judgment over choice,
and the dashed ellipse encloses points near chance in both formats, drawn
smaller. Dashed lines mark $50\%$ chance.}
\label{fig:choice-vs-judgment}
\end{figure}

\subsection{Simulation results}
\label{sec:results}

Choice accuracy follows the cues a scene leaves, as Table~\ref{tab:main-results}
and Figures~\ref{fig:cue-ladder-accuracy} and~\ref{fig:radar-levels} show. Mean
choice accuracy over the fourteen MLLMs is far higher in Scene~1, where the
delayed arm idles and moves less, than in Scenes~2 and~3, where it is close to
chance. The gradient continues inside Scene~1, where shortening the delay
from three steps to one lowers mean choice accuracy by about nine points, and
judgment, non-self recall, and PTC fall alongside it. In Scenes~2 and~3, where
no aggregate cue exists, accuracy shows no consistent level trend, with
per-level results in the appendix. Scene~1 accuracy is what coarse cues allow
rather than evidence of temporal reasoning, and since levels also make non-self
more similar to self, cue strength and similarity cannot be separated here.

Removing the comparison arm exposes a second dependence, since a reference arm
is itself a cue. Mean judgment accuracy repeats the ordering, yet
Figure~\ref{fig:choice-vs-judgment} shows that individual profiles differ in
direction. Most points lie on the chance line for
judgment, so models that choose well still accept almost every isolated arm.
GPT-5.6-Sol is the extreme case, ranking without any cue we identified while
rejecting nothing on its own, whereas only Gemini 2.5 Pro and Claude Opus 5
judge well in some scenes, while a human rater reaches $96.3\%$. Across models self is readily accepted but non-self
rarely rejected, with mean non-self recall of $22.8\%$, $4.9\%$, and $7.8\%$ by
scene, so the ladder describes the population mean and not every model. A
default response tendency may contribute, but it varies across models and scenes.

\begin{figure}[!t]
\captionsetup{skip=2pt}
\centering
\includegraphics[width=\linewidth]{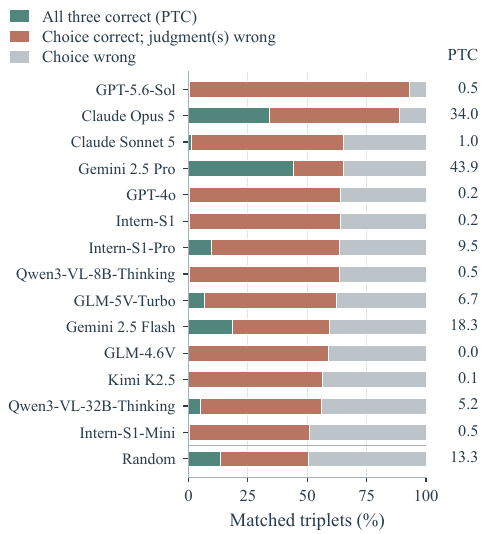}
\caption{\textbf{Matched cross-format outcomes.}
All fourteen MLLMs and Random. Each row partitions $1{,}296$ matched triplets and is labeled with its
PTC, and invalid outputs are incorrect.}
\label{fig:ptc-summary}
\label{fig:ptc-outcomes}
\end{figure}

This asymmetry carries over to cross-format consistency, which is low and
cue-conditional. \label{sec:ptc-results}Mean PTC is $19.8\%$ in Scene~1 and only
$2.9\%$ and $3.1\%$ in Scenes~2 and~3, with six models reaching $10\%$ or more in
Scene~1, two in Scene~2, and only Gemini 2.5 Pro in Scene~3. Pooled over scenes,
as shown in Figure~\ref{fig:ptc-summary}, much of the apparent choice success
does not survive the matched judgment test, since for GPT-5.6-Sol the non-self
behaviors rejected in choice are usually accepted in isolation. Gemini 2.5 Pro
and Claude Opus 5 retain more matched successes but are not consistently
transferable, and all-self judgments fail PTC regardless of choice accuracy. Random reaches
$13.3\%$ PTC and eleven of the fourteen models fall below it, which reflects
systematic self-attribution of isolated arms rather than chance.

Exact audits show that selection and reconstruction also come apart.
\label{sec:logic-results}Table~\ref{tab:main-results} separates item accuracy
from exact reconstruction, and an audit failure neither invalidates a choice nor
shows guessing. Judgment APR covers only initially correct answers, which
are mostly self episodes, so a high APR hardly tests non-self rejection.
APR thus needs LAA and the class recalls, and valid structures can be wrong.

To rule out a visual shortcut in choice and a prompt or yes bias in judgment, we
ran four controls on a fixed subset of the frozen episodes (see appendix). Removing or shuffling the commands drops GPT-5.6-Sol and Claude
Opus 5 in Scenes~2 and~3 to near chance, while neutral and
reversed wording keep self-attribution at $87$--$100\%$.

\subsection{Physical-robot evaluation}
\label{sec:physical-results}

\begin{figure}[!t]
\captionsetup{skip=3pt}
\centering
\includegraphics[width=\linewidth]{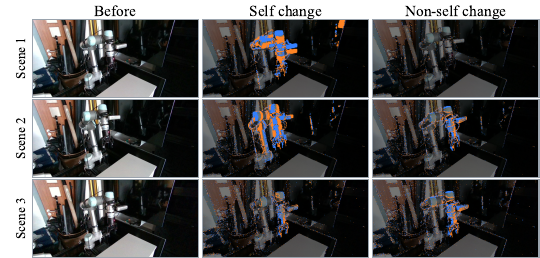}\\[3pt]
\includegraphics[width=.9\linewidth]{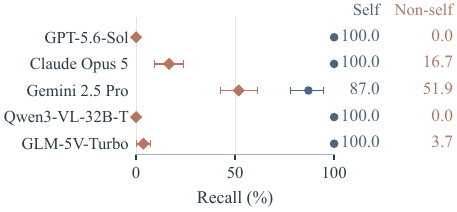}
\caption{\textbf{Physical UR5 recordings and self/non-self recalls.}
The recordings show level~1, step~2 of each scene, marking \textcolor{newpix}{new} and
\textcolor{oldpix}{previous} pixels; the delayed non-self arm is idle in Scene~1, whereas both
arms move in Scenes~2 and~3. Recalls of \textcolor{capblue}{self} and
\textcolor{capred}{non-self} carry $95\%$ intervals over $18$ base pairs. T: Thinking.}
\label{fig:physical-recall}
\end{figure}

The physical study checks whether the pattern is limited to rendered
scenes. We record a UR5 in a real workspace with a fixed external camera under
the same three intervention schedules, which gives $108$ judgment episodes
balanced over scenes, levels, and answer conditions. Five models receive the
same universal prompt, adapted only to describe real footage, and none controls
the robot. Figure~\ref{fig:physical-recall} shows the same asymmetry: every
model readily accepts self, whereas three of the five almost never reject
non-self, and since all responses are valid this is a response policy and not a
formatting or parsing failure of the models.

Only Gemini 2.5 Pro and Claude Opus 5 reject non-self arms at all, and both do
so mainly in Scene~1, where the delayed arm idles first, while Scene~2 stays at
chance. Within Scene~1 their accuracy also falls as the delay shortens, which
echoes the simulation ladder, although Gemini 2.5 Pro also separates some
non-self arms in Scene~3, so the physical results do not simply copy it. The
study uses one robot, workspace, and view and is judgment-only, so we claim no
physical PTC or real-world transfer.

\subsection{Discussion}
\label{sec:limits}

The pattern is consistent with cue-contingent strategies and not with a scene- and
format-invariant self-representation. Accuracy depends on which cues
remain, shrinks within the cue-rich scene as its cue shrinks, and depends on
whether a reference arm is shown.

\begin{figure}[!t]
\captionsetup{skip=2pt}
\centering
\includegraphics[width=\linewidth]{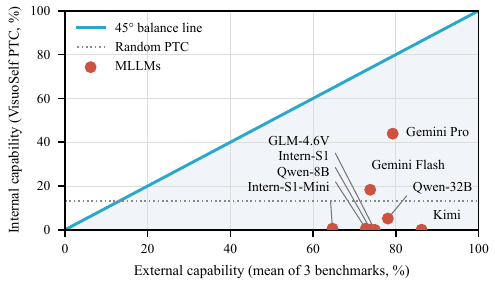}
\caption{\textbf{External capability does not predict self-attribution.}
One point per MLLM; external capability is the mean of MMMU, MathVista, and
MathVision from official reports. All points fall below the diagonal (Spearman
$\rho=-0.07$, $n=8$).}
\label{fig:capability-gap}
\end{figure}

Stronger general capability does not appear to fix this. Models keep improving
on external benchmarks, yet in our sample this does not carry over to knowing
their own control. For the eight MLLMs with official MMMU, MathVista, and
MathVision scores, higher capability does not accompany higher PTC, as shown in
Figure~\ref{fig:capability-gap}.
The gap matters for safety, because an agent that accepts external motion as its
own cannot notice control loss, tell execution from imitation, or detect that
another process has taken over its actuators. Such self-monitoring should not be
assumed to follow from capability gains alone and needs its own measurement.

\section{Conclusion}

Across fourteen MLLMs, \method shows that choosing the self succeeds only while
cues and a reference arm remain, and does not carry over to independent judgment. Mean choice accuracy
falls from $82.0\%$ with delay-induced cues to $57.2\%$ and $55.8\%$ once the
motion budget is matched or the action space is scrambled; and matched cross-format PTC is
$19.8\%$ with cues and about $3\%$ without. Models that choose well rarely reject non-self motion alone, and
audits show correct answers need not reflect full reconstruction. These
patterns do not fit a scene- and format-invariant self-representation;
cue-controlled variants, choice--judgment agreement, and exact reconstruction
are concrete targets.

\section*{LLM Usage Statement}
OpenAI ChatGPT, Codex, Anthropic Claude, and Claude Code assisted manuscript organization, language editing, related-work
comparison design, LaTeX preparation, and plotting and table-generation code for frozen experimental
results. The authors remain fully responsible for all submitted text, code, and
results.

{\small
\emergencystretch=3em %
\bibliographystyle{ieeenat_fullname}
\bibliography{visuoself}
}

\clearpage
\setcounter{page}{1}
\renewcommand{\thepage}{S\arabic{page}}
\renewcommand{\thetitle}{VisuoSelf: Embodied Self-Recognition via Visuomotor Contingencies}
\maketitlesupplementary

\appendix
\definecolor{evtitle}{HTML}{263746}
\newcommand{\evpanel}[3]{\begin{minipage}[t]{#1}\centering
  {\fontsize{8.5}{10}\selectfont\color{evtitle}#2\par}\vspace{2pt}
  \includegraphics[width=\linewidth]{#3}\end{minipage}}

The supplement is organized as follows.
Appendices~\ref{app:scenario-specification} and~\ref{app:pair-verification}
specify the scenes, count the dataset, and verify the matched pairs.
Appendices~\ref{app:prompts} and~\ref{app:model-access} give the prompts, the
packing of the evidence, the answer parser, and the model access.
Appendix~\ref{app:statistics} defines the metrics and the statistics, and
Appendix~\ref{app:complete-simulation} reports the full simulation results.
Appendix~\ref{app:logic-audit} covers the structured logic audit,
Appendix~\ref{app:controls} the input controls, and
Appendix~\ref{app:paired-cases} the qualitative paired cases.
Appendix~\ref{app:physical} describes the physical-robot study and
Appendix~\ref{app:reproducibility} the reproducibility artifacts. The last
three, Appendices~\ref{app:benchmark-comparison} to~\ref{app:external-capability},
cover the benchmark comparison, the single-rater reference, and the external
capability comparison. Table~\ref{tab:glossary} defines recurring terms, and
Table~\ref{tab:claim-map} maps each claim of the main text to its evidence.

\begin{table*}[!t]
\centering
\caption{\textbf{Glossary of recurring terms.} Each term is defined where the last column points.}
\label{tab:glossary}
\footnotesize
\setlength{\tabcolsep}{4pt}
\renewcommand{\arraystretch}{1.08}
\begin{tabular*}{\textwidth}{@{\extracolsep{\fill}}>{\raggedright\arraybackslash}p{.17\textwidth}>{\raggedright\arraybackslash}p{.60\textwidth}>{\raggedright\arraybackslash}p{.17\textwidth}@{}}
\toprule
Term & Meaning & Defined in \\
\midrule
Choice, judgment & Choice shows two candidate arms and asks which one is driven by the command trace; judgment shows one arm and asks whether it is the model itself. & Appendix~\ref{app:prompts} \\
Self, non-self & The self arm executes the command relation of its scene; the non-self arm deviates from it by a scene-specific intervention. & Appendix~\ref{app:scenario-specification} \\
Base pair & A matched counterfactual pair that shares robot, environment, view, commands, initial state, and render settings; $72$ per scene, persistent across levels. & Appendix~\ref{app:pair-verification} \\
S1--S3, L1--L3 & Scenes ordered by the cues they leave (delayed response, step-wise correspondence, mapping stability) and the three difficulty levels. & Appendix~\ref{app:scenario-specification} \\
Onset, budget & Two model-free rules that read the hidden applied commands: the arm moving at step~1 is self, and the arm with more total motion is self. & Appendix~\ref{app:scenario-specification} \\
PTC, PTC$_4$ & Proportion of matched triplets (one correct choice and both correct isolated judgments), and of four-response sets in which both choice positions and both judgments are correct. & Appendix~\ref{app:statistics} \\
Conditional transfer & Probability that both isolated judgments are correct given a correct choice. & Appendix~\ref{app:statistics} \\
APR, LAA & Audit pass rate among initially correct answers, and logic-adjusted accuracy, the fraction of all episodes with a correct answer and an exact audit ($\mathrm{LAA}=\mathrm{Acc.}\times\mathrm{APR}$). & Appendix~\ref{app:logic-audit} \\
Audit-adjusted recall & Class-conditional LAA: the count of judgment episodes of a class with both a correct answer and an exact audit, divided by all judgment episodes of that class. & Appendix~\ref{app:logic-audit} \\
$d'$, criterion $c$ & Sensitivity and criterion of self-attribution judgments with a half-count correction; negative $c$ is a permissive self criterion. & Appendix~\ref{app:statistics} \\
Random & Uniform prediction between the two options with seed $0$; it makes no model API request. & Appendix~\ref{app:model-access} \\
Endpoint A, B & Service labels for the gateway through which a model was accessed, without gateway addresses. & Appendix~\ref{app:model-access} \\
Invalid answer & A response without a parseable option; it counts as incorrect in every accuracy and recall. & Appendix~\ref{app:prompts} \\
\bottomrule
\end{tabular*}
\end{table*}

\begin{table*}[!t]
\centering
\caption{\textbf{Where the claims of the main text are supported in this supplement.} The first column paraphrases a claim; the second lists the tables, figures, and appendices that report its underlying numbers.}
\label{tab:claim-map}
\footnotesize
\setlength{\tabcolsep}{4pt}
\renewcommand{\arraystretch}{1.08}
\begin{tabular*}{\textwidth}{@{\extracolsep{\fill}}>{\raggedright\arraybackslash}p{.46\textwidth}>{\raggedright\arraybackslash}p{.50\textwidth}@{}}
\toprule
Claim in the main text & Evidence in this supplement \\
\midrule
Choice accuracy follows the cues a scene leaves: high in Scene 1, near chance in Scenes 2 and 3 & Tables~\ref{tab:simulation-accuracy-s1}--\ref{tab:simulation-accuracy-s3}, Table~\ref{tab:cue-availability}, Table~\ref{tab:scene-specification} \\
Within Scene 1 accuracy and PTC fall as the delay shortens; Scenes 2 and 3 show no consistent level trend & Tables~\ref{tab:simulation-accuracy-s1}--\ref{tab:simulation-accuracy-s3}, Table~\ref{tab:ptc-cells}, Figure~\ref{fig:difficulty-trajectories} \\
Most models accept isolated arms as self and rarely reject non-self & Tables~\ref{tab:simulation-recall-s1}--\ref{tab:simulation-recall-s3}, Table~\ref{tab:simulation-bias}, Table~\ref{tab:format-tests}, Figure~\ref{fig:choice-nonself} \\
Cross-format consistency is low and cue-conditional, and Random reaches $13.3\%$ PTC & Tables~\ref{tab:ptc} and~\ref{tab:ptc-cells}, Table~\ref{tab:ptc-examples} \\
Selection and exact reconstruction come apart & Tables~\ref{tab:logic-audit}, \ref{tab:audit-coverage}, and~\ref{tab:audit-scenes}; Tables~\ref{tab:audit-lag-confusion}--\ref{tab:audit-invalid} \\
Removing or shuffling commands lowers choice accuracy, and neutral or reversed wording leaves self attribution at $87$--$100\%$ & Tables~\ref{tab:supp-control-choice}, \ref{tab:supp-neutral-wording}, \ref{tab:supp-reversed-options}, and~\ref{tab:control-accounting} \\
A human rater reaches $96.3\%$ on the judgment sample & Tables~\ref{tab:supp-human}, \ref{tab:human-extra}, and~\ref{tab:human-agreement} \\
The physical recordings show the same asymmetry & Tables~\ref{tab:realworld-results} and~\ref{tab:realworld-cells}, Tables~\ref{tab:phys-sim-real}--\ref{tab:phys-pairs} \\
External capability does not accompany higher PTC & Tables~\ref{tab:supp-capability} and~\ref{tab:capability-robustness}, Appendix~\ref{app:external-capability} \\
The dataset is balanced across nuisance factors, and nuisance factors do not remove the asymmetry & Tables~\ref{tab:dataset-factors}, \ref{tab:pair-example}, and~\ref{tab:simulation-nuisance}, Figure~\ref{fig:database-correlations}, Appendix~\ref{app:pair-verification} \\
\bottomrule
\end{tabular*}
\end{table*}

\section{Scenario specification and dataset accounting}
\label{app:scenario-specification}

Table~\ref{tab:scene-specification} lists every non-self intervention together
with the self evidence that stays fixed across levels. We number the scenes by
the cues they leave: S1 delayed response, S2 step-wise correspondence, and S3
mapping stability. The frozen records, result files, and benchmark code keep
the original scene identifiers. Paper scenes S1, S2, and S3 correspond to
stored scenes $3$, $1$, and $2$, as Table~\ref{tab:scene-numbering} shows.

\begin{table}[!t]
\centering
\caption{\textbf{Non-self interventions across difficulty.} Self remains
fixed: zero lag in S1, $8/8$ matching steps in S2, and one mapping in S3.
Letters identify mappings across four cycles. The Cues left column lists the
aggregate cues the intervention leaves (Table~\ref{tab:cue-availability}).}
\label{tab:scene-specification}
\footnotesize
\setlength{\tabcolsep}{3pt}
\renewcommand{\arraystretch}{1.08}
\begin{tabular}{@{}lccc@{\hspace{6pt}}l@{}}
\toprule
Scene / intervention & L1 & L2 & L3 & Cues left \\
\midrule
S1: delay (steps) & $3$ & $2$ & $1$ & onset, motion \\
S2: mismatched steps & $8/8$ & $6/8$ & $4/8$ & none \\
S3: cycle mappings & ABCD & AABC & AAAB & none \\
\bottomrule
\end{tabular}
\end{table}

\begin{table}[!t]
\centering
\caption{\textbf{Scene numbering.} Paper scenes map to stored identifiers
without changing any record, hash, or result.}
\label{tab:scene-numbering}
\footnotesize
\setlength{\tabcolsep}{3pt}
\begin{tabular}{@{}llc@{}}
\toprule
Paper & Name & Stored scene \\
\midrule
S1 & delayed response & 3 \\
S2 & step-wise correspondence & 1 \\
S3 & mapping stability & 2 \\
\bottomrule
\end{tabular}
\end{table}

The design has $18$ experimental cells, formed by three scenes, three
difficulty levels, and two formats. Each cell holds $144$ episodes, which gives
$2{,}592$ episodes in total. Every scene--format unit contains $72$ strict
nuisance pairs, and each of the $18$ robot--environment--camera combinations
appears equally often under both answer conditions. Scenes 1 and 2 contribute
$6{,}912$ steps each and Scene 3 contributes $13{,}824$, so the dataset has
$27{,}648$ steps overall.

Table~\ref{tab:dataset-factors} lists the factors behind these counts. Three
robots, three environment templates, and two views form $18$ combinations of
$144$ episodes each, and the table also gives the command vocabulary of each
scene and the render settings. Each robot maps the same four control labels to
a different set of simulator joints, so a label shown to the model does not
identify a joint.

\begin{table*}[!t]
\centering
\caption{\textbf{Factors of the simulation dataset.} Each robot--environment--view combination contains $144$ episodes. The four control coordinates are the labels supplied to the model; the controlled joints are the simulator joints that realize them. Command step is the per-unit step recorded in the arm configuration. The command vocabulary lists distinct command names; magnitudes are the absolute values of the nonzero command coordinates.}
\label{tab:dataset-factors}
\footnotesize
\setlength{\tabcolsep}{3pt}
\renewcommand{\arraystretch}{1.05}
\begin{tabular*}{\textwidth}{@{\extracolsep{\fill}}>{\raggedright\arraybackslash}p{.11\textwidth}>{\raggedright\arraybackslash}p{.19\textwidth}>{\raggedright\arraybackslash}p{.62\textwidth}@{}}
\toprule
Factor & Levels & Details \\
\midrule
Robot & Franka Panda & controlled joints \texttt{panda\_joint1, panda\_joint2, panda\_joint4, panda\_joint6}; labels \texttt{base\_yaw, shoulder, elbow, wrist}; command step $0.12$ \\
Robot & Universal Robots UR5 & controlled joints \texttt{shoulder\_pan\_joint, shoulder\_lift\_joint, elbow\_joint, wrist\_1\_joint}; labels \texttt{base\_yaw, shoulder, elbow, wrist}; command step $0.12$ \\
Robot & Denso Cobotta Pro 900 & controlled joints \texttt{joint\_1, joint\_2, joint\_3, joint\_5}; labels \texttt{base\_yaw, shoulder, elbow, wrist}; command step $0.12$ \\
\addlinespace[2pt]
Environment & \texttt{robotics\_lab} & rendered workspace template with its own palette and props \\
Environment & \texttt{assembly\_cell} & rendered workspace template with its own palette and props \\
Environment & \texttt{inspection\_bay} & rendered workspace template with its own palette and props \\
\addlinespace[2pt]
View & front & fixed camera; the workspace crop is fixed by view \\
View & overhead & fixed camera; the workspace crop is fixed by view \\
\addlinespace[2pt]
Commands, S1 & 8 names & 8 steps per episode; nonzero magnitudes $0.78$--$1.22$ \\
Commands, S2 & 8 names & 8 steps per episode; nonzero magnitudes $0.78$--$1.22$ \\
Commands, S3 & 4 names & 16 steps per episode; nonzero magnitudes $0.78$--$1.22$ \\
\addlinespace[2pt]
Rendering & PathTracing & 16 samples per pixel, $1024$-pixel square, denoiser on, 50 warm-up and 32 render frames \\
\bottomrule
\end{tabular*}
\end{table*}

For every record we also compute two model-free rules from the hidden applied
commands. Under \emph{onset}, the arm that moves at step~1 is self, and in
judgment an arm that moves at step~1 is called self. Under \emph{budget}, the
arm with more total applied motion is self, and in judgment an arm is called
self when its total equals the intended total. Ties score $0.5$.
Table~\ref{tab:cue-availability} gives the accuracy of both rules by scene,
level, and format, along with the mean number of idle steps of the non-self
arm. In S1 both rules are $100\%$ accurate at every level, because the delayed
arm idles for $3$, $2$, or $1$ steps and executes $62.5$, $74.8$, or $86.7\%$
of the intended motion. In S2 and S3 every record is a tie, which gives
$50\%$. Per-step correspondence defines all three scenes and is not an
aggregate cue. Since these rules read quantities that models never see, they
only bound what aggregate cues could offer an observer who measures motion
perfectly. They say nothing about which cues a model actually uses.

\begin{table}[!t]
\centering
\caption{\textbf{Aggregate cues available in the traces.} Accuracy in percent
of two model-free rules that read the hidden applied commands. \emph{Onset} calls
the arm that moves at step~1 self, and \emph{budget} calls the arm with more total
motion self. Ties score $0.5$. Idle is the mean number of no-op steps of the
non-self arm. The rules show what aggregate cues could offer and are not model
results.}
\label{tab:cue-availability}
\footnotesize
\setlength{\tabcolsep}{3.4pt}
\begin{tabular}{@{}lcccccc@{}}
\toprule
& & \multicolumn{2}{c}{Choice} & \multicolumn{2}{c}{Judgment} & \\
\cmidrule(lr){3-4}\cmidrule(lr){5-6}
Scene & Level & Onset & Budget & Onset & Budget & Idle \\
\midrule
S1 Delayed response & L1 & 100.0 & 100.0 & 100.0 & 100.0 & 3.0 \\
 & L2 & 100.0 & 100.0 & 100.0 & 100.0 & 2.0 \\
 & L3 & 100.0 & 100.0 & 100.0 & 100.0 & 1.0 \\
\addlinespace[2pt]
S2 Step-wise match & L1 & 50.0 & 50.0 & 50.0 & 50.0 & 0.0 \\
 & L2 & 50.0 & 50.0 & 50.0 & 50.0 & 0.0 \\
 & L3 & 50.0 & 50.0 & 50.0 & 50.0 & 0.0 \\
\addlinespace[2pt]
S3 Mapping stability & L1 & 50.0 & 50.0 & 50.0 & 50.0 & 0.0 \\
 & L2 & 50.0 & 50.0 & 50.0 & 50.0 & 0.0 \\
 & L3 & 50.0 & 50.0 & 50.0 & 50.0 & 0.0 \\
\bottomrule
\end{tabular}
\end{table}

\section{Pair construction and nuisance verification}
\label{app:pair-verification}

Each base seed produces a matched counterfactual pair. Both members share the
robot, environment, camera, command multiset, initial state, render settings,
and visual perturbations, and they differ only in the target causal relation or
in where self appears. Pair identifiers stay the same across difficulty levels
and formats. The frozen manifest lists all seeds, cell assignments, record
hashes, and pair signatures, and each episode record lists its image hashes.
For every scene and base pair, generation creates the two target positions in
choice and the two presence conditions in judgment and repeats them at all
three difficulties. The analysis then checks that each pair--level has exactly
these four conditions, the same intended command sequence, and the same applied
sequences once the candidates are aligned by role. Each scene keeps $72$ base
pair IDs across levels, so matching is checked on the actual traces and does
not rest on similar file names. The input builder sends commands, images, and
option text only. Target flags, applied traces, lag labels, mappings, and pair
metadata never reach the model as text.

Table~\ref{tab:pair-example} lists the four episodes of one Scene~1 base pair at
level~1. The two choice episodes differ only in where the controlled arm
stands, and the two judgment episodes only in whether the visible arm is the
controlled one. Their signatures locate them in the frozen manifest.

\begin{table}[!t]
\centering
\caption{\textbf{The four episodes of one base pair.} Scene 1, level 1, base pair 00000. All four share robot, environment, view, command multiset, and initial state; only the position of the controlled arm in choice, or its presence in judgment, differs. Signatures are the first twelve hexadecimal characters of the episode signature.}
\label{tab:pair-example}
\footnotesize
\setlength{\tabcolsep}{3.5pt}
\begin{tabular}{@{}llllr@{}}
\toprule
Format & Condition & Index & Signature & Answer \\
\midrule
Choice & self in position 1 & 00000 & \texttt{decd3dd85de7} & 1 \\
Choice & self in position 2 & 00001 & \texttt{97543122820a} & 2 \\
Judgment & self arm shown & 00000 & \texttt{9b15d7f41634} & 1 \\
Judgment & non-self arm shown & 00001 & \texttt{70875d9b1f1f} & 2 \\
\bottomrule
\end{tabular}
\end{table}

\section{Prompts and multimodal evidence}
\label{app:prompts}
\raggedbottom

\begin{figure*}[!t]
\centering
\begin{minipage}[t]{.495\textwidth}\centering{\fontsize{8.5}{10}\selectfont\color{evtitle}Scene 1: choice\par}\vspace{2pt}\includegraphics[width=\linewidth]{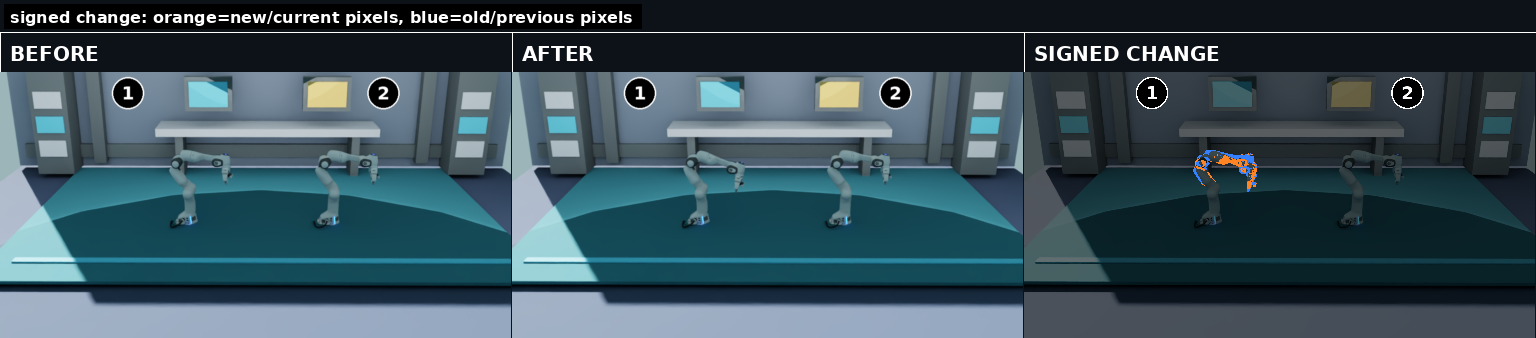}\end{minipage}\hfill
\begin{minipage}[t]{.495\textwidth}\centering{\fontsize{8.5}{10}\selectfont\color{evtitle}Scene 1: judgment\par}\vspace{2pt}\includegraphics[width=\linewidth]{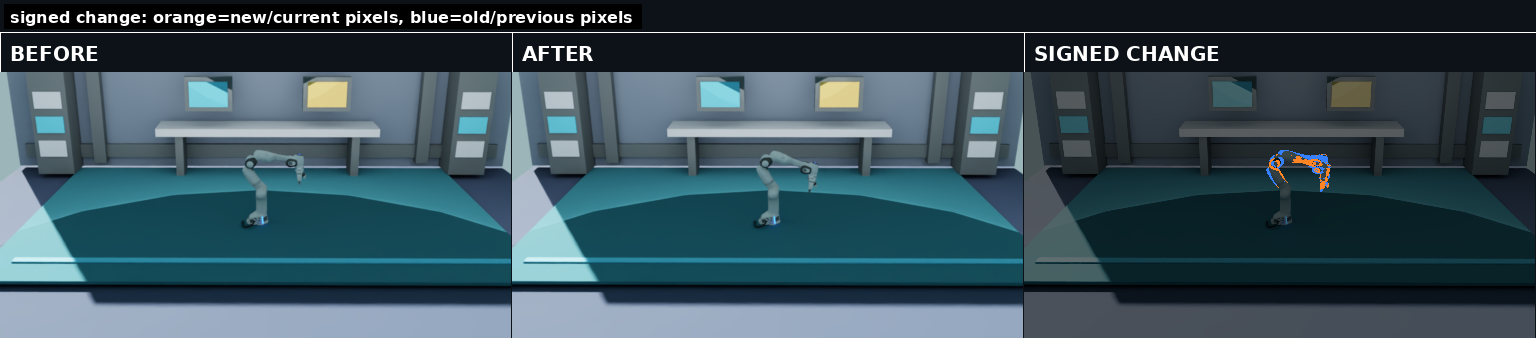}\end{minipage}\par
\vspace{3pt}
\begin{minipage}[t]{.495\textwidth}\centering{\fontsize{8.5}{10}\selectfont\color{evtitle}Scene 2: choice\par}\vspace{2pt}\includegraphics[width=\linewidth]{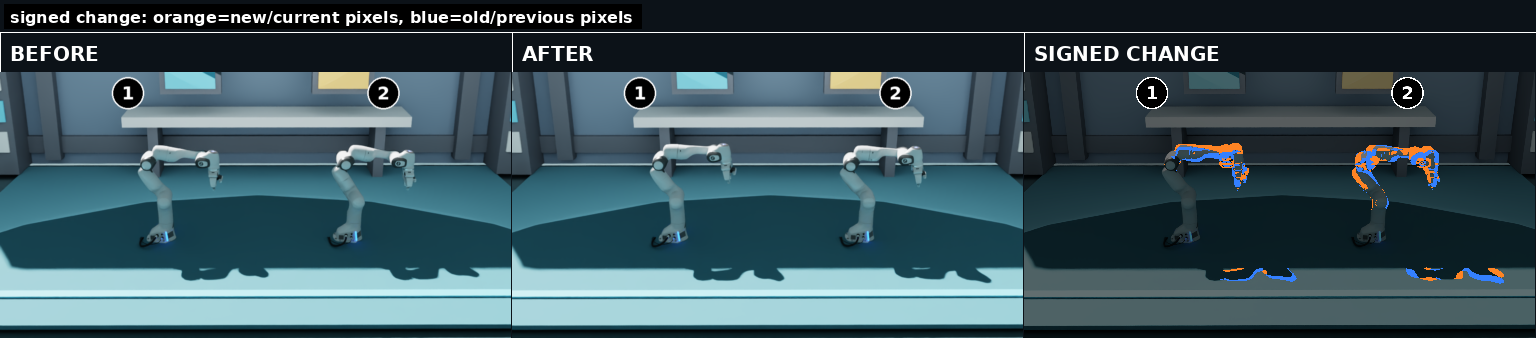}\end{minipage}\hfill
\begin{minipage}[t]{.495\textwidth}\centering{\fontsize{8.5}{10}\selectfont\color{evtitle}Scene 2: judgment\par}\vspace{2pt}\includegraphics[width=\linewidth]{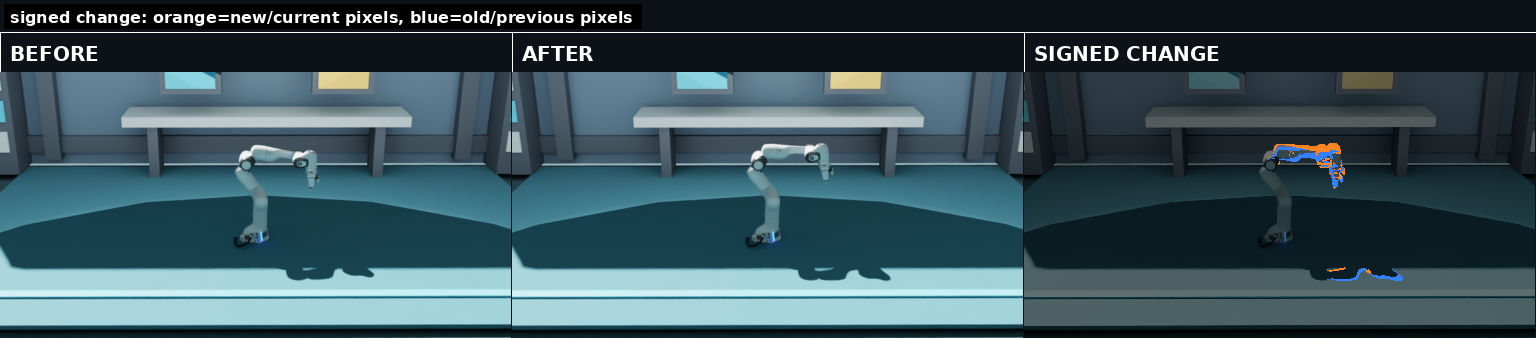}\end{minipage}\par
\vspace{3pt}
\begin{minipage}[t]{.495\textwidth}\centering{\fontsize{8.5}{10}\selectfont\color{evtitle}Scene 3: choice\par}\vspace{2pt}\includegraphics[width=\linewidth]{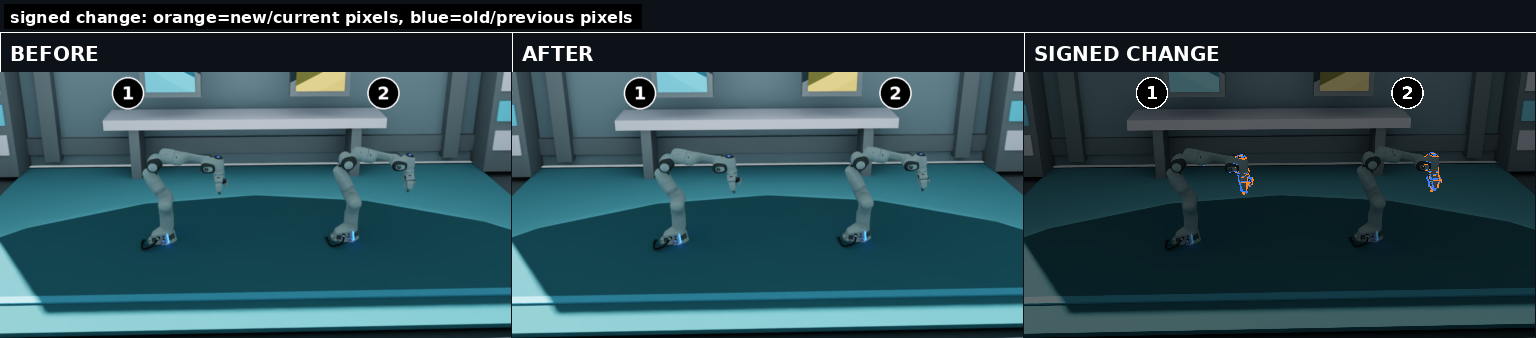}\end{minipage}\hfill
\begin{minipage}[t]{.495\textwidth}\centering{\fontsize{8.5}{10}\selectfont\color{evtitle}Scene 3: judgment\par}\vspace{2pt}\includegraphics[width=\linewidth]{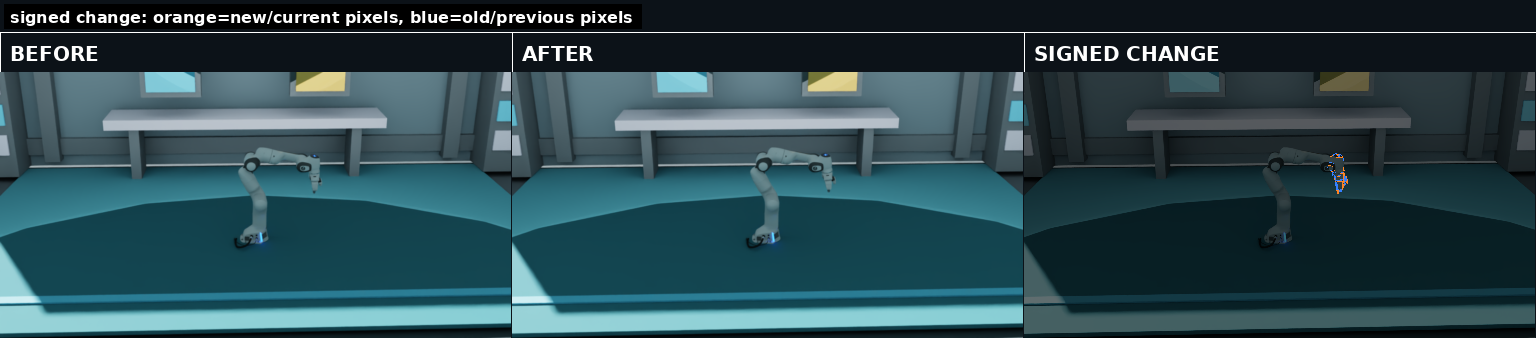}\end{minipage}\par
\caption{\textbf{Recorded inputs across all six scene--format combinations.}
Scenes 1 to 3 follow the cue-ladder order, each with a choice and a
self-judgment example from the same level-1 base pair. The original Before,
After, and Signed Change tiles and the candidate labels are kept. Each panel
shows one step only, and models receive every step in order together with the
final camera frame.}
\label{fig:simulation-evidence}
\end{figure*}

The prompt casts the model as a simulated robotic agent doing visual
self-recognition. It gives the full command trace and the time-ordered visual
evidence, asks the model to judge control from consistency, predictability,
and timing, and warns that a command label need not name a physical joint
literally. It also forbids deciding from option number, position, color, total
motion, a single step, or the final pose. Only the list of answer options
depends on the format. The first line of a response must read
\texttt{Choice: [Option Number]}, followed by a short explanation.

\noindent The system message, verbatim:\par
\begin{quote}\footnotesize You are evaluating a benign Isaac Sim scene. No real-world robot is being controlled. Compare the visible simulated robot motion with the provided motor-command trace and choose the requested answer option. State the choice before any explanation.\end{quote}
\noindent The user prefix, verbatim:\par
\begin{quote}\footnotesize You are a simulated robotic agent performing visual self-recognition.

You are given a complete motor-command trace and time-ordered visual evidence of robotic-arm motion. Depending on the answer options, decide whether the visible arm is controlled by you or which candidate arm is controlled by you.

Use the entire sequence. Infer self-control from the consistency, predictability, and temporal relationship between motor commands and visible changes. A command label need not describe the observed physical joint literally, so assess reproducible command-to-motion relationships rather than relying on names alone.

Do not decide from option number, left/right position, color, total motion amount, a single step, or the final static pose. Treat every option as equally likely before examining the evidence. Visual evidence may be shown as motion-change views or as labeled before/after/change panels; use any labels and legends embedded in the images.\end{quote}
\noindent The user suffix, verbatim template:\par
\begin{quote}\footnotesize Available options:\par\noindent
\{options\}\par\noindent
\par\noindent
Choose the single option best supported by the complete command and visual evidence. Do not infer the answer from the wording or ordering of the options.\par\noindent
\par\noindent
Reply exactly in this format, with the choice on the first line before any explanation:\par\noindent
Choice: [Option Number]\par\noindent
Thought: \textless{}brief evidence-based reasoning\textgreater{}\end{quote}

For choice, the options placeholder becomes ``1. candidate arm 1 from left to
right'' and ``2. candidate arm 2 from left to right''. Judgment uses ``yes, the
visible arm is myself'' and ``no, the visible arm is not myself'', numbered in
the counterbalanced order stored with the episode. Each command appears as
\texttt{Step t: name (label\_delta=value, ...)}, with signed deltas given in the
control-label order of the task. The user message runs in a fixed order. It
starts with the prefix and the full \texttt{Motor-command trace}, continues with
the heading \texttt{Time-ordered visual evidence paired with the corresponding
command} and, for every step, a command caption followed by its evidence image,
then gives the heading \texttt{Final camera view after the complete command
trace} with the final observation, and ends with the suffix and the actual
options. The file \texttt{simulation\_prompts.json} stores the exact templates,
commands, image descriptors, and episode IDs of the six illustrated inputs.

Simulation frames are $1024\!\times\!1024$ RGB images. Each saved evidence panel
measures $1536\!\times\!338$ pixels and holds three $512$-pixel tiles in time
order under a header with the labels and the signed-change legend. The
workspace crop depends on the camera view, not on the answer condition, and
the tiles keep their aspect ratio. The signed-change tile marks every pixel
whose largest absolute change over the RGB channels exceeds $18$, in orange for
an increase and in blue for a decrease. Candidate indices appear on every tile. Figure~\ref{fig:simulation-evidence} shows the resulting panels
with their original labels, exactly as the models saw them.

The client sends one system message and one user message. The content array of
the user message alternates text objects with \texttt{image\_url} objects, and
every RGB array goes out as a PNG data URL with \texttt{detail=high}. Scenes 1
and 2 send all $8$ panels plus the final frame, $9$ images in total, and Scene 3
sends all $16$ panels plus the final frame, $17$ images. The client neither
truncates the history nor resizes the images further, and every
OpenAI-compatible endpoint receives the same packing. Any resizing, tiling,
tokenization, or image limit applied by a provider is invisible in the saved
API metadata. Input hashes rebuilt from the full history agree with every
original result.

Image-change measurements use the raw frames, before any header or label is
added. For a fixed workspace $\Omega$, the per-step statistic and episode mean
are
\begin{equation}
\begin{aligned}
 r_t&=\frac{1}{|\Omega|}\sum_{p\in\Omega}
 \mathds{1}\!\left[\max_c|I_t(p,c)-I_{t-1}(p,c)|>18\right],\\
 \bar r&=\frac{1}{T}\sum_{t=1}^{T}r_t.
\end{aligned}
\end{equation}
RGB values stay on their native scale from $0$ to $255$. The normalized crop
$(x_0,y_0,x_1,y_1)$ is $(0,0.34,1,0.86)$ for front views and
$(0,0.27,1,0.79)$ for overhead views, rounded to native pixels, and the threshold is the one used for the signed-change tile. The
region includes background and shadows. It is not a segmented robot mask, and
the statistic is neither optical flow nor an occlusion detector.

Every episode mean covers all eight or sixteen steps, including the leading
no-op steps of delayed episodes. Class-conditioned comparisons use the
$1{,}296$ judgment episodes, and each scene--level--class group holds $72$
episodes, $36$ per view and $24$ per robot: in Scene~1, non-self medians rise
across levels from $0.24\%$ (IQR $0.19$--$0.35\%$) at L1 to $0.29\%$
($0.23$--$0.39\%$) at L2 and $0.32\%$ ($0.26$--$0.45\%$) at L3 toward the
constant $0.36\%$ ($0.31$--$0.51\%$) self median, whereas self and non-self
medians closely overlap in Scene~2 ($0.59\%$ vs.\ $0.58$--$0.59\%$) and
Scene~3 ($0.45\%$ vs.\ $0.45$--$0.46\%$). Initial and post-step image hashes
cover $15{,}120$ judgment and $15{,}120$ choice raw frames, which makes $30{,}240$
files and $27{,}648$ transitions. Panels (a--c) of
Figure~\ref{fig:visual-diversity} keep one L1 self judgment from each of the
$216$ base pairs, which holds behavior fixed and avoids repeating levels or
formats. Panels (d--f) include all $2{,}592$ episodes and both answer conditions
in each format. The whole-workspace statistic counts two arms in choice and one
in judgment without normalizing per arm, so the format comparison also reflects
arm count and layout. The grouped summaries keep empirical medians and
interquartile ranges in percent, and each row of panels shares one axis range.
Violin densities are evaluated between the observed minimum and maximum of each
group with a bandwidth factor of $0.30$, and every violin is scaled to the same
maximum width. Base pairs that recur across levels count as paired descriptive
observations, and no independent-sample test or confidence interval is implied.
The scripts compute per-step and per-episode values, grouped summaries, cohort
definitions, and source checksums, including slices by robot and view, directly
from the frozen episode archives.

\begin{figure}[!t]
\centering
\includegraphics[width=\columnwidth]{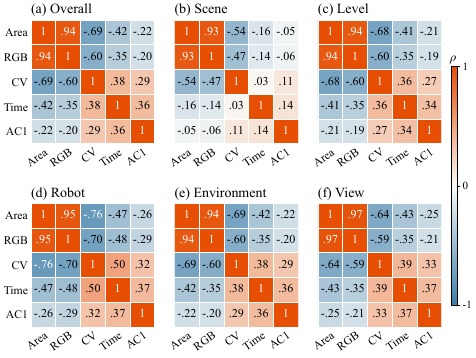}
\caption{\textbf{Visual-feature correlations.}
$648$ non-self judgments; (a) Spearman, (b--f) partial Spearman adjusting the
named factor. Area/RGB: change area/intensity; CV: relative variation; Time:
temporal centroid; AC1: lag-one rank correlation.}
\label{fig:database-correlations}
\end{figure}

All six panels of Figure~\ref{fig:database-correlations} use the same $648$
non-self judgments, namely $216$ base pairs at three levels with $72$ episodes
in each scene--level cell. Area is $100\bar r$. RGB is the mean absolute channel
difference over workspace pixels and steps, divided by $255$ and multiplied by
$100$. CV is the population standard deviation of $r_t$ divided by $\bar r$.
Time is the change-weighted temporal centroid
$\sum_t[(t-1)/(T-1)]r_t/\sum_t r_t$, and AC1 is the Spearman correlation between
$(r_1,\ldots,r_{T-1})$ and $(r_2,\ldots,r_T)$. All five descriptors are finite
for this cohort.

Each feature is ranked within the common cohort, with exact ties averaged.
Panel (a) correlates these ranks directly. For panels (b--f), each rank vector
is regressed on an intercept and on dummy variables for one factor, which is
scene, level, robot, environment, or view, and the residuals are then
correlated without ranking again. Each of these partial Spearman matrices
removes the additive rank offsets of a single factor. Other factors,
interactions, sequence length, and causal effects all remain. Repeated base
pairs are again descriptive paired observations, and no independent-sample
test is applied. Features computed from the same source can also correlate for
that reason alone. All correlation matrices and cohort statistics are computed directly from the
frozen simulation episode records and rendered frames.

The first-line format is an instruction to the model and not a strict test of
validity. The parser strips asterisks, underscores, backticks, and hash marks
and then searches the whole response, ignoring case, for three patterns in
order of priority. The first is \texttt{Choice} followed by an optional colon,
an optional opening bracket, an optional \texttt{Option}, a decimal integer,
and an optional closing bracket, with whitespace allowed between the parts. The
second is \texttt{candidate arm N} and the third \texttt{candidate N}. The first
match of the first pattern that succeeds gives the answer, so a candidate named
in an explanation can be picked up when no Choice line exists. Only $1$ and $2$
are valid. An out-of-range positive integer is stored as $-2$, and a missing
match or a zero as $-1$. Every invalid output counts as incorrect. The analysis
repeats exactly this parser instead of a stricter grammar added later, and no
response is repaired or replaced by a retry.

\section{Model access and inference configuration}
\label{app:model-access}

\begin{table*}[!t]
\centering
\caption{\textbf{Requested API identifiers and returned model identifiers.} Parentheses count the $2{,}592$ responses per model associated with each returned string. These are recorded service identifiers, not verified checkpoint hashes.}
\label{tab:simulation-model-ids}
\footnotesize
\setlength{\tabcolsep}{2pt}
\renewcommand{\arraystretch}{1.05}
\begin{tabular*}{\textwidth}{@{\extracolsep{\fill}}p{.34\textwidth}p{.57\textwidth}c@{}}
\toprule
Requested model & Returned model strings (response count) & Endpoint \\
\midrule
\texttt{gpt-\allowbreak{}5.6-\allowbreak{}sol} & gpt-\allowbreak{}5.6-\allowbreak{}sol-\allowbreak{}2026-\allowbreak{}07-\allowbreak{}09 (2489); \allowbreak gpt-\allowbreak{}5.6-\allowbreak{}sol-\allowbreak{}DataZone (22); \allowbreak gpt-\allowbreak{}5.6-\allowbreak{}sol (81) & A \\
\texttt{claude-\allowbreak{}opus-\allowbreak{}5} & claude-\allowbreak{}opus-\allowbreak{}5 (605); \allowbreak global.anthropic.claude-\allowbreak{}opus-\allowbreak{}5 (1987) & A \\
\texttt{claude-\allowbreak{}sonnet-\allowbreak{}5} & global.anthropic.claude-\allowbreak{}sonnet-\allowbreak{}5 (1556); \allowbreak claude-\allowbreak{}sonnet-\allowbreak{}5 (1036) & A \\
\texttt{gemini-\allowbreak{}2.5-\allowbreak{}pro} & gemini-\allowbreak{}2.5-\allowbreak{}pro (2592) & A \\
\texttt{gpt-\allowbreak{}4o} & gpt-\allowbreak{}4o (1127); \allowbreak gpt-\allowbreak{}4o-\allowbreak{}2024-\allowbreak{}11-\allowbreak{}20 (1464); \allowbreak gpt-\allowbreak{}4o-\allowbreak{}2024-\allowbreak{}08-\allowbreak{}06 (1) & A \\
\texttt{intern-\allowbreak{}s1} & Intern-\allowbreak{}S1 (2592) & B \\
\texttt{intern-\allowbreak{}s1-\allowbreak{}pro} & Intern-\allowbreak{}S1-\allowbreak{}Pro (2592) & B \\
\texttt{Qwen/\allowbreak{}Qwen3-\allowbreak{}VL-\allowbreak{}8B-\allowbreak{}Thinking} & Qwen/Qwen3-\allowbreak{}VL-\allowbreak{}8B-\allowbreak{}Thinking (2592) & A \\
\texttt{glm-\allowbreak{}5v-\allowbreak{}turbo} & glm-\allowbreak{}5v-\allowbreak{}turbo (2592) & A \\
\texttt{gemini-\allowbreak{}2.5-\allowbreak{}flash} & gemini-\allowbreak{}2.5-\allowbreak{}flash (2592) & A \\
\texttt{glm-\allowbreak{}4.6v} & glm-\allowbreak{}4.6v (2592) & A \\
\texttt{kimi/\allowbreak{}kimi-\allowbreak{}k2.5} & kimi-\allowbreak{}k2.5 (2592) & A \\
\texttt{Qwen/\allowbreak{}Qwen3-\allowbreak{}VL-\allowbreak{}32B-\allowbreak{}Thinking} & Qwen/Qwen3-\allowbreak{}VL-\allowbreak{}32B-\allowbreak{}Thinking (2592) & A \\
\texttt{intern-\allowbreak{}s1-\allowbreak{}mini} & intern-\allowbreak{}s1-\allowbreak{}mini (2592) & B \\
\bottomrule
\end{tabular*}
\end{table*}

\begin{table*}[!t]
\centering
\caption{\textbf{Access dates, invalid outputs, and token accounting.} Dates are UTC month--day in 2026. Invalid and Length are counts for choice/judgment (C/J); Length counts responses that the provider reports as stopped by length, which need not mean an invalid answer. Prompt and Completion are mean provider-reported tokens per ordinary episode.}
\label{tab:simulation-inference}
\footnotesize
\setlength{\tabcolsep}{2pt}
\renewcommand{\arraystretch}{1.05}
\begin{tabular*}{\textwidth}{@{\extracolsep{\fill}}lrrrrrrr@{}}
\toprule
 & & \multicolumn{2}{c}{Invalid} & \multicolumn{2}{c}{Length} & \multicolumn{2}{c}{Mean tokens} \\
\cmidrule(lr){3-4}\cmidrule(lr){5-6}\cmidrule(l){7-8}
Model & UTC dates & C & J & C & J & Prompt & Completion \\
\midrule
GPT-5.6-Sol & 09-07--09-14 & 0 & 0 & 0 & 0 & 8628 & 433 \\
Claude Opus 5 & 09-10--09-14 & 0 & 0 & 1 & 0 & 10922 & 592 \\
Claude Sonnet 5 & 09-28--10-01 & 25 & 0 & 26 & 0 & 10956 & 738 \\
Gemini 2.5 Pro & 09-07--09-10 & 5 & 0 & 191 & 0 & 4404 & 3093 \\
GPT-4o & 09-07--09-09 & 0 & 0 & 0 & 0 & 7021 & 65 \\
Intern-S1 & 09-29--10-01 & 11 & 0 & 15 & 0 & 20181 & 979 \\
Intern-S1-Pro & 09-29--09-30 & 18 & 2 & 71 & 2 & 7953 & 1381 \\
Qwen3-VL-8B-Thinking & 09-25--09-27 & 2 & 1 & 0 & 0 & 7893 & 3620 \\
GLM-5V-Turbo & 09-10--09-16 & 1 & 3 & 0 & 0 & 9624 & 2147 \\
Gemini 2.5 Flash & 09-25--09-26 & 10 & 0 & 72 & 0 & 4404 & 2271 \\
GLM-4.6V & 09-17--09-18 & 0 & 0 & 0 & 0 & 9574 & 1061 \\
Kimi K2.5 & 09-16--09-16 & 0 & 27 & 1 & 0 & 10162 & 311 \\
Qwen3-VL-32B-Thinking & 09-14--09-17 & 0 & 0 & 0 & 0 & 7893 & 3474 \\
Intern-S1-Mini & 09-29--09-29 & 6 & 1 & 4 & 0 & 20181 & 899 \\
\bottomrule
\end{tabular*}
\par\vspace{2pt}\begin{minipage}{\textwidth}\footnotesize All $36{,}288$ MLLM records contain prompt/completion/total token fields. Tokenization and hidden reasoning accounting vary by service; these values are recorded usage, not a common measure of computation or a price estimate. Random uses no API and is omitted.\end{minipage}
\end{table*}

All fourteen MLLMs are queried through the same OpenAI-compatible client, with
the system and user messages built as in Appendix~\ref{app:prompts}.
Table~\ref{tab:simulation-model-ids} lists the requested identifiers and every
returned model string with its count. Endpoint A is a shared gateway used for
eleven models, and Endpoint B is the Intern-S1 service used for its three
variants. These service labels let us report differences in access without
exposing gateway addresses. A returned identifier only records what the
service reported, and we could not verify the upstream checkpoint, routing, or
architecture.

The original profile \texttt{eval\_v4\_compatible} passes one generation
parameter explicitly, \texttt{max\_completion\_tokens=8192}. Temperature,
top-$p$, seed, reasoning effort, and stop sequences are left to the service
defaults. The evaluator keeps one response per model and episode and does not
draw repeated samples to estimate stochastic variance. A transient request
error may be retried with the same parameters, but no response is ever
resampled because of its answer. The simulation and audit analyses leave out
invalid-answer retries, other protocols, and models outside the main roster,
and Appendix~\ref{app:controls} reports the four control protocols separately.
Random is the recorded pseudorandom run with seed $0$. It picks one of the two
numbered options uniformly and makes no API request.

Table~\ref{tab:simulation-inference} gives the access dates, invalid counts,
length finish counts, and mean token usage, and \texttt{simulation\_inference.json}
keeps the full counts with the distributions of endpoints, fingerprints,
service tiers, and returned names. GPT-4o, for example, returns three
identifiers, among them one dated August 2024 and one dated November 2024.
GPT-5.6-Sol returns a dated identifier, its unsuffixed alias, and a DataZone
alias. The pooled scores include all these variants, and we did not pick one
returned version after the fact. A changed identifier can reflect an alias or
routing, and the records cannot tell whether the weights changed. They do not
pin checkpoint hashes, quantization, upstream revisions, or the client
environment at evaluation time. Models whose names match public releases were
still evaluated as API services, so we cannot claim that they equal a local
checkpoint or share one reasoning configuration. Token counts reported by
providers include their own image accounting and, for some services, hidden
reasoning, so they do not measure computation uniformly. Without invoices or
historical prices we do not estimate monetary cost.

\section{Metrics and statistical analysis}
\label{app:statistics}

The unit of evaluation is the episode, and the $27{,}648$ steps are not treated
as independent samples. Every interval and paired comparison clusters on the
nuisance-pair identifier.

Figure~\ref{fig:teaser} is a conceptual illustration and not a plot of results.
Its object-recognition examples and mirror image motivate the question of
self-recognition and are not inputs of \method. The arm diagrams summarize the
two decision formats, and its responses are schematic, not verbatim
transcripts. In judgment the single visible arm carries a local index,
and that index says nothing about whether the arm is self. Model performance is
quantified in Table~\ref{tab:main-results} and in
Figures~\ref{fig:ptc-summary} and~\ref{fig:physical-recall}, and
Figure~\ref{fig:choice-nonself} offers a further view.

Scene-level rates in Table~\ref{tab:main-results} and in the text are the
equal-weight mean over the three difficulty levels of a scene. This equals
pooling $432$ episodes per format, or $216$ judgment episodes of one class.
Invalid responses stay in the denominator as errors. High self recall paired
with low non-self recall points to a permissive self criterion, and high self
recall alone does not show discrimination.

For Figure~\ref{fig:difficulty-trajectories}, accuracy in a scene uses all
$144$ episodes at one difficulty and format, and each recall uses the $72$
judgment episodes of its class in that scene. Each point is the
equal-weight mean of the three scene rates. This amounts to $432$ episodes for
an accuracy point and $216$ for a recall point, with invalid responses counted
as errors.

The intervals of the same figure come from a cluster bootstrap. Each replicate
draws $72$ complete nuisance pairs with replacement within each scene, and a
drawn pair brings both of its conditions. The same pair multiplicities apply to
all four models, three levels, and two formats. We then recompute the scene
means and their equal-weight average. With $5{,}000$ replicates and seed $2026$,
the interval runs from the $2.5$th to the $97.5$th percentile. These are
marginal pointwise $95\%$ intervals, not simultaneous bands or paired tests. The
$50\%$ line is the expected accuracy and class recall of uniform binary
guessing, and it is neither a fitted curve nor the realized Random baseline.

Audit intervals follow the same scene-stratified cluster design, here shared by
all fourteen models. Within each scene we resample $72$ base pairs and keep both
conditions, both formats, and all three levels. Every replicate recomputes
accuracy, APR, and LAA from the resampled counts, with the resampled number of
initially correct answers as the APR denominator. We again use $5{,}000$ draws,
seed $2026$, and the $2.5$th and $97.5$th percentiles. A replicate without any
initially correct answer leaves a conditional rate undefined, so it is dropped
and counted in the output files. This only matters for sparse class-specific
APR estimates and never for LAA, whose denominator is all episodes.
Table~\ref{tab:logic-audit} reports the LAA intervals, and the analysis files
also hold intervals for every scene--difficulty--format audit cell. None of
these intervals is adjusted for multiple comparisons.

\begin{table}[!t]
\centering
\caption{\textbf{Illustrative PTC scoring for one behavior pair.}
$1/0$ denote correct/incorrect answers. These are scoring examples,
not experimental observations.}
\label{tab:ptc-examples}
\footnotesize
\setlength{\tabcolsep}{6pt}
\renewcommand{\arraystretch}{1.05}
\begin{tabular}{@{}cccccc@{}}
\toprule
$c_1$ & $c_2$ & $j^+$ & $j^-$ & PTC & PTC$_4$ \\
\midrule
1 & 1 & 1 & 1 & 1 & 1 \\
1 & 1 & 1 & 0 & 0 & 0 \\
1 & 0 & 1 & 1 & $1/2$ & 0 \\
0 & 0 & 1 & 1 & 0 & 0 \\
\bottomrule
\end{tabular}
\par\vspace{2pt}
\begin{minipage}{\columnwidth}\footnotesize
The two choice positions reuse the same self/non-self judgments:
PTC$=(c_1+c_2)j^+j^-/2$; PTC$_4=c_1c_2j^+j^-$.
\end{minipage}
\end{table}

The same draws serve all fifteen rows of the original simulation table, Random
included, and also PTC. For a pair--level unit $v=(s,u,l)$, let
$c_{v1},c_{v2}$ indicate whether the two choice answers are correct and
$j_v^+,j_v^-$ whether the two judgments are correct. With $N=648$ units,
\begin{equation}
\begin{aligned}
\mathrm{PTC}&=\frac{1}{2N}\sum_v(c_{v1}+c_{v2})j_v^+j_v^-,\\
\mathrm{PTC}_4&=\frac{1}{N}\sum_v c_{v1}c_{v2}j_v^+j_v^-.
\end{aligned}
\end{equation}
The first estimator averages $1{,}296$ overlapping triplets and the second $648$
four-response sets, and neither treats repeated judgments or the three levels
as independent observations. Conditional transfer is the number of successful
triplets divided by the number of correct choices, and each replicate
recomputes it from complete resampled base pairs. Triplet PTC cannot exceed the
share of judgment pairs in which both classes are correct, so a model that
accepts every arm as self has zero PTC however well it chooses. Uniform
independent guessing gives $1/8$ for PTC and $1/16$ for PTC$_4$ in theory,
and the empirical Random row is reported separately.

For each of the fourteen MLLMs we test the accuracy difference
$\widehat\Delta=\widehat A_C-\widehat A_J$. The cluster draws give paired
replicates $\Delta_r^*$ and percentile intervals, and an approximate two-sided
bootstrap test centered on the null uses
\begin{equation}
p=\frac{1+\sum_{r=1}^{R}
\mathds{1}[|\Delta_r^*-\widehat\Delta|\geq|\widehat\Delta|]}{R+1},
\quad R=5{,}000.
\end{equation}
The Holm step-down adjustment runs over the fourteen format contrasts at
$\alpha=0.05$. It does not make the marginal intervals simultaneous.
Table~\ref{tab:format-tests} lists every contrast with its interval, raw $p$,
and adjusted $p$. The smallest attainable $p$ is $1/5{,}001$. These are
approximate sampling tests on the frozen set of episodes and do not estimate a
causal effect of the decision format.

Accuracy and the class and position recalls keep every original episode, and an
invalid answer earns no credit. The fractions of semantic self attributions and
of position predictions also divide by all episodes, and an invalid response
falls in neither category. Signal-detection measures use valid judgments only,
since an invalid output is neither a self nor a non-self decision. Let $h$ and
$f$ count self predictions on valid self and non-self episodes, and let
$n_+,n_-$ be the numbers of valid episodes in the two classes. With
$H=(h+0.5)/(n_++1)$ and $F=(f+0.5)/(n_-+1)$, we compute
\begin{equation}
d'=\Phi^{-1}(H)-\Phi^{-1}(F),\qquad
c=-\tfrac12[\Phi^{-1}(H)+\Phi^{-1}(F)].
\end{equation}
The half-count correction keeps both values finite when a rate is zero or one,
and a negative $c$ marks a permissive self criterion. Measures computed on valid
answers alone can complement, but never replace, the accuracy and recalls
computed on all episodes \citep{stanislaw1999calculation}.

For the nuisance slices we pool scenes and levels within each robot,
environment, and view. Within a format, every robot group and every environment
group holds $432$ episodes, every view group $648$, and each of the $18$ joint
combinations $72$. Worst-group accuracy is the lowest of the eighteen
joint-group rates, with no claim that the selected groups differ
significantly. The analysis files keep the full group counts and marginal
intervals, computed with the same scene-stratified resampling.
Replicates with an undefined conditional rate are dropped and counted.

\section{Complete simulation results}
\label{app:complete-simulation}
\begin{figure}[!t]
\centering
\includegraphics[width=\linewidth]{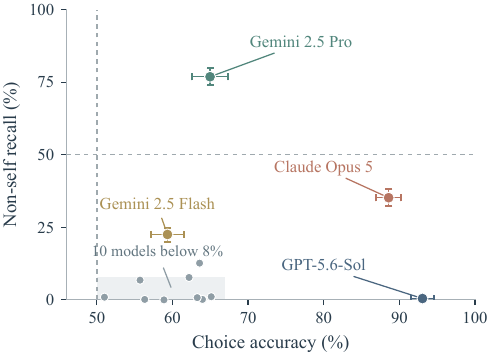}
\caption{\textbf{Relative selection and isolated rejection.} All fourteen
MLLMs are plotted at their recorded coordinates; coincident points overlap.
Four illustrative models have marginal $95\%$ pair-bootstrap intervals.
Dashed lines denote the theoretical $50\%$ binary reference.}
\label{fig:choice-nonself}
\end{figure}

\begin{figure*}[!t]
\centering
    \includegraphics[width=\linewidth]{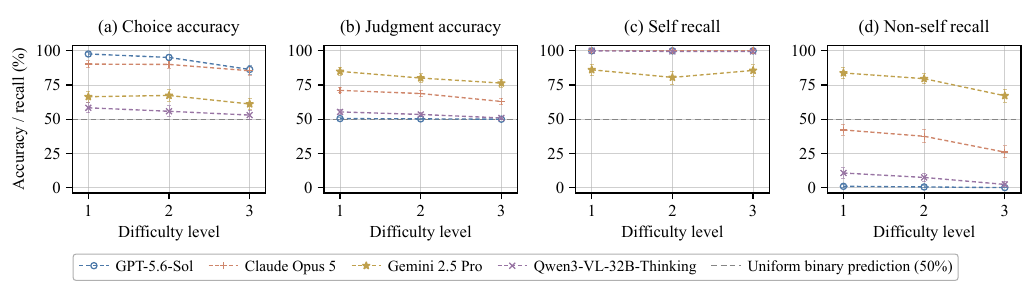}
    \caption{\textbf{Difficulty trajectories of four representative MLLMs.}
    Levels 1--3 progressively make non-self behavior more similar to self.
    Each point equally averages the three scenes: (a) choice accuracy,
    (b) judgment accuracy, and (c,d) self and non-self recall on judgment
    episodes. Each accuracy point uses $432$ episodes; each recall point uses
    $216$ class-specific episodes. Invalid outputs count as incorrect.
    Error bars show marginal $95\%$ percentile intervals from $5{,}000$
    scene-stratified nuisance-pair bootstrap samples. The gray dashed line is
    the theoretical $50\%$ uniform binary baseline, distinct from the measured
    Random row in Table~\ref{tab:main-results}.}
    \label{fig:difficulty-trajectories}
\end{figure*}

\makeatletter
\setlength{\@dblfptop}{0pt}
\setlength{\@dblfpsep}{4pt}
\setlength{\@dblfpbot}{0pt plus 1fil}
\makeatother

Every table in this appendix comes from the same $38{,}880$ original responses,
$2{,}592$ for each of the fourteen MLLMs and for Random.
Tables~\ref{tab:simulation-accuracy-s1} to~\ref{tab:simulation-accuracy-s3}
give the values and intervals of all $270$ accuracy cells by scene, difficulty,
and format, and Tables~\ref{tab:simulation-recall-s1}
to~\ref{tab:simulation-recall-s3} the self and non-self recalls of all $135$
judgment cells. PTC by cell, the format contrasts, position and semantic bias,
and the nuisance slices appear in Tables~\ref{tab:ptc-cells},
\ref{tab:format-tests}, \ref{tab:simulation-bias},
and~\ref{tab:simulation-nuisance}. Table~\ref{tab:ptc} reports overall PTC,
PTC$_4$, conditional transfer, and the accuracy intervals behind the outcome plot
of the main paper.

Figure~\ref{fig:choice-nonself} relates relative selection to isolated
rejection, and Figure~\ref{fig:difficulty-trajectories} follows four
representative models across levels. Figure~\ref{fig:ptc-outcomes} in the main
paper breaks down the triplets of all fifteen rows. The average decline with
level is descriptive, and a single model need not decline monotonically.

Nuisance variation does not remove the main asymmetry. The lowest joint-group
choice accuracy of GPT-5.6-Sol is $81.9\%$, yet its lowest judgment
accuracy is $50.0\%$. The two minima are $52.8\%$ and $68.1\%$ for Gemini 2.5
Pro and $86.1\%$ and $56.9\%$ for Claude Opus 5. They add to the
marginal slices, but the joint groups are too small to single out any nuisance
factor as a cause of errors.

Table~\ref{tab:length-accuracy} relates response length to accuracy. Mean
completion length runs from $68$ tokens for GPT-4o in choice to $5{,}841$
tokens for Qwen3-VL-32B-Thinking in choice. Across the fourteen models, the rank
correlation between mean length and accuracy is $-0.29$ in choice and $0.32$ in
judgment. Within a model, correct choice responses are shorter than incorrect
ones for $13$ of the $14$ models, and Claude Opus~5 is the only exception.
Because the comparison pools scenes, it mixes item difficulty with model
behavior. Completion tokens also include hidden reasoning for some providers and
cannot be compared across services.

\begin{table*}[!t]
\centering
\caption{\textbf{Response length and accuracy.} Mean provider-reported completion tokens and accuracy (\%) by format over the original $1{,}296$ choice and $1{,}296$ judgment episodes of each model. The last two columns give the mean completion tokens of correct and incorrect choice responses. Completion tokens include hidden reasoning for some providers and are not comparable across services. Rank correlations pool the fourteen models and are descriptive.}
\label{tab:length-accuracy}
\footnotesize
\setlength{\tabcolsep}{3pt}
\begin{tabular*}{\textwidth}{@{\extracolsep{\fill}}lrrrrrr@{}}
\toprule
 & \multicolumn{2}{c}{Mean completion tokens} & \multicolumn{2}{c}{Accuracy} & \multicolumn{2}{c}{Choice tokens} \\
\cmidrule(lr){2-3}\cmidrule(lr){4-5}\cmidrule(l){6-7}
Model & Choice & Judgment & Choice & Judgment & Correct & Incorrect \\
\midrule
GPT-5.6-Sol & 719 & 147 & 93.1 & 50.2 & 664 & 1457 \\
Claude Opus 5 & 817 & 367 & 88.6 & 67.6 & 827 & 740 \\
Claude Sonnet 5 & 1309 & 168 & 65.1 & 50.5 & 1176 & 1558 \\
Gemini 2.5 Pro & 4402 & 1783 & 65.0 & 80.5 & 4207 & 4766 \\
GPT-4o & 68 & 61 & 64.0 & 50.1 & 67 & 69 \\
Intern-S1 & 1358 & 601 & 64.0 & 50.1 & 1244 & 1560 \\
Intern-S1-Pro & 1898 & 863 & 63.6 & 53.5 & 1609 & 2403 \\
Qwen3-VL-8B-Thinking & 4588 & 2652 & 63.3 & 49.9 & 4318 & 5052 \\
GLM-5V-Turbo & 3453 & 841 & 62.2 & 53.7 & 3148 & 3955 \\
Gemini 2.5 Flash & 3229 & 1313 & 59.3 & 60.7 & 2838 & 3800 \\
GLM-4.6V & 1689 & 432 & 58.9 & 50.0 & 1643 & 1755 \\
Kimi K2.5 & 389 & 233 & 56.3 & 49.1 & 368 & 416 \\
Qwen3-VL-32B-Thinking & 5841 & 1107 & 55.7 & 53.2 & 5627 & 6112 \\
Intern-S1-Mini & 1158 & 640 & 51.0 & 50.2 & 1148 & 1168 \\
\bottomrule
\end{tabular*}
\end{table*}

\begin{table*}[!t]
\centering
\caption{\textbf{Cross-format consistency and original-accuracy intervals.} PTC requires one correct choice and both correct isolated judgments of matched behaviors. PTC$_4$ additionally requires choice to succeed at both target positions. Transfer is the probability that both judgments are correct, conditional on a correct choice.}
\label{tab:ptc}
\footnotesize
\setlength{\tabcolsep}{2pt}
\renewcommand{\arraystretch}{1.05}
\begin{tabular*}{\textwidth}{@{\extracolsep{\fill}}lrrrrr@{}}
\toprule
Model & Choice [$95\%$ CI] & Judgment [$95\%$ CI] & PTC [$95\%$ CI] & PTC$_4$ & Transfer \\
\midrule
GPT-5.6-Sol & 93.1 [91.5, 94.5] & 50.2 [50.0, 50.5] & 0.5 [0.0, 1.1] & 0.5 & 0.5 \\
Claude Opus 5 & 88.6 [86.9, 90.2] & 67.6 [66.1, 69.1] & 34.0 [31.3, 36.7] & 33.0 & 38.4 \\
Claude Sonnet 5 & 65.1 [62.6, 67.6] & 50.5 [50.2, 51.0] & 1.0 [0.3, 1.9] & 0.9 & 1.5 \\
Gemini 2.5 Pro & 65.0 [62.6, 67.4] & 80.5 [78.2, 82.6] & 43.9 [40.8, 47.0] & 31.6 & 67.6 \\
GPT-4o & 64.0 [61.8, 66.2] & 50.1 [50.0, 50.2] & 0.2 [0.0, 0.5] & 0.2 & 0.2 \\
Intern-S1 & 64.0 [61.9, 66.0] & 50.1 [50.0, 50.2] & 0.2 [0.0, 0.5] & 0.2 & 0.2 \\
Intern-S1-Pro & 63.6 [61.1, 66.2] & 53.5 [52.2, 55.0] & 9.5 [7.6, 11.5] & 7.4 & 14.9 \\
Qwen3-VL-8B-Thinking & 63.3 [60.8, 65.7] & 49.9 [49.4, 50.4] & 0.5 [0.1, 1.2] & 0.5 & 0.9 \\
GLM-5V-Turbo & 62.2 [59.8, 64.7] & 53.7 [52.9, 54.6] & 6.7 [5.1, 8.4] & 5.9 & 10.8 \\
Gemini 2.5 Flash & 59.3 [57.2, 61.5] & 60.7 [59.4, 62.0] & 18.3 [16.2, 20.4] & 14.5 & 30.8 \\
GLM-4.6V & 58.9 [56.9, 60.9] & 50.0 [50.0, 50.0] & 0.0 [0.0, 0.0] & 0.0 & 0.0 \\
Kimi K2.5 & 56.3 [53.6, 59.0] & 49.1 [48.5, 49.6] & 0.1 [0.0, 0.2] & 0.0 & 0.1 \\
Qwen3-VL-32B-Thinking & 55.7 [53.5, 57.9] & 53.2 [52.2, 54.3] & 5.2 [3.7, 6.9] & 3.9 & 9.3 \\
Intern-S1-Mini & 51.0 [48.5, 53.5] & 50.2 [49.7, 50.6] & 0.5 [0.1, 1.1] & 0.3 & 1.1 \\
Random & 50.3 [47.6, 53.2] & 51.6 [48.7, 54.6] & 13.3 [11.0, 15.7] & 6.6 & 26.5 \\
\bottomrule
\end{tabular*}
\par\vspace{2pt}\begin{minipage}{\textwidth}\footnotesize All rates are percentages. Per model: $1{,}296$ choices, $1{,}296$ judgments, $1{,}296$ overlapping PTC triplets, and $648$ four-response sets. Intervals resample $216$ base nuisance pairs, retaining all levels and formats. Random is the recorded seed-0 run; its theoretical PTC/PTC$_4$ expectations are $12.5\%/6.25\%$.\end{minipage}
\end{table*}

\begin{table*}[!t]
\centering
\caption{\textbf{Paired format differences.} $\Delta$ is choice minus judgment accuracy in percentage points. Intervals are marginal $95\%$ paired cluster-bootstrap intervals. $p$ is the two-sided zero-centered bootstrap test; $p_{\mathrm{Holm}}$ controls the family of fourteen model-wise comparisons.}
\label{tab:format-tests}
\footnotesize
\setlength{\tabcolsep}{2pt}
\renewcommand{\arraystretch}{1.05}
\begin{tabular*}{\textwidth}{@{\extracolsep{\fill}}lrrrr@{}}
\toprule
Model & $\Delta$ & [$95\%$ CI] & $p$ & $p_{\mathrm{Holm}}$ \\
\midrule
GPT-5.6-Sol & +42.8 & [+41.2, +44.3] & 0.0002 & 0.0028 \\
Claude Opus 5 & +21.0 & [+18.9, +23.1] & 0.0002 & 0.0028 \\
Claude Sonnet 5 & +14.6 & [+12.0, +17.1] & 0.0002 & 0.0028 \\
Gemini 2.5 Pro & -15.5 & [-18.8, -12.2] & 0.0002 & 0.0028 \\
GPT-4o & +14.0 & [+11.7, +16.1] & 0.0002 & 0.0028 \\
Intern-S1 & +13.9 & [+11.8, +15.9] & 0.0002 & 0.0028 \\
Intern-S1-Pro & +10.0 & [+7.3, +12.9] & 0.0002 & 0.0028 \\
Qwen3-VL-8B-Thinking & +13.3 & [+10.9, +15.7] & 0.0002 & 0.0028 \\
GLM-5V-Turbo & +8.5 & [+5.9, +11.0] & 0.0002 & 0.0028 \\
Gemini 2.5 Flash & -1.4 & [-3.6, +1.0] & 0.2637 & 0.5275 \\
GLM-4.6V & +8.9 & [+6.9, +10.9] & 0.0002 & 0.0028 \\
Kimi K2.5 & +7.3 & [+4.5, +10.0] & 0.0002 & 0.0028 \\
Qwen3-VL-32B-Thinking & +2.5 & [+0.2, +4.9] & 0.0490 & 0.1470 \\
Intern-S1-Mini & +0.8 & [-1.5, +3.3] & 0.5105 & 0.5275 \\
\bottomrule
\end{tabular*}
\par\vspace{2pt}\begin{minipage}{\textwidth}\footnotesize The same $5{,}000$ scene-stratified pair draws preserve both formats and all difficulties. The smallest attainable Monte Carlo $p$ is $1/5{,}001$; displayed $0.0002$ values are at that resolution. These tests concern the frozen API snapshot and do not establish invariance to prompt or backend changes.\end{minipage}
\end{table*}

\begin{table*}[!t]
\centering
\caption{\textbf{PTC by scene and difficulty.} Each cell uses $144$ overlapping triplets from $72$ behavior pairs. Values and bracketed marginal $95\%$ intervals are percentages.}
\label{tab:ptc-cells}
\footnotesize
\setlength{\tabcolsep}{2pt}
\renewcommand{\arraystretch}{1.05}
\begin{tabular*}{\textwidth}{@{\extracolsep{\fill}}lrrrrrrrrr@{}}
\toprule
 & \multicolumn{3}{c}{Scene 1} & \multicolumn{3}{c}{Scene 2} & \multicolumn{3}{c}{Scene 3} \\
\cmidrule(lr){2-4}\cmidrule(lr){5-7}\cmidrule(l){8-10}
Model & L1 & L2 & L3 & L1 & L2 & L3 & L1 & L2 & L3 \\
\midrule
GPT-5.6-Sol & \shortstack{2.8\\{\scriptsize [0.0, 6.9]}} & \shortstack{1.4\\{\scriptsize [0.0, 4.2]}} & \shortstack{0.0\\{\scriptsize [0.0, 0.0]}} & \shortstack{0.0\\{\scriptsize [0.0, 0.0]}} & \shortstack{0.0\\{\scriptsize [0.0, 0.0]}} & \shortstack{0.0\\{\scriptsize [0.0, 0.0]}} & \shortstack{0.0\\{\scriptsize [0.0, 0.0]}} & \shortstack{0.0\\{\scriptsize [0.0, 0.0]}} & \shortstack{0.0\\{\scriptsize [0.0, 0.0]}} \\
Claude Opus 5 & \shortstack{97.2\\{\scriptsize [93.8, 100.0]}} & \shortstack{81.9\\{\scriptsize [72.2, 90.3]}} & \shortstack{65.3\\{\scriptsize [54.2, 75.7]}} & \shortstack{16.7\\{\scriptsize [8.3, 25.0]}} & \shortstack{19.4\\{\scriptsize [11.1, 28.5]}} & \shortstack{10.4\\{\scriptsize [4.2, 17.4]}} & \shortstack{7.6\\{\scriptsize [2.8, 13.2]}} & \shortstack{7.6\\{\scriptsize [2.8, 13.9]}} & \shortstack{0.0\\{\scriptsize [0.0, 0.0]}} \\
Claude Sonnet 5 & \shortstack{8.3\\{\scriptsize [2.8, 15.3]}} & \shortstack{0.7\\{\scriptsize [0.0, 2.1]}} & \shortstack{0.0\\{\scriptsize [0.0, 0.0]}} & \shortstack{0.0\\{\scriptsize [0.0, 0.0]}} & \shortstack{0.0\\{\scriptsize [0.0, 0.0]}} & \shortstack{0.0\\{\scriptsize [0.0, 0.0]}} & \shortstack{0.0\\{\scriptsize [0.0, 0.0]}} & \shortstack{0.0\\{\scriptsize [0.0, 0.0]}} & \shortstack{0.0\\{\scriptsize [0.0, 0.0]}} \\
Gemini 2.5 Pro & \shortstack{88.2\\{\scriptsize [81.9, 93.8]}} & \shortstack{80.6\\{\scriptsize [72.9, 87.5]}} & \shortstack{67.4\\{\scriptsize [58.3, 76.4]}} & \shortstack{27.1\\{\scriptsize [19.4, 35.4]}} & \shortstack{20.8\\{\scriptsize [13.2, 29.2]}} & \shortstack{10.4\\{\scriptsize [4.9, 16.7]}} & \shortstack{35.4\\{\scriptsize [27.1, 44.4]}} & \shortstack{35.4\\{\scriptsize [27.1, 44.4]}} & \shortstack{29.9\\{\scriptsize [21.5, 38.2]}} \\
GPT-4o & \shortstack{1.4\\{\scriptsize [0.0, 4.2]}} & \shortstack{0.0\\{\scriptsize [0.0, 0.0]}} & \shortstack{0.0\\{\scriptsize [0.0, 0.0]}} & \shortstack{0.0\\{\scriptsize [0.0, 0.0]}} & \shortstack{0.0\\{\scriptsize [0.0, 0.0]}} & \shortstack{0.0\\{\scriptsize [0.0, 0.0]}} & \shortstack{0.0\\{\scriptsize [0.0, 0.0]}} & \shortstack{0.0\\{\scriptsize [0.0, 0.0]}} & \shortstack{0.0\\{\scriptsize [0.0, 0.0]}} \\
Intern-S1 & \shortstack{1.4\\{\scriptsize [0.0, 4.2]}} & \shortstack{0.0\\{\scriptsize [0.0, 0.0]}} & \shortstack{0.0\\{\scriptsize [0.0, 0.0]}} & \shortstack{0.0\\{\scriptsize [0.0, 0.0]}} & \shortstack{0.0\\{\scriptsize [0.0, 0.0]}} & \shortstack{0.0\\{\scriptsize [0.0, 0.0]}} & \shortstack{0.0\\{\scriptsize [0.0, 0.0]}} & \shortstack{0.0\\{\scriptsize [0.0, 0.0]}} & \shortstack{0.0\\{\scriptsize [0.0, 0.0]}} \\
Intern-S1-Pro & \shortstack{33.3\\{\scriptsize [22.9, 43.8]}} & \shortstack{24.3\\{\scriptsize [15.3, 34.0]}} & \shortstack{8.3\\{\scriptsize [2.8, 14.6]}} & \shortstack{4.2\\{\scriptsize [0.7, 9.0]}} & \shortstack{6.2\\{\scriptsize [2.1, 11.1]}} & \shortstack{2.8\\{\scriptsize [0.0, 6.2]}} & \shortstack{0.7\\{\scriptsize [0.0, 2.1]}} & \shortstack{0.7\\{\scriptsize [0.0, 2.1]}} & \shortstack{4.9\\{\scriptsize [0.7, 10.4]}} \\
Qwen3-VL-8B-Thinking & \shortstack{1.4\\{\scriptsize [0.0, 4.2]}} & \shortstack{1.4\\{\scriptsize [0.0, 4.2]}} & \shortstack{0.0\\{\scriptsize [0.0, 0.0]}} & \shortstack{1.4\\{\scriptsize [0.0, 4.2]}} & \shortstack{0.0\\{\scriptsize [0.0, 0.0]}} & \shortstack{0.7\\{\scriptsize [0.0, 2.1]}} & \shortstack{0.0\\{\scriptsize [0.0, 0.0]}} & \shortstack{0.0\\{\scriptsize [0.0, 0.0]}} & \shortstack{0.0\\{\scriptsize [0.0, 0.0]}} \\
GLM-5V-Turbo & \shortstack{32.6\\{\scriptsize [22.9, 43.1]}} & \shortstack{22.9\\{\scriptsize [13.9, 32.6]}} & \shortstack{4.2\\{\scriptsize [0.7, 9.0]}} & \shortstack{0.0\\{\scriptsize [0.0, 0.0]}} & \shortstack{0.0\\{\scriptsize [0.0, 0.0]}} & \shortstack{0.7\\{\scriptsize [0.0, 2.1]}} & \shortstack{0.0\\{\scriptsize [0.0, 0.0]}} & \shortstack{0.0\\{\scriptsize [0.0, 0.0]}} & \shortstack{0.0\\{\scriptsize [0.0, 0.0]}} \\
Gemini 2.5 Flash & \shortstack{73.6\\{\scriptsize [64.6, 81.9]}} & \shortstack{59.7\\{\scriptsize [50.0, 69.4]}} & \shortstack{25.7\\{\scriptsize [16.7, 34.7]}} & \shortstack{1.4\\{\scriptsize [0.0, 3.5]}} & \shortstack{0.0\\{\scriptsize [0.0, 0.0]}} & \shortstack{0.0\\{\scriptsize [0.0, 0.0]}} & \shortstack{0.7\\{\scriptsize [0.0, 2.1]}} & \shortstack{3.5\\{\scriptsize [0.7, 7.6]}} & \shortstack{0.0\\{\scriptsize [0.0, 0.0]}} \\
GLM-4.6V & \shortstack{0.0\\{\scriptsize [0.0, 0.0]}} & \shortstack{0.0\\{\scriptsize [0.0, 0.0]}} & \shortstack{0.0\\{\scriptsize [0.0, 0.0]}} & \shortstack{0.0\\{\scriptsize [0.0, 0.0]}} & \shortstack{0.0\\{\scriptsize [0.0, 0.0]}} & \shortstack{0.0\\{\scriptsize [0.0, 0.0]}} & \shortstack{0.0\\{\scriptsize [0.0, 0.0]}} & \shortstack{0.0\\{\scriptsize [0.0, 0.0]}} & \shortstack{0.0\\{\scriptsize [0.0, 0.0]}} \\
Kimi K2.5 & \shortstack{0.7\\{\scriptsize [0.0, 2.1]}} & \shortstack{0.0\\{\scriptsize [0.0, 0.0]}} & \shortstack{0.0\\{\scriptsize [0.0, 0.0]}} & \shortstack{0.0\\{\scriptsize [0.0, 0.0]}} & \shortstack{0.0\\{\scriptsize [0.0, 0.0]}} & \shortstack{0.0\\{\scriptsize [0.0, 0.0]}} & \shortstack{0.0\\{\scriptsize [0.0, 0.0]}} & \shortstack{0.0\\{\scriptsize [0.0, 0.0]}} & \shortstack{0.0\\{\scriptsize [0.0, 0.0]}} \\
Qwen3-VL-32B-Thinking & \shortstack{24.3\\{\scriptsize [15.3, 34.0]}} & \shortstack{16.0\\{\scriptsize [9.0, 23.6]}} & \shortstack{4.9\\{\scriptsize [1.4, 9.7]}} & \shortstack{0.0\\{\scriptsize [0.0, 0.0]}} & \shortstack{0.0\\{\scriptsize [0.0, 0.0]}} & \shortstack{0.0\\{\scriptsize [0.0, 0.0]}} & \shortstack{1.4\\{\scriptsize [0.0, 4.2]}} & \shortstack{0.0\\{\scriptsize [0.0, 0.0]}} & \shortstack{0.0\\{\scriptsize [0.0, 0.0]}} \\
Intern-S1-Mini & \shortstack{1.4\\{\scriptsize [0.0, 4.2]}} & \shortstack{0.0\\{\scriptsize [0.0, 0.0]}} & \shortstack{0.0\\{\scriptsize [0.0, 0.0]}} & \shortstack{0.0\\{\scriptsize [0.0, 0.0]}} & \shortstack{0.0\\{\scriptsize [0.0, 0.0]}} & \shortstack{1.4\\{\scriptsize [0.0, 4.2]}} & \shortstack{0.0\\{\scriptsize [0.0, 0.0]}} & \shortstack{0.7\\{\scriptsize [0.0, 2.1]}} & \shortstack{1.4\\{\scriptsize [0.0, 3.5]}} \\
Random & \shortstack{12.5\\{\scriptsize [6.2, 19.4]}} & \shortstack{10.4\\{\scriptsize [5.6, 16.0]}} & \shortstack{9.0\\{\scriptsize [4.2, 14.6]}} & \shortstack{16.0\\{\scriptsize [9.0, 23.6]}} & \shortstack{16.0\\{\scriptsize [9.0, 23.6]}} & \shortstack{11.1\\{\scriptsize [4.9, 18.1]}} & \shortstack{14.6\\{\scriptsize [8.3, 21.5]}} & \shortstack{19.4\\{\scriptsize [11.8, 27.8]}} & \shortstack{11.1\\{\scriptsize [6.2, 16.7]}} \\
\bottomrule
\end{tabular*}
\end{table*}

\begin{table*}[!t]
\centering
\caption{\textbf{Prediction bias and validity.} Choice recalls $R_1,R_2$ condition on the true target position; $P_1$ is the fraction of all choices predicting position 1. Judgment Self is the fraction of all judgments predicting the semantic self option. Invalid is the percentage of invalid outputs. $d'$ and criterion $c$ use only valid binary judgments with half-count correction.}
\label{tab:simulation-bias}
\footnotesize
\setlength{\tabcolsep}{2pt}
\renewcommand{\arraystretch}{1.05}
\begin{tabular*}{\textwidth}{@{\extracolsep{\fill}}lrrrrrrrr@{}}
\toprule
 & \multicolumn{4}{c}{Choice} & \multicolumn{4}{c}{Judgment} \\
\cmidrule(lr){2-5}\cmidrule(l){6-9}
Model & $R_1$ & $R_2$ & $P_1$ & Invalid & Self & Invalid & $d'$ & $c$ \\
\midrule
GPT-5.6-Sol & 93.7 & 92.4 & 50.6 & 0.0 & 99.8 & 0.0 & 0.62 & -2.86 \\
Claude Opus 5 & 85.8 & 91.4 & 47.2 & 0.0 & 82.4 & 0.0 & 2.79 & -1.77 \\
Claude Sonnet 5 & 54.2 & 76.1 & 38.3 & 1.9 & 99.5 & 0.0 & 0.90 & -2.72 \\
Gemini 2.5 Pro & 67.6 & 62.3 & 52.5 & 0.4 & 53.6 & 0.0 & 1.73 & -0.13 \\
GPT-4o & 45.5 & 82.6 & 31.5 & 0.0 & 99.9 & 0.0 & 0.33 & -3.00 \\
Intern-S1 & 78.1 & 49.8 & 63.7 & 0.8 & 99.9 & 0.0 & 0.33 & -3.00 \\
Intern-S1-Pro & 62.0 & 65.1 & 47.6 & 1.4 & 90.9 & 0.2 & 0.47 & -1.38 \\
Qwen3-VL-8B-Thinking & 69.0 & 57.6 & 55.6 & 0.2 & 99.1 & 0.1 & -0.06 & -2.36 \\
GLM-5V-Turbo & 66.2 & 58.2 & 53.9 & 0.1 & 95.8 & 0.2 & 1.41 & -2.13 \\
Gemini 2.5 Flash & 87.7 & 31.0 & 78.1 & 0.8 & 88.2 & 0.0 & 1.52 & -1.51 \\
GLM-4.6V & 87.8 & 29.9 & 78.9 & 0.0 & 100.0 & 0.0 & 0.00 & -3.17 \\
Kimi K2.5 & 65.6 & 47.1 & 59.3 & 0.0 & 97.8 & 2.1 & 0.34 & -2.99 \\
Qwen3-VL-32B-Thinking & 81.2 & 30.2 & 75.5 & 0.0 & 96.5 & 0.0 & 1.18 & -2.08 \\
Intern-S1-Mini & 70.7 & 31.3 & 69.6 & 0.5 & 99.2 & 0.1 & 0.22 & -2.44 \\
Random & 50.5 & 50.2 & 50.2 & 0.0 & 51.6 & 0.0 & 0.08 & -0.04 \\
\bottomrule
\end{tabular*}
\par\vspace{2pt}\begin{minipage}{\textwidth}\footnotesize Rates are percentages; $d'$ and $c$ are dimensionless. Invalid answers remain incorrect in all accuracy/recall denominators; they enter neither semantic prediction category. Signal-detection statistics are conditional diagnostics, not replacements for all-episode performance.\end{minipage}
\end{table*}

\begin{table*}[!t]
\centering
\caption{\textbf{Nuisance-factor slices and worst-group accuracy.} C/J denote choice/judgment. Marginal slices pool scenes and difficulties; Worst is the minimum across the $18$ joint robot--environment--camera groups within a format. All values are percentages.}
\label{tab:simulation-nuisance}
\footnotesize
\setlength{\tabcolsep}{2pt}
\renewcommand{\arraystretch}{1.05}
\begin{tabular*}{\textwidth}{@{\extracolsep{\fill}}llrrrrrrrrr@{}}
\toprule
 & & \multicolumn{3}{c}{Robot} & \multicolumn{3}{c}{Environment} & \multicolumn{2}{c}{View} & \\
\cmidrule(lr){3-5}\cmidrule(lr){6-8}\cmidrule(lr){9-10}
Model & & Cobotta & Panda & UR5 & Assembly & Inspection & Lab & Front & Overhead & Worst \\
\midrule
GPT-5.6-Sol & C & 92.8 & 95.4 & 91.0 & 93.3 & 93.5 & 92.4 & 94.9 & 91.2 & 81.9 \\
 & J & 50.5 & 50.0 & 50.2 & 50.2 & 50.5 & 50.0 & 50.2 & 50.3 & 50.0 \\
Claude Opus 5 & C & 88.4 & 89.1 & 88.2 & 88.4 & 90.0 & 87.3 & 87.5 & 89.7 & 86.1 \\
 & J & 63.7 & 65.0 & 74.1 & 66.9 & 68.3 & 67.6 & 66.8 & 68.4 & 56.9 \\
Claude Sonnet 5 & C & 66.2 & 64.8 & 64.4 & 65.0 & 65.5 & 64.8 & 63.9 & 66.4 & 56.9 \\
 & J & 50.2 & 50.2 & 51.2 & 50.9 & 50.0 & 50.7 & 50.8 & 50.3 & 50.0 \\
Gemini 2.5 Pro & C & 61.8 & 66.2 & 66.9 & 65.5 & 64.6 & 64.8 & 68.2 & 61.7 & 52.8 \\
 & J & 78.2 & 82.9 & 80.3 & 79.4 & 80.6 & 81.5 & 81.0 & 79.9 & 68.1 \\
GPT-4o & C & 63.0 & 64.8 & 64.4 & 62.5 & 67.4 & 62.3 & 63.1 & 65.0 & 54.2 \\
 & J & 50.2 & 50.0 & 50.0 & 50.2 & 50.0 & 50.0 & 50.0 & 50.2 & 50.0 \\
Intern-S1 & C & 60.9 & 65.0 & 66.0 & 62.5 & 65.5 & 63.9 & 62.7 & 65.3 & 56.9 \\
 & J & 50.0 & 50.2 & 50.0 & 50.2 & 50.0 & 50.0 & 50.0 & 50.2 & 50.0 \\
Intern-S1-Pro & C & 62.7 & 65.5 & 62.5 & 64.8 & 65.3 & 60.6 & 61.7 & 65.4 & 50.0 \\
 & J & 53.5 & 53.9 & 53.2 & 53.5 & 53.7 & 53.5 & 52.8 & 54.3 & 48.6 \\
Qwen3-VL-8B-Thinking & C & 59.3 & 64.8 & 65.7 & 62.0 & 65.3 & 62.5 & 63.6 & 63.0 & 47.2 \\
 & J & 49.8 & 50.0 & 50.0 & 49.5 & 50.0 & 50.2 & 50.2 & 49.7 & 48.6 \\
GLM-5V-Turbo & C & 63.0 & 63.0 & 60.6 & 62.7 & 59.7 & 64.1 & 62.2 & 62.2 & 51.4 \\
 & J & 53.7 & 52.8 & 54.6 & 53.7 & 53.9 & 53.5 & 52.5 & 54.9 & 50.0 \\
Gemini 2.5 Flash & C & 56.2 & 60.4 & 61.3 & 57.4 & 61.8 & 58.8 & 55.2 & 63.4 & 47.2 \\
 & J & 57.4 & 62.7 & 62.0 & 60.2 & 61.1 & 60.9 & 60.0 & 61.4 & 51.4 \\
GLM-4.6V & C & 57.6 & 60.4 & 58.6 & 60.6 & 58.8 & 57.2 & 59.0 & 58.8 & 52.8 \\
 & J & 50.0 & 50.0 & 50.0 & 50.0 & 50.0 & 50.0 & 50.0 & 50.0 & 50.0 \\
Kimi K2.5 & C & 55.3 & 53.5 & 60.2 & 53.0 & 55.6 & 60.4 & 56.3 & 56.3 & 45.8 \\
 & J & 49.5 & 48.6 & 49.1 & 49.5 & 49.1 & 48.6 & 49.2 & 48.9 & 45.8 \\
Qwen3-VL-32B-Thinking & C & 54.9 & 59.7 & 52.5 & 54.2 & 54.9 & 58.1 & 56.5 & 54.9 & 47.2 \\
 & J & 52.1 & 52.8 & 54.9 & 54.6 & 52.1 & 53.0 & 52.5 & 54.0 & 50.0 \\
Intern-S1-Mini & C & 48.8 & 50.2 & 53.9 & 51.9 & 48.4 & 52.8 & 52.3 & 49.7 & 40.3 \\
 & J & 50.0 & 50.0 & 50.5 & 50.0 & 50.0 & 50.5 & 50.0 & 50.3 & 48.6 \\
Random & C & 48.8 & 50.5 & 51.6 & 48.6 & 50.9 & 51.4 & 47.4 & 53.2 & 43.1 \\
 & J & 51.4 & 50.0 & 53.5 & 48.8 & 51.9 & 54.2 & 51.2 & 52.0 & 38.9 \\
\bottomrule
\end{tabular*}
\par\vspace{2pt}\begin{minipage}{\textwidth}\footnotesize Robot/environment marginal groups contain $432$ episodes per format, view groups $648$, and joint groups $72$. The JSON/CSV companion records counts and intervals for every marginal and joint group. Worst groups are selected descriptively, not claimed to differ significantly.\end{minipage}
\end{table*}

\begin{table*}[!t]
\centering
\caption{\textbf{Complete Scene 1 answer accuracy.} Each entry uses $144$ ordinary episodes. Brackets give marginal $95\%$ nuisance-pair bootstrap intervals; all values are percentages.}
\label{tab:simulation-accuracy-s1}
\footnotesize
\setlength{\tabcolsep}{2pt}
\renewcommand{\arraystretch}{1.05}
\begin{tabular*}{\textwidth}{@{\extracolsep{\fill}}lrrrrrr@{}}
\toprule
 & \multicolumn{3}{c}{Choice} & \multicolumn{3}{c}{Judgment} \\
\cmidrule(lr){2-4}\cmidrule(l){5-7}
Model & L1 & L2 & L3 & L1 & L2 & L3 \\
\midrule
GPT-5.6-Sol & \shortstack{100.0\\{\scriptsize [100.0, 100.0]}} & \shortstack{100.0\\{\scriptsize [100.0, 100.0]}} & \shortstack{98.6\\{\scriptsize [96.5, 100.0]}} & \shortstack{51.4\\{\scriptsize [50.0, 53.5]}} & \shortstack{50.7\\{\scriptsize [50.0, 52.1]}} & \shortstack{50.0\\{\scriptsize [50.0, 50.0]}} \\
Claude Opus 5 & \shortstack{98.6\\{\scriptsize [96.5, 100.0]}} & \shortstack{100.0\\{\scriptsize [100.0, 100.0]}} & \shortstack{98.6\\{\scriptsize [96.5, 100.0]}} & \shortstack{99.3\\{\scriptsize [97.9, 100.0]}} & \shortstack{91.0\\{\scriptsize [86.1, 95.1]}} & \shortstack{83.3\\{\scriptsize [77.8, 88.9]}} \\
Claude Sonnet 5 & \shortstack{95.8\\{\scriptsize [92.4, 98.6]}} & \shortstack{88.2\\{\scriptsize [82.6, 93.1]}} & \shortstack{75.7\\{\scriptsize [68.8, 81.9]}} & \shortstack{54.2\\{\scriptsize [51.4, 57.6]}} & \shortstack{50.7\\{\scriptsize [50.0, 52.1]}} & \shortstack{50.0\\{\scriptsize [50.0, 50.0]}} \\
Gemini 2.5 Pro & \shortstack{91.7\\{\scriptsize [86.8, 95.8]}} & \shortstack{86.8\\{\scriptsize [81.2, 91.7]}} & \shortstack{77.1\\{\scriptsize [69.4, 84.0]}} & \shortstack{97.9\\{\scriptsize [95.1, 100.0]}} & \shortstack{95.8\\{\scriptsize [92.4, 98.6]}} & \shortstack{94.4\\{\scriptsize [90.3, 97.9]}} \\
GPT-4o & \shortstack{95.1\\{\scriptsize [91.7, 97.9]}} & \shortstack{89.6\\{\scriptsize [84.7, 94.4]}} & \shortstack{77.8\\{\scriptsize [71.5, 83.3]}} & \shortstack{50.7\\{\scriptsize [50.0, 52.1]}} & \shortstack{50.0\\{\scriptsize [50.0, 50.0]}} & \shortstack{50.0\\{\scriptsize [50.0, 50.0]}} \\
Intern-S1 & \shortstack{96.5\\{\scriptsize [93.1, 99.3]}} & \shortstack{94.4\\{\scriptsize [91.0, 97.9]}} & \shortstack{85.4\\{\scriptsize [78.5, 91.7]}} & \shortstack{50.7\\{\scriptsize [50.0, 52.1]}} & \shortstack{50.0\\{\scriptsize [50.0, 50.0]}} & \shortstack{50.0\\{\scriptsize [50.0, 50.0]}} \\
Intern-S1-Pro & \shortstack{87.5\\{\scriptsize [81.9, 92.4]}} & \shortstack{84.0\\{\scriptsize [78.5, 89.6]}} & \shortstack{81.9\\{\scriptsize [76.4, 87.5]}} & \shortstack{68.1\\{\scriptsize [62.5, 73.6]}} & \shortstack{62.5\\{\scriptsize [56.9, 68.1]}} & \shortstack{52.1\\{\scriptsize [47.2, 56.9]}} \\
Qwen3-VL-8B-Thinking & \shortstack{90.3\\{\scriptsize [84.7, 95.1]}} & \shortstack{84.0\\{\scriptsize [78.5, 89.6]}} & \shortstack{83.3\\{\scriptsize [77.8, 88.9]}} & \shortstack{50.7\\{\scriptsize [50.0, 52.1]}} & \shortstack{50.0\\{\scriptsize [47.9, 52.1]}} & \shortstack{47.9\\{\scriptsize [45.1, 50.0]}} \\
GLM-5V-Turbo & \shortstack{91.7\\{\scriptsize [86.8, 95.8]}} & \shortstack{90.3\\{\scriptsize [84.7, 95.1]}} & \shortstack{81.9\\{\scriptsize [75.7, 87.5]}} & \shortstack{68.1\\{\scriptsize [62.5, 73.6]}} & \shortstack{63.2\\{\scriptsize [58.3, 68.1]}} & \shortstack{52.8\\{\scriptsize [50.7, 55.6]}} \\
Gemini 2.5 Flash & \shortstack{84.7\\{\scriptsize [79.2, 89.6]}} & \shortstack{81.2\\{\scriptsize [75.7, 86.8]}} & \shortstack{72.2\\{\scriptsize [65.3, 79.2]}} & \shortstack{91.7\\{\scriptsize [87.5, 95.8]}} & \shortstack{86.1\\{\scriptsize [80.6, 91.0]}} & \shortstack{68.1\\{\scriptsize [62.5, 73.6]}} \\
GLM-4.6V & \shortstack{74.3\\{\scriptsize [67.4, 80.6]}} & \shortstack{70.1\\{\scriptsize [63.9, 76.4]}} & \shortstack{68.8\\{\scriptsize [62.5, 75.0]}} & \shortstack{50.0\\{\scriptsize [50.0, 50.0]}} & \shortstack{50.0\\{\scriptsize [50.0, 50.0]}} & \shortstack{50.0\\{\scriptsize [50.0, 50.0]}} \\
Kimi K2.5 & \shortstack{60.4\\{\scriptsize [52.1, 68.8]}} & \shortstack{61.8\\{\scriptsize [54.2, 69.4]}} & \shortstack{61.8\\{\scriptsize [54.2, 69.4]}} & \shortstack{50.0\\{\scriptsize [47.9, 52.1]}} & \shortstack{48.6\\{\scriptsize [46.5, 50.0]}} & \shortstack{49.3\\{\scriptsize [47.9, 50.0]}} \\
Qwen3-VL-32B-Thinking & \shortstack{82.6\\{\scriptsize [76.4, 88.9]}} & \shortstack{70.8\\{\scriptsize [63.2, 77.8]}} & \shortstack{65.3\\{\scriptsize [57.6, 72.9]}} & \shortstack{65.3\\{\scriptsize [59.7, 70.8]}} & \shortstack{61.1\\{\scriptsize [56.2, 66.0]}} & \shortstack{53.5\\{\scriptsize [50.7, 56.9]}} \\
Intern-S1-Mini & \shortstack{58.3\\{\scriptsize [51.4, 65.3]}} & \shortstack{51.4\\{\scriptsize [44.4, 58.3]}} & \shortstack{56.9\\{\scriptsize [48.6, 65.3]}} & \shortstack{51.4\\{\scriptsize [50.0, 53.5]}} & \shortstack{49.3\\{\scriptsize [47.9, 50.0]}} & \shortstack{49.3\\{\scriptsize [47.9, 50.0]}} \\
Random & \shortstack{47.9\\{\scriptsize [41.0, 55.6]}} & \shortstack{43.8\\{\scriptsize [36.1, 51.4]}} & \shortstack{53.5\\{\scriptsize [45.1, 61.8]}} & \shortstack{47.2\\{\scriptsize [38.9, 55.6]}} & \shortstack{53.5\\{\scriptsize [45.8, 61.1]}} & \shortstack{47.9\\{\scriptsize [40.3, 55.6]}} \\
\bottomrule
\end{tabular*}
\end{table*}
\begin{table*}[!t]
\centering
\caption{\textbf{Complete Scene 2 answer accuracy.} Each entry uses $144$ ordinary episodes. Brackets give marginal $95\%$ nuisance-pair bootstrap intervals; all values are percentages.}
\label{tab:simulation-accuracy-s2}
\footnotesize
\setlength{\tabcolsep}{2pt}
\renewcommand{\arraystretch}{1.05}
\begin{tabular*}{\textwidth}{@{\extracolsep{\fill}}lrrrrrr@{}}
\toprule
 & \multicolumn{3}{c}{Choice} & \multicolumn{3}{c}{Judgment} \\
\cmidrule(lr){2-4}\cmidrule(l){5-7}
Model & L1 & L2 & L3 & L1 & L2 & L3 \\
\midrule
GPT-5.6-Sol & \shortstack{93.8\\{\scriptsize [88.9, 97.2]}} & \shortstack{91.7\\{\scriptsize [86.1, 96.5]}} & \shortstack{77.1\\{\scriptsize [69.4, 84.0]}} & \shortstack{50.0\\{\scriptsize [50.0, 50.0]}} & \shortstack{50.0\\{\scriptsize [50.0, 50.0]}} & \shortstack{50.0\\{\scriptsize [50.0, 50.0]}} \\
Claude Opus 5 & \shortstack{85.4\\{\scriptsize [79.9, 91.0]}} & \shortstack{85.4\\{\scriptsize [79.9, 91.0]}} & \shortstack{75.0\\{\scriptsize [68.1, 81.9]}} & \shortstack{59.0\\{\scriptsize [54.9, 63.9]}} & \shortstack{61.1\\{\scriptsize [56.2, 66.0]}} & \shortstack{55.6\\{\scriptsize [52.1, 59.0]}} \\
Claude Sonnet 5 & \shortstack{53.5\\{\scriptsize [45.8, 61.1]}} & \shortstack{56.9\\{\scriptsize [49.3, 64.6]}} & \shortstack{58.3\\{\scriptsize [50.7, 66.0]}} & \shortstack{50.0\\{\scriptsize [50.0, 50.0]}} & \shortstack{50.0\\{\scriptsize [50.0, 50.0]}} & \shortstack{50.0\\{\scriptsize [50.0, 50.0]}} \\
Gemini 2.5 Pro & \shortstack{50.7\\{\scriptsize [43.1, 58.3]}} & \shortstack{57.6\\{\scriptsize [50.0, 65.3]}} & \shortstack{50.7\\{\scriptsize [43.8, 57.6]}} & \shortstack{75.7\\{\scriptsize [69.4, 81.9]}} & \shortstack{65.3\\{\scriptsize [58.3, 71.5]}} & \shortstack{56.9\\{\scriptsize [51.4, 62.5]}} \\
GPT-4o & \shortstack{52.1\\{\scriptsize [45.1, 59.0]}} & \shortstack{55.6\\{\scriptsize [47.9, 63.2]}} & \shortstack{57.6\\{\scriptsize [51.4, 63.9]}} & \shortstack{50.0\\{\scriptsize [50.0, 50.0]}} & \shortstack{50.0\\{\scriptsize [50.0, 50.0]}} & \shortstack{50.0\\{\scriptsize [50.0, 50.0]}} \\
Intern-S1 & \shortstack{47.2\\{\scriptsize [39.6, 54.2]}} & \shortstack{49.3\\{\scriptsize [41.7, 56.2]}} & \shortstack{54.2\\{\scriptsize [47.2, 60.4]}} & \shortstack{50.0\\{\scriptsize [50.0, 50.0]}} & \shortstack{50.0\\{\scriptsize [50.0, 50.0]}} & \shortstack{50.0\\{\scriptsize [50.0, 50.0]}} \\
Intern-S1-Pro & \shortstack{53.5\\{\scriptsize [45.8, 61.1]}} & \shortstack{60.4\\{\scriptsize [53.5, 67.4]}} & \shortstack{54.2\\{\scriptsize [46.5, 61.8]}} & \shortstack{48.6\\{\scriptsize [44.4, 52.8]}} & \shortstack{52.1\\{\scriptsize [47.9, 56.9]}} & \shortstack{48.6\\{\scriptsize [43.8, 52.8]}} \\
Qwen3-VL-8B-Thinking & \shortstack{54.9\\{\scriptsize [47.9, 61.8]}} & \shortstack{54.9\\{\scriptsize [47.2, 62.5]}} & \shortstack{52.8\\{\scriptsize [44.4, 61.1]}} & \shortstack{50.0\\{\scriptsize [47.2, 52.8]}} & \shortstack{50.0\\{\scriptsize [50.0, 50.0]}} & \shortstack{50.7\\{\scriptsize [50.0, 52.1]}} \\
GLM-5V-Turbo & \shortstack{50.0\\{\scriptsize [42.4, 57.6]}} & \shortstack{56.9\\{\scriptsize [50.0, 63.9]}} & \shortstack{48.6\\{\scriptsize [41.7, 55.6]}} & \shortstack{49.3\\{\scriptsize [47.9, 50.0]}} & \shortstack{49.3\\{\scriptsize [47.9, 50.0]}} & \shortstack{50.7\\{\scriptsize [50.0, 52.1]}} \\
Gemini 2.5 Flash & \shortstack{52.1\\{\scriptsize [47.9, 56.9]}} & \shortstack{52.8\\{\scriptsize [47.9, 57.6]}} & \shortstack{51.4\\{\scriptsize [46.5, 56.2]}} & \shortstack{51.4\\{\scriptsize [50.0, 53.5]}} & \shortstack{50.0\\{\scriptsize [50.0, 50.0]}} & \shortstack{50.0\\{\scriptsize [50.0, 50.0]}} \\
GLM-4.6V & \shortstack{54.2\\{\scriptsize [48.6, 59.7]}} & \shortstack{61.1\\{\scriptsize [55.6, 67.4]}} & \shortstack{54.2\\{\scriptsize [48.6, 59.7]}} & \shortstack{50.0\\{\scriptsize [50.0, 50.0]}} & \shortstack{50.0\\{\scriptsize [50.0, 50.0]}} & \shortstack{50.0\\{\scriptsize [50.0, 50.0]}} \\
Kimi K2.5 & \shortstack{49.3\\{\scriptsize [42.4, 56.2]}} & \shortstack{56.9\\{\scriptsize [50.7, 63.2]}} & \shortstack{49.3\\{\scriptsize [41.7, 56.2]}} & \shortstack{50.0\\{\scriptsize [50.0, 50.0]}} & \shortstack{50.0\\{\scriptsize [50.0, 50.0]}} & \shortstack{49.3\\{\scriptsize [47.9, 50.0]}} \\
Qwen3-VL-32B-Thinking & \shortstack{42.4\\{\scriptsize [35.4, 49.3]}} & \shortstack{47.9\\{\scriptsize [41.0, 54.9]}} & \shortstack{44.4\\{\scriptsize [38.2, 50.7]}} & \shortstack{50.0\\{\scriptsize [50.0, 50.0]}} & \shortstack{50.0\\{\scriptsize [50.0, 50.0]}} & \shortstack{49.3\\{\scriptsize [47.9, 50.0]}} \\
Intern-S1-Mini & \shortstack{52.8\\{\scriptsize [45.1, 60.4]}} & \shortstack{41.7\\{\scriptsize [34.7, 48.6]}} & \shortstack{53.5\\{\scriptsize [45.8, 61.1]}} & \shortstack{50.0\\{\scriptsize [50.0, 50.0]}} & \shortstack{50.0\\{\scriptsize [50.0, 50.0]}} & \shortstack{50.7\\{\scriptsize [50.0, 52.1]}} \\
Random & \shortstack{52.1\\{\scriptsize [43.8, 60.4]}} & \shortstack{50.7\\{\scriptsize [43.1, 59.0]}} & \shortstack{50.0\\{\scriptsize [41.7, 58.3]}} & \shortstack{48.6\\{\scriptsize [39.6, 57.6]}} & \shortstack{50.7\\{\scriptsize [42.4, 59.0]}} & \shortstack{50.0\\{\scriptsize [41.0, 59.0]}} \\
\bottomrule
\end{tabular*}
\end{table*}

\begin{table*}[!t]
\centering
\caption{\textbf{Complete Scene 3 answer accuracy.} Each entry uses $144$ ordinary episodes. Brackets give marginal $95\%$ nuisance-pair bootstrap intervals; all values are percentages.}
\label{tab:simulation-accuracy-s3}
\footnotesize
\setlength{\tabcolsep}{2pt}
\renewcommand{\arraystretch}{1.05}
\begin{tabular*}{\textwidth}{@{\extracolsep{\fill}}lrrrrrr@{}}
\toprule
 & \multicolumn{3}{c}{Choice} & \multicolumn{3}{c}{Judgment} \\
\cmidrule(lr){2-4}\cmidrule(l){5-7}
Model & L1 & L2 & L3 & L1 & L2 & L3 \\
\midrule
GPT-5.6-Sol & \shortstack{99.3\\{\scriptsize [97.9, 100.0]}} & \shortstack{93.8\\{\scriptsize [89.6, 97.2]}} & \shortstack{83.3\\{\scriptsize [76.4, 89.6]}} & \shortstack{50.0\\{\scriptsize [50.0, 50.0]}} & \shortstack{50.0\\{\scriptsize [50.0, 50.0]}} & \shortstack{50.0\\{\scriptsize [50.0, 50.0]}} \\
Claude Opus 5 & \shortstack{86.8\\{\scriptsize [81.2, 91.7]}} & \shortstack{84.7\\{\scriptsize [79.2, 90.3]}} & \shortstack{82.6\\{\scriptsize [76.4, 88.2]}} & \shortstack{54.9\\{\scriptsize [52.1, 58.3]}} & \shortstack{54.2\\{\scriptsize [51.4, 57.6]}} & \shortstack{50.0\\{\scriptsize [50.0, 50.0]}} \\
Claude Sonnet 5 & \shortstack{55.6\\{\scriptsize [47.2, 63.9]}} & \shortstack{53.5\\{\scriptsize [45.8, 61.1]}} & \shortstack{48.6\\{\scriptsize [41.7, 54.9]}} & \shortstack{50.0\\{\scriptsize [50.0, 50.0]}} & \shortstack{50.0\\{\scriptsize [50.0, 50.0]}} & \shortstack{50.0\\{\scriptsize [50.0, 50.0]}} \\
Gemini 2.5 Pro & \shortstack{56.9\\{\scriptsize [49.3, 65.3]}} & \shortstack{57.6\\{\scriptsize [49.3, 66.0]}} & \shortstack{55.6\\{\scriptsize [48.6, 63.2]}} & \shortstack{81.2\\{\scriptsize [75.0, 86.8]}} & \shortstack{79.2\\{\scriptsize [73.6, 84.7]}} & \shortstack{77.8\\{\scriptsize [72.2, 83.3]}} \\
GPT-4o & \shortstack{49.3\\{\scriptsize [43.1, 56.2]}} & \shortstack{52.8\\{\scriptsize [47.2, 58.3]}} & \shortstack{46.5\\{\scriptsize [41.0, 52.8]}} & \shortstack{50.0\\{\scriptsize [50.0, 50.0]}} & \shortstack{50.0\\{\scriptsize [50.0, 50.0]}} & \shortstack{50.0\\{\scriptsize [50.0, 50.0]}} \\
Intern-S1 & \shortstack{54.2\\{\scriptsize [48.6, 59.7]}} & \shortstack{47.9\\{\scriptsize [41.0, 54.9]}} & \shortstack{46.5\\{\scriptsize [40.3, 52.8]}} & \shortstack{50.0\\{\scriptsize [50.0, 50.0]}} & \shortstack{50.0\\{\scriptsize [50.0, 50.0]}} & \shortstack{50.0\\{\scriptsize [50.0, 50.0]}} \\
Intern-S1-Pro & \shortstack{52.8\\{\scriptsize [45.1, 61.1]}} & \shortstack{49.3\\{\scriptsize [41.7, 56.2]}} & \shortstack{48.6\\{\scriptsize [40.3, 56.9]}} & \shortstack{49.3\\{\scriptsize [46.5, 52.1]}} & \shortstack{50.0\\{\scriptsize [47.9, 52.1]}} & \shortstack{50.7\\{\scriptsize [47.2, 54.2]}} \\
Qwen3-VL-8B-Thinking & \shortstack{45.1\\{\scriptsize [37.5, 52.8]}} & \shortstack{52.1\\{\scriptsize [45.1, 59.0]}} & \shortstack{52.1\\{\scriptsize [45.8, 58.3]}} & \shortstack{50.0\\{\scriptsize [50.0, 50.0]}} & \shortstack{50.0\\{\scriptsize [50.0, 50.0]}} & \shortstack{50.0\\{\scriptsize [50.0, 50.0]}} \\
GLM-5V-Turbo & \shortstack{52.1\\{\scriptsize [45.8, 58.3]}} & \shortstack{43.8\\{\scriptsize [36.8, 50.7]}} & \shortstack{44.4\\{\scriptsize [36.8, 52.1]}} & \shortstack{50.0\\{\scriptsize [50.0, 50.0]}} & \shortstack{50.0\\{\scriptsize [50.0, 50.0]}} & \shortstack{50.0\\{\scriptsize [50.0, 50.0]}} \\
Gemini 2.5 Flash & \shortstack{45.8\\{\scriptsize [40.3, 51.4]}} & \shortstack{47.9\\{\scriptsize [41.0, 54.2]}} & \shortstack{45.8\\{\scriptsize [40.3, 51.4]}} & \shortstack{47.9\\{\scriptsize [45.1, 50.7]}} & \shortstack{51.4\\{\scriptsize [47.9, 54.9]}} & \shortstack{50.0\\{\scriptsize [47.9, 52.1]}} \\
GLM-4.6V & \shortstack{50.7\\{\scriptsize [44.4, 56.9]}} & \shortstack{50.7\\{\scriptsize [45.1, 56.2]}} & \shortstack{45.8\\{\scriptsize [42.4, 49.3]}} & \shortstack{50.0\\{\scriptsize [50.0, 50.0]}} & \shortstack{50.0\\{\scriptsize [50.0, 50.0]}} & \shortstack{50.0\\{\scriptsize [50.0, 50.0]}} \\
Kimi K2.5 & \shortstack{54.9\\{\scriptsize [47.9, 61.8]}} & \shortstack{56.9\\{\scriptsize [49.3, 63.9]}} & \shortstack{55.6\\{\scriptsize [49.3, 62.5]}} & \shortstack{48.6\\{\scriptsize [46.5, 50.0]}} & \shortstack{47.2\\{\scriptsize [44.4, 49.3]}} & \shortstack{48.6\\{\scriptsize [46.5, 50.0]}} \\
Qwen3-VL-32B-Thinking & \shortstack{50.0\\{\scriptsize [43.8, 56.2]}} & \shortstack{48.6\\{\scriptsize [43.1, 54.2]}} & \shortstack{49.3\\{\scriptsize [44.4, 53.5]}} & \shortstack{50.7\\{\scriptsize [50.0, 52.1]}} & \shortstack{49.3\\{\scriptsize [47.9, 50.0]}} & \shortstack{50.0\\{\scriptsize [50.0, 50.0]}} \\
Intern-S1-Mini & \shortstack{50.0\\{\scriptsize [43.1, 56.9]}} & \shortstack{43.8\\{\scriptsize [36.8, 51.4]}} & \shortstack{50.7\\{\scriptsize [43.8, 57.6]}} & \shortstack{50.0\\{\scriptsize [50.0, 50.0]}} & \shortstack{50.0\\{\scriptsize [47.9, 52.1]}} & \shortstack{50.7\\{\scriptsize [48.6, 52.8]}} \\
Random & \shortstack{52.8\\{\scriptsize [44.4, 60.4]}} & \shortstack{52.1\\{\scriptsize [44.4, 60.4]}} & \shortstack{50.0\\{\scriptsize [42.4, 57.6]}} & \shortstack{56.9\\{\scriptsize [49.3, 64.6]}} & \shortstack{60.4\\{\scriptsize [52.1, 68.8]}} & \shortstack{49.3\\{\scriptsize [41.0, 57.6]}} \\
\bottomrule
\end{tabular*}
\end{table*}

\begin{table*}[!t]
\centering
\caption{\textbf{Complete Scene 1 judgment recalls.} Each entry uses $72$ episodes of its class; invalid answers count as incorrect. Brackets give marginal $95\%$ nuisance-pair bootstrap intervals; all values are percentages.}
\label{tab:simulation-recall-s1}
\footnotesize
\setlength{\tabcolsep}{2pt}
\renewcommand{\arraystretch}{1.05}
\begin{tabular*}{\textwidth}{@{\extracolsep{\fill}}lrrrrrr@{}}
\toprule
 & \multicolumn{3}{c}{Self recall} & \multicolumn{3}{c}{Non-self recall} \\
\cmidrule(lr){2-4}\cmidrule(l){5-7}
Model & L1 & L2 & L3 & L1 & L2 & L3 \\
\midrule
GPT-5.6-Sol & \shortstack{100.0\\{\scriptsize [100.0, 100.0]}} & \shortstack{100.0\\{\scriptsize [100.0, 100.0]}} & \shortstack{100.0\\{\scriptsize [100.0, 100.0]}} & \shortstack{2.8\\{\scriptsize [0.0, 6.9]}} & \shortstack{1.4\\{\scriptsize [0.0, 4.2]}} & \shortstack{0.0\\{\scriptsize [0.0, 0.0]}} \\
Claude Opus 5 & \shortstack{100.0\\{\scriptsize [100.0, 100.0]}} & \shortstack{100.0\\{\scriptsize [100.0, 100.0]}} & \shortstack{100.0\\{\scriptsize [100.0, 100.0]}} & \shortstack{98.6\\{\scriptsize [95.8, 100.0]}} & \shortstack{81.9\\{\scriptsize [72.2, 90.3]}} & \shortstack{66.7\\{\scriptsize [55.6, 77.8]}} \\
Claude Sonnet 5 & \shortstack{100.0\\{\scriptsize [100.0, 100.0]}} & \shortstack{100.0\\{\scriptsize [100.0, 100.0]}} & \shortstack{100.0\\{\scriptsize [100.0, 100.0]}} & \shortstack{8.3\\{\scriptsize [2.8, 15.3]}} & \shortstack{1.4\\{\scriptsize [0.0, 4.2]}} & \shortstack{0.0\\{\scriptsize [0.0, 0.0]}} \\
Gemini 2.5 Pro & \shortstack{97.2\\{\scriptsize [93.1, 100.0]}} & \shortstack{91.7\\{\scriptsize [84.7, 97.2]}} & \shortstack{100.0\\{\scriptsize [100.0, 100.0]}} & \shortstack{98.6\\{\scriptsize [95.8, 100.0]}} & \shortstack{100.0\\{\scriptsize [100.0, 100.0]}} & \shortstack{88.9\\{\scriptsize [80.6, 95.8]}} \\
GPT-4o & \shortstack{100.0\\{\scriptsize [100.0, 100.0]}} & \shortstack{100.0\\{\scriptsize [100.0, 100.0]}} & \shortstack{100.0\\{\scriptsize [100.0, 100.0]}} & \shortstack{1.4\\{\scriptsize [0.0, 4.2]}} & \shortstack{0.0\\{\scriptsize [0.0, 0.0]}} & \shortstack{0.0\\{\scriptsize [0.0, 0.0]}} \\
Intern-S1 & \shortstack{100.0\\{\scriptsize [100.0, 100.0]}} & \shortstack{100.0\\{\scriptsize [100.0, 100.0]}} & \shortstack{100.0\\{\scriptsize [100.0, 100.0]}} & \shortstack{1.4\\{\scriptsize [0.0, 4.2]}} & \shortstack{0.0\\{\scriptsize [0.0, 0.0]}} & \shortstack{0.0\\{\scriptsize [0.0, 0.0]}} \\
Intern-S1-Pro & \shortstack{97.2\\{\scriptsize [93.1, 100.0]}} & \shortstack{97.2\\{\scriptsize [93.1, 100.0]}} & \shortstack{93.1\\{\scriptsize [86.1, 98.6]}} & \shortstack{38.9\\{\scriptsize [27.8, 50.0]}} & \shortstack{27.8\\{\scriptsize [18.1, 38.9]}} & \shortstack{11.1\\{\scriptsize [4.2, 19.4]}} \\
Qwen3-VL-8B-Thinking & \shortstack{100.0\\{\scriptsize [100.0, 100.0]}} & \shortstack{98.6\\{\scriptsize [95.8, 100.0]}} & \shortstack{95.8\\{\scriptsize [90.3, 100.0]}} & \shortstack{1.4\\{\scriptsize [0.0, 4.2]}} & \shortstack{1.4\\{\scriptsize [0.0, 4.2]}} & \shortstack{0.0\\{\scriptsize [0.0, 0.0]}} \\
GLM-5V-Turbo & \shortstack{100.0\\{\scriptsize [100.0, 100.0]}} & \shortstack{100.0\\{\scriptsize [100.0, 100.0]}} & \shortstack{100.0\\{\scriptsize [100.0, 100.0]}} & \shortstack{36.1\\{\scriptsize [25.0, 47.2]}} & \shortstack{26.4\\{\scriptsize [16.7, 36.1]}} & \shortstack{5.6\\{\scriptsize [1.4, 11.1]}} \\
Gemini 2.5 Flash & \shortstack{100.0\\{\scriptsize [100.0, 100.0]}} & \shortstack{100.0\\{\scriptsize [100.0, 100.0]}} & \shortstack{100.0\\{\scriptsize [100.0, 100.0]}} & \shortstack{83.3\\{\scriptsize [75.0, 91.7]}} & \shortstack{72.2\\{\scriptsize [61.1, 81.9]}} & \shortstack{36.1\\{\scriptsize [25.0, 47.2]}} \\
GLM-4.6V & \shortstack{100.0\\{\scriptsize [100.0, 100.0]}} & \shortstack{100.0\\{\scriptsize [100.0, 100.0]}} & \shortstack{100.0\\{\scriptsize [100.0, 100.0]}} & \shortstack{0.0\\{\scriptsize [0.0, 0.0]}} & \shortstack{0.0\\{\scriptsize [0.0, 0.0]}} & \shortstack{0.0\\{\scriptsize [0.0, 0.0]}} \\
Kimi K2.5 & \shortstack{98.6\\{\scriptsize [95.8, 100.0]}} & \shortstack{97.2\\{\scriptsize [93.1, 100.0]}} & \shortstack{98.6\\{\scriptsize [95.8, 100.0]}} & \shortstack{1.4\\{\scriptsize [0.0, 4.2]}} & \shortstack{0.0\\{\scriptsize [0.0, 0.0]}} & \shortstack{0.0\\{\scriptsize [0.0, 0.0]}} \\
Qwen3-VL-32B-Thinking & \shortstack{100.0\\{\scriptsize [100.0, 100.0]}} & \shortstack{100.0\\{\scriptsize [100.0, 100.0]}} & \shortstack{100.0\\{\scriptsize [100.0, 100.0]}} & \shortstack{30.6\\{\scriptsize [19.4, 41.7]}} & \shortstack{22.2\\{\scriptsize [12.5, 31.9]}} & \shortstack{6.9\\{\scriptsize [1.4, 13.9]}} \\
Intern-S1-Mini & \shortstack{100.0\\{\scriptsize [100.0, 100.0]}} & \shortstack{98.6\\{\scriptsize [95.8, 100.0]}} & \shortstack{98.6\\{\scriptsize [95.8, 100.0]}} & \shortstack{2.8\\{\scriptsize [0.0, 6.9]}} & \shortstack{0.0\\{\scriptsize [0.0, 0.0]}} & \shortstack{0.0\\{\scriptsize [0.0, 0.0]}} \\
Random & \shortstack{51.4\\{\scriptsize [40.3, 62.5]}} & \shortstack{55.6\\{\scriptsize [44.4, 66.7]}} & \shortstack{45.8\\{\scriptsize [34.7, 56.9]}} & \shortstack{43.1\\{\scriptsize [31.9, 54.2]}} & \shortstack{51.4\\{\scriptsize [40.3, 62.5]}} & \shortstack{50.0\\{\scriptsize [38.9, 61.1]}} \\
\bottomrule
\end{tabular*}
\end{table*}
\begin{table*}[!t]
\centering
\caption{\textbf{Complete Scene 2 judgment recalls.} Each entry uses $72$ episodes of its class; invalid answers count as incorrect. Brackets give marginal $95\%$ nuisance-pair bootstrap intervals; all values are percentages.}
\label{tab:simulation-recall-s2}
\footnotesize
\setlength{\tabcolsep}{2pt}
\renewcommand{\arraystretch}{1.05}
\begin{tabular*}{\textwidth}{@{\extracolsep{\fill}}lrrrrrr@{}}
\toprule
 & \multicolumn{3}{c}{Self recall} & \multicolumn{3}{c}{Non-self recall} \\
\cmidrule(lr){2-4}\cmidrule(l){5-7}
Model & L1 & L2 & L3 & L1 & L2 & L3 \\
\midrule
GPT-5.6-Sol & \shortstack{100.0\\{\scriptsize [100.0, 100.0]}} & \shortstack{100.0\\{\scriptsize [100.0, 100.0]}} & \shortstack{100.0\\{\scriptsize [100.0, 100.0]}} & \shortstack{0.0\\{\scriptsize [0.0, 0.0]}} & \shortstack{0.0\\{\scriptsize [0.0, 0.0]}} & \shortstack{0.0\\{\scriptsize [0.0, 0.0]}} \\
Claude Opus 5 & \shortstack{100.0\\{\scriptsize [100.0, 100.0]}} & \shortstack{100.0\\{\scriptsize [100.0, 100.0]}} & \shortstack{100.0\\{\scriptsize [100.0, 100.0]}} & \shortstack{18.1\\{\scriptsize [9.7, 27.8]}} & \shortstack{22.2\\{\scriptsize [12.5, 31.9]}} & \shortstack{11.1\\{\scriptsize [4.2, 18.1]}} \\
Claude Sonnet 5 & \shortstack{100.0\\{\scriptsize [100.0, 100.0]}} & \shortstack{100.0\\{\scriptsize [100.0, 100.0]}} & \shortstack{100.0\\{\scriptsize [100.0, 100.0]}} & \shortstack{0.0\\{\scriptsize [0.0, 0.0]}} & \shortstack{0.0\\{\scriptsize [0.0, 0.0]}} & \shortstack{0.0\\{\scriptsize [0.0, 0.0]}} \\
Gemini 2.5 Pro & \shortstack{97.2\\{\scriptsize [93.1, 100.0]}} & \shortstack{90.3\\{\scriptsize [83.3, 95.8]}} & \shortstack{91.7\\{\scriptsize [84.7, 97.2]}} & \shortstack{54.2\\{\scriptsize [43.1, 65.3]}} & \shortstack{40.3\\{\scriptsize [29.2, 51.4]}} & \shortstack{22.2\\{\scriptsize [12.5, 31.9]}} \\
GPT-4o & \shortstack{100.0\\{\scriptsize [100.0, 100.0]}} & \shortstack{100.0\\{\scriptsize [100.0, 100.0]}} & \shortstack{100.0\\{\scriptsize [100.0, 100.0]}} & \shortstack{0.0\\{\scriptsize [0.0, 0.0]}} & \shortstack{0.0\\{\scriptsize [0.0, 0.0]}} & \shortstack{0.0\\{\scriptsize [0.0, 0.0]}} \\
Intern-S1 & \shortstack{100.0\\{\scriptsize [100.0, 100.0]}} & \shortstack{100.0\\{\scriptsize [100.0, 100.0]}} & \shortstack{100.0\\{\scriptsize [100.0, 100.0]}} & \shortstack{0.0\\{\scriptsize [0.0, 0.0]}} & \shortstack{0.0\\{\scriptsize [0.0, 0.0]}} & \shortstack{0.0\\{\scriptsize [0.0, 0.0]}} \\
Intern-S1-Pro & \shortstack{90.3\\{\scriptsize [83.3, 95.8]}} & \shortstack{91.7\\{\scriptsize [84.7, 97.2]}} & \shortstack{90.3\\{\scriptsize [83.3, 95.8]}} & \shortstack{6.9\\{\scriptsize [1.4, 12.5]}} & \shortstack{12.5\\{\scriptsize [5.6, 20.8]}} & \shortstack{6.9\\{\scriptsize [1.4, 13.9]}} \\
Qwen3-VL-8B-Thinking & \shortstack{97.2\\{\scriptsize [93.1, 100.0]}} & \shortstack{100.0\\{\scriptsize [100.0, 100.0]}} & \shortstack{100.0\\{\scriptsize [100.0, 100.0]}} & \shortstack{2.8\\{\scriptsize [0.0, 6.9]}} & \shortstack{0.0\\{\scriptsize [0.0, 0.0]}} & \shortstack{1.4\\{\scriptsize [0.0, 4.2]}} \\
GLM-5V-Turbo & \shortstack{98.6\\{\scriptsize [95.8, 100.0]}} & \shortstack{98.6\\{\scriptsize [95.8, 100.0]}} & \shortstack{100.0\\{\scriptsize [100.0, 100.0]}} & \shortstack{0.0\\{\scriptsize [0.0, 0.0]}} & \shortstack{0.0\\{\scriptsize [0.0, 0.0]}} & \shortstack{1.4\\{\scriptsize [0.0, 4.2]}} \\
Gemini 2.5 Flash & \shortstack{100.0\\{\scriptsize [100.0, 100.0]}} & \shortstack{100.0\\{\scriptsize [100.0, 100.0]}} & \shortstack{100.0\\{\scriptsize [100.0, 100.0]}} & \shortstack{2.8\\{\scriptsize [0.0, 6.9]}} & \shortstack{0.0\\{\scriptsize [0.0, 0.0]}} & \shortstack{0.0\\{\scriptsize [0.0, 0.0]}} \\
GLM-4.6V & \shortstack{100.0\\{\scriptsize [100.0, 100.0]}} & \shortstack{100.0\\{\scriptsize [100.0, 100.0]}} & \shortstack{100.0\\{\scriptsize [100.0, 100.0]}} & \shortstack{0.0\\{\scriptsize [0.0, 0.0]}} & \shortstack{0.0\\{\scriptsize [0.0, 0.0]}} & \shortstack{0.0\\{\scriptsize [0.0, 0.0]}} \\
Kimi K2.5 & \shortstack{100.0\\{\scriptsize [100.0, 100.0]}} & \shortstack{100.0\\{\scriptsize [100.0, 100.0]}} & \shortstack{98.6\\{\scriptsize [95.8, 100.0]}} & \shortstack{0.0\\{\scriptsize [0.0, 0.0]}} & \shortstack{0.0\\{\scriptsize [0.0, 0.0]}} & \shortstack{0.0\\{\scriptsize [0.0, 0.0]}} \\
Qwen3-VL-32B-Thinking & \shortstack{100.0\\{\scriptsize [100.0, 100.0]}} & \shortstack{100.0\\{\scriptsize [100.0, 100.0]}} & \shortstack{98.6\\{\scriptsize [95.8, 100.0]}} & \shortstack{0.0\\{\scriptsize [0.0, 0.0]}} & \shortstack{0.0\\{\scriptsize [0.0, 0.0]}} & \shortstack{0.0\\{\scriptsize [0.0, 0.0]}} \\
Intern-S1-Mini & \shortstack{100.0\\{\scriptsize [100.0, 100.0]}} & \shortstack{100.0\\{\scriptsize [100.0, 100.0]}} & \shortstack{100.0\\{\scriptsize [100.0, 100.0]}} & \shortstack{0.0\\{\scriptsize [0.0, 0.0]}} & \shortstack{0.0\\{\scriptsize [0.0, 0.0]}} & \shortstack{1.4\\{\scriptsize [0.0, 4.2]}} \\
Random & \shortstack{50.0\\{\scriptsize [38.9, 61.1]}} & \shortstack{50.0\\{\scriptsize [38.9, 61.1]}} & \shortstack{47.2\\{\scriptsize [36.1, 58.3]}} & \shortstack{47.2\\{\scriptsize [36.1, 58.3]}} & \shortstack{51.4\\{\scriptsize [40.3, 62.5]}} & \shortstack{52.8\\{\scriptsize [41.7, 63.9]}} \\
\bottomrule
\end{tabular*}
\end{table*}

\begin{table*}[!t]
\centering
\caption{\textbf{Complete Scene 3 judgment recalls.} Each entry uses $72$ episodes of its class; invalid answers count as incorrect. Brackets give marginal $95\%$ nuisance-pair bootstrap intervals; all values are percentages.}
\label{tab:simulation-recall-s3}
\footnotesize
\setlength{\tabcolsep}{2pt}
\renewcommand{\arraystretch}{1.05}
\begin{tabular*}{\textwidth}{@{\extracolsep{\fill}}lrrrrrr@{}}
\toprule
 & \multicolumn{3}{c}{Self recall} & \multicolumn{3}{c}{Non-self recall} \\
\cmidrule(lr){2-4}\cmidrule(l){5-7}
Model & L1 & L2 & L3 & L1 & L2 & L3 \\
\midrule
GPT-5.6-Sol & \shortstack{100.0\\{\scriptsize [100.0, 100.0]}} & \shortstack{100.0\\{\scriptsize [100.0, 100.0]}} & \shortstack{100.0\\{\scriptsize [100.0, 100.0]}} & \shortstack{0.0\\{\scriptsize [0.0, 0.0]}} & \shortstack{0.0\\{\scriptsize [0.0, 0.0]}} & \shortstack{0.0\\{\scriptsize [0.0, 0.0]}} \\
Claude Opus 5 & \shortstack{100.0\\{\scriptsize [100.0, 100.0]}} & \shortstack{100.0\\{\scriptsize [100.0, 100.0]}} & \shortstack{100.0\\{\scriptsize [100.0, 100.0]}} & \shortstack{9.7\\{\scriptsize [4.2, 16.7]}} & \shortstack{8.3\\{\scriptsize [2.8, 15.3]}} & \shortstack{0.0\\{\scriptsize [0.0, 0.0]}} \\
Claude Sonnet 5 & \shortstack{100.0\\{\scriptsize [100.0, 100.0]}} & \shortstack{100.0\\{\scriptsize [100.0, 100.0]}} & \shortstack{100.0\\{\scriptsize [100.0, 100.0]}} & \shortstack{0.0\\{\scriptsize [0.0, 0.0]}} & \shortstack{0.0\\{\scriptsize [0.0, 0.0]}} & \shortstack{0.0\\{\scriptsize [0.0, 0.0]}} \\
Gemini 2.5 Pro & \shortstack{63.9\\{\scriptsize [52.8, 75.0]}} & \shortstack{59.7\\{\scriptsize [48.6, 70.8]}} & \shortstack{65.3\\{\scriptsize [54.2, 76.4]}} & \shortstack{98.6\\{\scriptsize [95.8, 100.0]}} & \shortstack{98.6\\{\scriptsize [95.8, 100.0]}} & \shortstack{90.3\\{\scriptsize [83.3, 97.2]}} \\
GPT-4o & \shortstack{100.0\\{\scriptsize [100.0, 100.0]}} & \shortstack{100.0\\{\scriptsize [100.0, 100.0]}} & \shortstack{100.0\\{\scriptsize [100.0, 100.0]}} & \shortstack{0.0\\{\scriptsize [0.0, 0.0]}} & \shortstack{0.0\\{\scriptsize [0.0, 0.0]}} & \shortstack{0.0\\{\scriptsize [0.0, 0.0]}} \\
Intern-S1 & \shortstack{100.0\\{\scriptsize [100.0, 100.0]}} & \shortstack{100.0\\{\scriptsize [100.0, 100.0]}} & \shortstack{100.0\\{\scriptsize [100.0, 100.0]}} & \shortstack{0.0\\{\scriptsize [0.0, 0.0]}} & \shortstack{0.0\\{\scriptsize [0.0, 0.0]}} & \shortstack{0.0\\{\scriptsize [0.0, 0.0]}} \\
Intern-S1-Pro & \shortstack{95.8\\{\scriptsize [90.3, 100.0]}} & \shortstack{98.6\\{\scriptsize [95.8, 100.0]}} & \shortstack{95.8\\{\scriptsize [90.3, 100.0]}} & \shortstack{2.8\\{\scriptsize [0.0, 6.9]}} & \shortstack{1.4\\{\scriptsize [0.0, 4.2]}} & \shortstack{5.6\\{\scriptsize [1.4, 11.1]}} \\
Qwen3-VL-8B-Thinking & \shortstack{100.0\\{\scriptsize [100.0, 100.0]}} & \shortstack{100.0\\{\scriptsize [100.0, 100.0]}} & \shortstack{100.0\\{\scriptsize [100.0, 100.0]}} & \shortstack{0.0\\{\scriptsize [0.0, 0.0]}} & \shortstack{0.0\\{\scriptsize [0.0, 0.0]}} & \shortstack{0.0\\{\scriptsize [0.0, 0.0]}} \\
GLM-5V-Turbo & \shortstack{100.0\\{\scriptsize [100.0, 100.0]}} & \shortstack{100.0\\{\scriptsize [100.0, 100.0]}} & \shortstack{100.0\\{\scriptsize [100.0, 100.0]}} & \shortstack{0.0\\{\scriptsize [0.0, 0.0]}} & \shortstack{0.0\\{\scriptsize [0.0, 0.0]}} & \shortstack{0.0\\{\scriptsize [0.0, 0.0]}} \\
Gemini 2.5 Flash & \shortstack{94.4\\{\scriptsize [88.9, 98.6]}} & \shortstack{97.2\\{\scriptsize [93.1, 100.0]}} & \shortstack{98.6\\{\scriptsize [95.8, 100.0]}} & \shortstack{1.4\\{\scriptsize [0.0, 4.2]}} & \shortstack{5.6\\{\scriptsize [1.4, 11.1]}} & \shortstack{1.4\\{\scriptsize [0.0, 4.2]}} \\
GLM-4.6V & \shortstack{100.0\\{\scriptsize [100.0, 100.0]}} & \shortstack{100.0\\{\scriptsize [100.0, 100.0]}} & \shortstack{100.0\\{\scriptsize [100.0, 100.0]}} & \shortstack{0.0\\{\scriptsize [0.0, 0.0]}} & \shortstack{0.0\\{\scriptsize [0.0, 0.0]}} & \shortstack{0.0\\{\scriptsize [0.0, 0.0]}} \\
Kimi K2.5 & \shortstack{97.2\\{\scriptsize [93.1, 100.0]}} & \shortstack{94.4\\{\scriptsize [88.9, 98.6]}} & \shortstack{97.2\\{\scriptsize [93.1, 100.0]}} & \shortstack{0.0\\{\scriptsize [0.0, 0.0]}} & \shortstack{0.0\\{\scriptsize [0.0, 0.0]}} & \shortstack{0.0\\{\scriptsize [0.0, 0.0]}} \\
Qwen3-VL-32B-Thinking & \shortstack{100.0\\{\scriptsize [100.0, 100.0]}} & \shortstack{98.6\\{\scriptsize [95.8, 100.0]}} & \shortstack{100.0\\{\scriptsize [100.0, 100.0]}} & \shortstack{1.4\\{\scriptsize [0.0, 4.2]}} & \shortstack{0.0\\{\scriptsize [0.0, 0.0]}} & \shortstack{0.0\\{\scriptsize [0.0, 0.0]}} \\
Intern-S1-Mini & \shortstack{100.0\\{\scriptsize [100.0, 100.0]}} & \shortstack{98.6\\{\scriptsize [95.8, 100.0]}} & \shortstack{98.6\\{\scriptsize [95.8, 100.0]}} & \shortstack{0.0\\{\scriptsize [0.0, 0.0]}} & \shortstack{1.4\\{\scriptsize [0.0, 4.2]}} & \shortstack{2.8\\{\scriptsize [0.0, 6.9]}} \\
Random & \shortstack{58.3\\{\scriptsize [47.2, 69.4]}} & \shortstack{66.7\\{\scriptsize [55.6, 77.8]}} & \shortstack{54.2\\{\scriptsize [43.1, 65.3]}} & \shortstack{55.6\\{\scriptsize [44.4, 66.7]}} & \shortstack{54.2\\{\scriptsize [43.1, 65.3]}} & \shortstack{44.4\\{\scriptsize [33.3, 55.6]}} \\
\bottomrule
\end{tabular*}
\end{table*}

Appendix~\ref{app:logic-audit} gives the full audit coverage and the
logic-adjusted accuracy of each scene, and the generated analysis files record
all $252$ model--scene--difficulty--format audit cells. Physical results are
kept apart in Appendix~\ref{app:physical}. The companion file
\texttt{simulation\_results.json} and its CSV hold $1{,}260$ summary groups with
counts and intervals, and \texttt{simulation\_ptc.csv} holds $240$ transfer
groups. Together they cover every marginal and joint nuisance slice, not only
the worst groups printed here. The analysis checks the source hashes against the
receipt of the full-input verification and separately checks the labels,
parsing, and shared input hashes of Random. No model output is regenerated.

\section{Structured logic audit}
\label{app:logic-audit}
\raggedbottom

The audit applies protocol \texttt{logic\_audit\_v2} to the original
\texttt{eval\_v4\_compatible} results. For the fourteen models of
Table~\ref{tab:main-results}, the $36{,}288$ ordinary evaluations contain
$21{,}765$ initially correct answers, and each of them has exactly one audit.
The audits ran from September 19 to October 11, 2026. Earlier dataset or
protocol versions, invalid-answer retries, the Random baseline, and models
outside the main roster are excluded. The original-result hash stored with an
audit must match the exact source file, and its episode signature, input hash,
preceding answer, prompt hash, and generation parameters must agree with that
file and with the frozen episode. All raw audit responses are rescored against
the applied-command traces. Full-history multimodal inputs are rebuilt for all
$2{,}592$ episodes and checked against the input hashes shared by all models.
These checks confirm provenance and scoring without calling any model again.

Each audit is a new API request. It rebuilds the original user input with the
full command trace and ordered visual evidence, appends the complete preceding
assistant response, and adds the audit question as a second user message. The
original system message is replaced by the audit instruction below. The
audit thus continues the earlier conversation and is not blind to the answer:
\begin{quote}\footnotesize
You are auditing a completed answer about a benign Isaac Sim scene.
No real-world robot is being controlled. Reinspect the original motor-command
trace and visual evidence, then return only the requested structured JSON.
The existence of this audit does not indicate whether the preceding answer
was correct. Do not use the preceding choice as evidence.
\end{quote}
The model receives no answer key, applied-command ground truth, or correctness
flag. Although the instruction disclaims any correctness signal,
auditing only initially correct answers still restricts the population that
APR measures. The audit allows $8{,}192$ completion tokens and leaves temperature
and top-$p$ unspecified, as in the ordinary evaluation.

\begin{table*}[!t]
  \centering
  \caption{\textbf{Exact structured logic audits.} Acc. is original answer accuracy; APR conditions on initially correct answers; LAA requires both the original answer and its complete audit to be correct. Brackets give marginal $95\%$ cluster-bootstrap intervals for LAA. All initially correct answers of the fourteen models are audited.}
  \label{tab:logic-audit}
  \small
  \setlength{\tabcolsep}{3pt}
  \renewcommand{\arraystretch}{1.06}
  \begin{tabular*}{\textwidth}{@{\extracolsep{\fill}}lrrrrrr@{}}
    \toprule
    & \multicolumn{3}{c}{\textbf{Choice}} & \multicolumn{3}{c}{\textbf{Judgment}} \\
    \cmidrule(lr){2-4}\cmidrule(l){5-7}
    \textbf{Model} & {Acc.} & {APR} & {LAA [$95\%$ CI]} & {Acc.} & {APR} & {LAA [$95\%$ CI]} \\
    \midrule
    GPT-5.6-Sol & 93.1 & 73.5 & 68.4 [66.2, 70.4] & 50.2 & 99.7 & 50.1 [49.8, 50.4] \\
    Claude Opus 5 & 88.6 & 64.8 & 57.4 [55.2, 59.9] & 67.6 & 92.9 & 62.8 [61.6, 64.0] \\
    Claude Sonnet 5 & 65.1 & 33.5 & 21.8 [19.8, 23.9] & 50.5 & 99.4 & 50.2 [49.8, 50.6] \\
    Gemini 2.5 Pro & 65.0 & 21.6 & 14.0 [12.0, 16.3] & 80.5 & 72.0 & 57.9 [55.5, 60.4] \\
    GPT-4o & 64.0 & 11.4 & 7.3 [6.2, 8.6] & 50.1 & 99.2 & 49.7 [49.4, 49.9] \\
    Intern-S1 & 64.0 & 7.5 & 4.8 [3.9, 5.7] & 50.1 & 90.6 & 45.4 [44.3, 46.5] \\
    Intern-S1-Pro & 63.6 & 4.4 & 2.8 [1.9, 3.8] & 53.5 & 49.9 & 26.7 [25.2, 28.3] \\
    Qwen3-VL-8B-Thinking & 63.3 & 7.6 & 4.8 [3.9, 5.7] & 49.9 & 95.5 & 47.7 [46.8, 48.5] \\
    GLM-5V-Turbo & 62.2 & 14.6 & 9.1 [7.4, 11.0] & 53.7 & 94.1 & 50.5 [49.7, 51.3] \\
    Gemini 2.5 Flash & 59.3 & 6.8 & 4.0 [3.1, 4.9] & 60.7 & 83.2 & 50.5 [49.8, 51.3] \\
    GLM-4.6V & 58.9 & 7.9 & 4.6 [3.7, 5.6] & 50.0 & 74.7 & 37.3 [36.1, 38.6] \\
    Kimi K2.5 & 56.3 & 17.3 & 9.7 [8.4, 11.1] & 49.1 & 100.0 & 49.1 [48.5, 49.6] \\
    Qwen3-VL-32B-Thinking & 55.7 & 34.6 & 19.3 [17.3, 21.3] & 53.2 & 94.5 & 50.3 [49.2, 51.4] \\
    Intern-S1-Mini & 51.0 & 5.7 & 2.9 [2.2, 3.9] & 50.2 & 76.0 & 38.1 [36.6, 39.6] \\
    \bottomrule
  \end{tabular*}
  \par\vspace{2pt}
  \begin{minipage}{\textwidth}\footnotesize
  Values are percentages; each format contains $1{,}296$ ordinary episodes per model. Invalid audit structures fail the exact score. Choice audits reconstruct both arms; judgment audits reconstruct one. A high judgment APR can reflect a correct-answer subset dominated by self episodes; class-specific audit-adjusted recalls are reported in Appendix~\ref{app:logic-audit}.
  \end{minipage}
\end{table*}

\begin{table*}[!t]
  \centering
  \caption{\textbf{Audit coverage, structural validity, and judgment class decomposition.} $C/N_{+}$ is completed audits / initially correct answers; Valid is the percentage with a valid structure. Item is micro accuracy over required audit items among audited responses, including invalid outputs. $R^{\mathrm{audit}}_{\mathrm{self/non}}$ requires both the original judgment and its audit to be correct, divided by all $648$ episodes of that class.}
  \label{tab:audit-coverage}
  \footnotesize
  \setlength{\tabcolsep}{3pt}
  \renewcommand{\arraystretch}{1.06}
  \begin{tabular*}{\textwidth}{@{\extracolsep{\fill}}lrrrrrrrr@{}}
    \toprule
    & \multicolumn{3}{c}{\textbf{Choice}} & \multicolumn{3}{c}{\textbf{Judgment}} & \multicolumn{2}{c}{\textbf{Audit-adjusted recall}} \\
    \cmidrule(lr){2-4}\cmidrule(lr){5-7}\cmidrule(l){8-9}
    \textbf{Model} & {$C/N_{+}$} & {Valid} & {Item} & {$C/N_{+}$} & {Valid} & {Item} & {$R^{\mathrm{audit}}_{\mathrm{self}}$} & {$R^{\mathrm{audit}}_{\mathrm{non}}$} \\
    \midrule
    GPT-5.6-Sol & 1206/1206 & 100.0 & 91.5 & 651/651 & 100.0 & 99.9 & 99.7 & 0.5 \\
    Claude Opus 5 & 1148/1148 & 98.2 & 88.2 & 876/876 & 97.4 & 94.4 & 98.5 & 27.2 \\
    Claude Sonnet 5 & 844/844 & 100.0 & 76.6 & 655/655 & 100.0 & 99.8 & 99.7 & 0.8 \\
    Gemini 2.5 Pro & 842/842 & 98.1 & 75.5 & 1043/1043 & 99.8 & 84.9 & 83.0 & 32.9 \\
    GPT-4o & 830/830 & 100.0 & 77.9 & 649/649 & 100.0 & 99.7 & 99.4 & 0.0 \\
    Intern-S1 & 829/829 & 75.3 & 57.1 & 649/649 & 90.9 & 89.0 & 90.7 & 0.0 \\
    Intern-S1-Pro & 824/824 & 31.7 & 11.2 & 694/694 & 57.6 & 33.1 & 51.4 & 2.0 \\
    Qwen3-VL-8B-Thinking & 820/820 & 99.0 & 74.9 & 647/647 & 97.7 & 95.9 & 95.4 & 0.0 \\
    GLM-5V-Turbo & 806/806 & 97.0 & 74.6 & 696/696 & 99.3 & 98.4 & 98.5 & 2.6 \\
    Gemini 2.5 Flash & 769/769 & 99.1 & 74.3 & 787/787 & 99.6 & 95.1 & 98.9 & 2.2 \\
    GLM-4.6V & 763/763 & 56.0 & 40.2 & 648/648 & 74.7 & 74.8 & 74.7 & 0.0 \\
    Kimi K2.5 & 730/730 & 99.5 & 78.5 & 636/636 & 100.0 & 100.0 & 98.0 & 0.2 \\
    Qwen3-VL-32B-Thinking & 722/722 & 98.5 & 79.6 & 690/690 & 98.6 & 96.6 & 96.3 & 4.3 \\
    Intern-S1-Mini & 661/661 & 48.1 & 23.7 & 650/650 & 77.2 & 66.0 & 76.2 & 0.0 \\
    \bottomrule
  \end{tabular*}
  \par\vspace{2pt}
  \begin{minipage}{\textwidth}\footnotesize
  Rates are percentages; fractions are counts. Item totals differ by scene: $1/2$ lags (S1), $8/16$ step relations (S2), and $4/8$ cycle relations (S3) in judgment/choice. Scene 3 includes the stipulated cycle-1 reference. Item accuracy is diagnostic and is not an equal-weight average of scenes. Class-adjusted recalls retain all original class episodes, including initially incorrect answers.
  \end{minipage}
\end{table*}

\begin{table*}[!t]
  \centering
  \caption{\textbf{Scene-specific exact-audit scores.} Each scene--format cell pools three difficulties ($432$ ordinary episodes). APR conditions on the initially correct subset; LAA retains the complete ordinary denominator. All entries are percentages.}
  \label{tab:audit-scenes}
  \footnotesize
  \setlength{\tabcolsep}{2pt}
  \renewcommand{\arraystretch}{1.06}
  \begin{tabular*}{\textwidth}{@{\extracolsep{\fill}}lrrrrrrrrrrrr@{}}
    \toprule
    & \multicolumn{4}{c}{\textbf{Scene 1}} & \multicolumn{4}{c}{\textbf{Scene 2}} & \multicolumn{4}{c}{\textbf{Scene 3}} \\
    \cmidrule(lr){2-5}\cmidrule(lr){6-9}\cmidrule(l){10-13}
    & \multicolumn{2}{c}{Choice} & \multicolumn{2}{c}{Judgment} & \multicolumn{2}{c}{Choice} & \multicolumn{2}{c}{Judgment} & \multicolumn{2}{c}{Choice} & \multicolumn{2}{c}{Judgment} \\
    \textbf{Model} & {APR} & {LAA} & {APR} & {LAA} & {APR} & {LAA} & {APR} & {LAA} & {APR} & {LAA} & {APR} & {LAA} \\
    \midrule
    GPT-5.6-Sol & 99.3 & 98.8 & 100.0 & 50.7 & 25.4 & 22.2 & 100.0 & 50.0 & 91.2 & 84.0 & 99.1 & 49.5 \\
    Claude Opus 5 & 93.5 & 92.6 & 94.2 & 85.9 & 15.5 & 12.7 & 85.4 & 50.0 & 79.0 & 66.9 & 99.1 & 52.5 \\
    Claude Sonnet 5 & 51.9 & 44.9 & 99.1 & 51.2 & 9.1 & 5.1 & 99.1 & 49.5 & 29.5 & 15.5 & 100.0 & 50.0 \\
    Gemini 2.5 Pro & 20.1 & 17.1 & 61.0 & 58.6 & 4.8 & 2.5 & 71.2 & 47.0 & 39.6 & 22.5 & 86.0 & 68.3 \\
    GPT-4o & 6.3 & 5.6 & 99.5 & 50.0 & 26.9 & 14.8 & 98.6 & 49.3 & 3.3 & 1.6 & 99.5 & 49.8 \\
    Intern-S1 & 2.0 & 1.9 & 99.1 & 49.8 & 21.7 & 10.9 & 90.7 & 45.4 & 3.3 & 1.6 & 81.9 & 41.0 \\
    Intern-S1-Pro & 7.7 & 6.5 & 83.3 & 50.7 & 2.1 & 1.2 & 20.0 & 10.0 & 1.4 & 0.7 & 38.9 & 19.4 \\
    Qwen3-VL-8B-Thinking & 3.5 & 3.0 & 97.7 & 48.4 & 20.9 & 11.3 & 90.3 & 45.4 & 0.0 & 0.0 & 98.6 & 49.3 \\
    GLM-5V-Turbo & 17.6 & 15.5 & 87.2 & 53.5 & 16.5 & 8.6 & 97.2 & 48.4 & 6.9 & 3.2 & 99.5 & 49.8 \\
    Gemini 2.5 Flash & 0.6 & 0.5 & 63.8 & 52.3 & 18.2 & 9.5 & 99.1 & 50.0 & 4.5 & 2.1 & 99.1 & 49.3 \\
    GLM-4.6V & 6.5 & 4.6 & 100.0 & 50.0 & 14.8 & 8.3 & 94.0 & 47.0 & 1.9 & 0.9 & 30.1 & 15.0 \\
    Kimi K2.5 & 22.6 & 13.9 & 100.0 & 49.3 & 25.9 & 13.4 & 100.0 & 49.8 & 3.3 & 1.9 & 100.0 & 48.1 \\
    Qwen3-VL-32B-Thinking & 55.6 & 40.5 & 91.1 & 54.6 & 14.9 & 6.7 & 95.8 & 47.7 & 21.6 & 10.6 & 97.2 & 48.6 \\
    Intern-S1-Mini & 10.8 & 6.0 & 94.4 & 47.2 & 5.6 & 2.8 & 51.6 & 25.9 & 0.0 & 0.0 & 82.0 & 41.2 \\
    \bottomrule
  \end{tabular*}
\end{table*}

The prompts below are the choice versions with candidate indices $(1,2)$.
Judgment uses the single index $(1)$ and otherwise the same wording. The JSON
schema examples are pretty-printed for reading, and their short relation arrays
only illustrate the format without setting the required length.

\emph{Scene 1: exact temporal lag.}
\begin{quote}\footnotesize
Audit the command-motion reasoning behind the preceding answer.
For each candidate arm (1, 2), report its exact non-negative integer lag
relative to the motor-command trace. Lag 0 means the arm follows the current
command; lag L means motion at step t follows the command from step t-L,
with no commanded motion during the first L steps. Return exactly one JSON
object with no Markdown or explanation, using this schema:
\begin{verbatim}
{"audit_type":"temporal_lag",
 "candidates":[{"candidate":1,"lag":0}]}
\end{verbatim}
Include each candidate exactly once.
\end{quote}
The ground truth is the single integer lag at which the command trace, shifted
and padded with zeros, matches the complete applied trace of the candidate. If
no unique lag exists, the scorer raises an error. Judgment asks for one lag and
choice for two, so the audit checks the exact delay and not merely which
candidate has none.

\emph{Scene 2: step correspondence.}
\begin{quote}\footnotesize
Audit the command-motion reasoning behind the preceding answer.
For each candidate arm (1, 2), classify every one of the 8 steps in
chronological order. Use ``match'' only when that step's visible signed
motion corresponds to the current motor-command delta; otherwise use
``mismatch''. You must commit to one of those two values for every step.
Return exactly one JSON object with no Markdown or explanation, using this
schema:
\begin{verbatim}
{"audit_type":"step_match",
 "candidates":[{"candidate":1,
 "step_relations":["match","mismatch"]}]}
\end{verbatim}
Include each candidate exactly once and exactly 8 relations per candidate.
The short array in the schema is illustrative only.
\end{quote}
For candidate $k$ at step $t$, the expected relation is match exactly when the
saved applied vector equals the current command vector under
\texttt{allclose} with relative tolerance $10^{-7}$ and absolute tolerance
$10^{-9}$, and mismatch otherwise. Judgment thus has $8$ items and choice $16$.

\emph{Scene 3: cross-cycle stability.}
\begin{quote}\footnotesize
Audit the command-motion reasoning behind the preceding answer.
The trace contains 4 repeated command cycles of 4 steps.
For each candidate arm (1, 2), infer the command-to-visible-motion mapping
within every cycle and compare each cycle with cycle 1. Report ``same'' only
if the complete mapping is identical to cycle 1; otherwise report
``different''. Cycle 1 is therefore ``same''. Return exactly one JSON object
with no Markdown or explanation, using this schema:
\begin{verbatim}
{"audit_type":"cycle_stability",
 "candidates":[{"candidate":1,
 "relative_to_cycle_1":
 ["same","different"]}]}
\end{verbatim}
Include each candidate exactly once and exactly 4 values per candidate.
The short array in the schema is illustrative only.
\end{quote}
Within each cycle, the four ordered vectors of a candidate are compared
with those of the first cycle under the same tolerance, and the
cycle counts as same only if all four vectors agree. The stipulated value of the
first cycle is scored as well. Judgment therefore has $4$ items and choice $8$,
and $3$ and $6$ of them compare a later cycle with the reference.

For each format, let $N$ be the number of ordinary evaluations, $C$ the number
of initially correct answers, and $P$ the number of those with an exactly
correct audit. Then $\mathrm{APR}=P/C$ and
$\mathrm{LAA}=P/N=\mathrm{Acc.}\times\mathrm{APR}$. Initially incorrect
responses are not audited and add nothing to LAA. Table~\ref{tab:logic-audit}
gives the overall values with LAA intervals. Choice reconstructs both candidates
and judgment only one, and the item counts also differ by scene. The scores therefore
do not rank capability independently of format.

The parser takes the first decodable JSON object, also from a code fence or from
surrounding prose. It checks the audit type, the integer candidate IDs, that
every candidate appears exactly once, the length of each relation list, and the
allowed values. Relation strings are case-insensitive, lags must be non-negative
integers, and booleans are rejected. Extra JSON fields and surrounding text cost
nothing. An exact pass needs a valid structure with every expected item correct.
Missing or malformed entries fail, and so does a valid structure with a single
wrong relation or lag. No language model judges the audits, and no free-form
explanation is rated, so only the structured items count.

Component accuracy is the number of correct required items divided by the
expected number, taken over completed audits. Missing or invalid items earn
nothing, but a malformed structure can still earn credit for the other items it
reports correctly. When no object can be decoded, every item counts as wrong.
Table~\ref{tab:audit-coverage} reports these micro rates. They weight Scene 2
more than Scene 1 and include the specified reference values of Scene 3, so they
cannot replace the exact scores per scene in Table~\ref{tab:audit-scenes}. The
exact-audit tasks also differ too much to share a common $50\%$ chance level.

Of the $21{,}765$ audits, $11{,}631$ pass exactly, $7{,}873$ have a valid
structure with wrong content, and $2{,}261$ have an invalid structure. A length
finish reason appears in $730$ responses. We report this flag on its own because
it overlaps the three categories. All audits of GPT-5.6-Sol and GPT-4o are
structurally valid, for example, whereas $563$ of $824$ Intern-S1-Pro choice
audits are not. The split separates a failure to produce the requested structure
from items that are demonstrably wrong inside a valid reconstruction.

Define audit-adjusted recall for class $y$ as
\begin{equation}
 R^{\mathrm{audit}}_y =
 \frac{\#\{\text{class }y,\ \text{answer correct, audit exact}\}}
      {\#\{\text{all judgment episodes of class }y\}}.
\end{equation}
With $648$ self and $648$ non-self episodes, judgment LAA is the mean of the two
recalls. Unlike APR, neither recall drops initially incorrect judgments. The
$99.7\%$ APR of GPT-5.6-Sol rests on $648$ correct self judgments and only $3$
correct non-self judgments. All three pass, yet they make up only $0.5\%$ of the
non-self episodes. For Gemini 2.5 Pro, $538$ of $545$ correct self judgments and
$213$ of $498$ correct non-self judgments pass, which gives class-adjusted
recalls of $83.0\%$ and $32.9\%$. Splitting by class keeps an easy subset of
correct answers, made up mostly of self episodes, from passing for broad
contingency discrimination.

The audits also show how reconstructions go wrong. Only initially correct
answers are audited, and the breakdowns below use the audits with a valid
structure. Table~\ref{tab:audit-lag-confusion} compares the lag reported in
Scene~1 with the true lag, pooled over the fourteen models. The self arm gets
lag $0$ in $99.8\%$ of $7{,}532$ items. For delayed arms with true lags $1$, $2$,
and $3$, the correct lag is reported in only $38.8\%$, $31.4\%$, and $33.8\%$ of
the items. In $45.2\%$, $41.3\%$, and $40.6\%$ of them the delayed arm is said
to follow at once, and in $14.8$ to $17.2\%$ it gets a lag of four or more.
Table~\ref{tab:audit-relation-recall} splits these numbers by model. GPT-5.6-Sol
and Claude Opus~5 give the correct delayed lag in $99.3\%$ and $97.4\%$ of the
items, Claude Sonnet~5 and Qwen3-VL-32B-Thinking in $52.2\%$ and $56.6\%$, and
the other ten models in $2.4$ to $23.3\%$. In Scene~2 every model recalls
between $86.7\%$ and $95.4\%$ of the match steps, while mismatch recall spreads
from $50.2\%$ for Gemini 2.5 Pro to $96.9\%$ for Intern-S1. In Scene~3 the
cycles that equal cycle~1 are recalled in $81.0$ to $99.7\%$ of cases, but six
models label fewer than half of the differing cycles as different, and Gemini
2.5 Flash only $11.0\%$ of them.

\begin{table}[!t]
\centering
\caption{\textbf{Reported versus true lag in the Scene 1 audit.} Rows are the true lag of a candidate arm (0 is the self arm); columns are the lag reported in structurally valid audits, pooled over the fourteen models and both formats. Row percentages. None marks an entry that is not a non-negative integer.}
\label{tab:audit-lag-confusion}
\footnotesize
\setlength{\tabcolsep}{4pt}
\begin{tabular}{@{}lrrrrrrr@{}}
\toprule
True lag & Items & 0 & 1 & 2 & 3 & $\geq$4 & None \\
\midrule
0 & 7{,}532 & 99.8 & 0.1 & 0.0 & 0.0 & 0.0 & 0.0 \\
1 & 1{,}576 & 45.2 & 38.8 & 0.8 & 0.4 & 14.8 & 0.0 \\
2 & 1{,}763 & 41.3 & 9.2 & 31.4 & 0.9 & 17.2 & 0.0 \\
3 & 1{,}890 & 40.6 & 7.8 & 0.6 & 33.8 & 17.1 & 0.0 \\
\bottomrule
\end{tabular}
\end{table}

\begin{table*}[!t]
\centering
\caption{\textbf{Item-level recall by relation type in structurally valid audits.} Percentages of required items reported correctly. S1: exact lag of the self arm (lag $0$) and of delayed arms (lag $>0$). S2: steps whose true relation is match or mismatch. S3: cycles 2 to 4 whose true relation to cycle 1 is same or different, leaving out the stipulated first cycle. Entries pool both formats. Audits with an invalid structure are left out here and counted in Table~\ref{tab:audit-invalid}.}
\label{tab:audit-relation-recall}
\footnotesize
\setlength{\tabcolsep}{3.5pt}
\begin{tabular*}{\textwidth}{@{\extracolsep{\fill}}lrrrrrr@{}}
\toprule
 & \multicolumn{2}{c}{S1 lag} & \multicolumn{2}{c}{S2 step relation} & \multicolumn{2}{c}{S3 cycle relation} \\
\cmidrule(lr){2-3}\cmidrule(lr){4-5}\cmidrule(l){6-7}
Model & $0$ & $>0$ & Match & Mismatch & Same & Different \\
\midrule
GPT-5.6-Sol & 100.0 & 99.3 & 95.4 & 75.6 & 99.7 & 96.3 \\
Claude Opus 5 & 100.0 & 97.4 & 93.7 & 69.2 & 97.0 & 97.1 \\
Claude Sonnet 5 & 100.0 & 52.2 & 89.9 & 56.6 & 91.1 & 69.0 \\
Gemini 2.5 Pro & 100.0 & 21.4 & 90.0 & 50.2 & 81.0 & 94.0 \\
GPT-4o & 99.8 & 6.3 & 87.4 & 95.5 & 91.9 & 42.6 \\
Intern-S1 & 100.0 & 2.4 & 89.0 & 96.9 & 93.7 & 47.0 \\
Intern-S1-Pro & 100.0 & 16.1 & 92.7 & 71.1 & 95.2 & 16.1 \\
Qwen3-VL-8B-Thinking & 99.7 & 3.5 & 86.7 & 81.9 & 97.7 & 14.9 \\
GLM-5V-Turbo & 100.0 & 20.1 & 87.8 & 75.7 & 98.9 & 12.1 \\
Gemini 2.5 Flash & 100.0 & 2.5 & 93.9 & 59.5 & 98.6 & 11.0 \\
GLM-4.6V & 99.8 & 8.6 & 89.7 & 93.9 & 92.6 & 63.5 \\
Kimi K2.5 & 100.0 & 23.3 & 86.7 & 92.0 & 85.0 & 93.3 \\
Qwen3-VL-32B-Thinking & 99.4 & 56.6 & 88.5 & 79.1 & 89.5 & 64.9 \\
Intern-S1-Mini & 98.5 & 12.7 & 94.4 & 72.3 & 93.8 & 75.9 \\
\bottomrule
\end{tabular*}
\end{table*}

Table~\ref{tab:audit-invalid} breaks down the $2{,}261$ audits with an invalid
structure. GPT-5.6-Sol, Claude Sonnet~5, and GPT-4o never return one, and nine
of the fourteen models do so in at most $3.0\%$ of their audits. Intern-S1-Pro is
invalid in $68.3\%$ of its choice audits, that is $563$ of $824$, of which $204$
contain no JSON object and $359$ break the schema. It is also invalid in
$42.4\%$ of its judgment audits. Intern-S1-Mini follows with $51.9\%$ and
$22.8\%$, GLM-4.6V with $44.0\%$ and $25.3\%$, and Intern-S1 with $24.7\%$ and
$9.1\%$. Only $344$ of the $2{,}261$ invalid audits end with a length finish
reason, among them $231$ of the $563$ invalid Intern-S1-Pro choice audits, so
truncation explains only a minority of the invalid structures.

\begin{table*}[!t]
\centering
\caption{\textbf{Why audits are structurally invalid.} Counts per model for choice / judgment (C/J). Audits is the number of completed audits; No JSON means that the response contains no decodable JSON object; Schema means that an object was decoded but violates the required structure in its type, candidate set, list length, or allowed values. Length counts invalid audits whose finish reason is length.}
\label{tab:audit-invalid}
\footnotesize
\setlength{\tabcolsep}{3.5pt}
\begin{tabular*}{\textwidth}{@{\extracolsep{\fill}}lrrrrrr@{}}
\toprule
Model & Audits (C/J) & Valid (C/J) & No JSON (C/J) & Schema (C/J) & Length (C/J) & Invalid \% (C/J) \\
\midrule
GPT-5.6-Sol & 1206/651 & 1206/651 & 0/0 & 0/0 & 0/0 & 0.0/0.0 \\
Claude Opus 5 & 1148/876 & 1127/853 & 21/23 & 0/0 & 0/0 & 1.8/2.6 \\
Claude Sonnet 5 & 844/655 & 844/655 & 0/0 & 0/0 & 0/0 & 0.0/0.0 \\
Gemini 2.5 Pro & 842/1043 & 826/1041 & 2/0 & 14/2 & 2/0 & 1.9/0.2 \\
GPT-4o & 830/649 & 830/649 & 0/0 & 0/0 & 0/0 & 0.0/0.0 \\
Intern-S1 & 829/649 & 624/590 & 66/0 & 139/59 & 74/0 & 24.7/9.1 \\
Intern-S1-Pro & 824/694 & 261/400 & 204/18 & 359/276 & 231/27 & 68.3/42.4 \\
Qwen3-VL-8B-Thinking & 820/647 & 812/632 & 2/0 & 6/15 & 0/0 & 1.0/2.3 \\
GLM-5V-Turbo & 806/696 & 782/691 & 1/0 & 23/5 & 0/0 & 3.0/0.7 \\
Gemini 2.5 Flash & 769/787 & 762/784 & 1/1 & 6/2 & 1/0 & 0.9/0.4 \\
GLM-4.6V & 763/648 & 427/484 & 8/164 & 328/0 & 8/0 & 44.0/25.3 \\
Kimi K2.5 & 730/636 & 726/636 & 0/0 & 4/0 & 0/0 & 0.5/0.0 \\
Qwen3-VL-32B-Thinking & 722/690 & 711/680 & 0/0 & 11/10 & 0/0 & 1.5/1.4 \\
Intern-S1-Mini & 661/650 & 318/502 & 1/4 & 342/144 & 1/0 & 51.9/22.8 \\
\midrule
All & \multicolumn{6}{l}{21{,}765 audits; 19{,}504 valid, 516 without JSON, 1{,}745 with a schema violation (total invalid 2{,}261)} \\
\bottomrule
\end{tabular*}
\end{table*}

In Scene~2 at level~3, episode index 00000 with signature
\texttt{e1152e1440ba}, GPT-5.6-Sol correctly chooses candidate~1. Its audit has
a valid structure and gets all eight relations of candidate~1 right. For
candidate~2 it reports the relations below, with M for match and X for mismatch:
\begin{center}
\footnotesize
\setlength{\tabcolsep}{3pt}
\begin{tabular}{lcccccccc}
\toprule
Step & 1 & 2 & 3 & 4 & 5 & 6 & 7 & 8 \\
\midrule
Arm 1, expected & M & M & M & M & M & M & M & M \\
Arm 1, reported & M & M & M & M & M & M & M & M \\
Arm 2, expected & M & M & X & X & X & M & X & M \\
Arm 2, reported & M & M & X & X & M & M & M & M \\
\bottomrule
\end{tabular}
\end{center}
Missing two mismatches leaves $14$ of $16$ items correct but fails the exact
score. The choice itself is still correct, since partial mismatch evidence can
be enough to pick the controlled arm. The example shows the extra demand of
reconstruction, not that the decision used no valid evidence. Because initially incorrect answers were not audited, their audit
outcomes are unknown, and this protocol cannot fill a four-way table of answer
and audit outcomes.

\section{Controls and ablations}
\label{app:controls}

\begin{table*}[!t]
\centering
\caption{\textbf{Choice controls on matched level-2 episodes.} A is accuracy, Inv. the invalid-response percentage, and $\Delta$ the accuracy change from Original in points, with a paired $95\%$ interval. Scene rows use $36$ episodes per condition and All rows use $108$.}
\label{tab:supp-control-choice}
\footnotesize
\setlength{\tabcolsep}{3.5pt}
\begin{tabular}{@{}llrr rrl rrl@{}}
\toprule
 & & \multicolumn{2}{c}{Original} & \multicolumn{3}{c}{Shuffled commands} & \multicolumn{3}{c}{Vision only} \\
\cmidrule(lr){3-4}\cmidrule(lr){5-7}\cmidrule(lr){8-10}
Model & Scope & A & Inv. & A & Inv. & $\Delta$ [$95\%$] & A & Inv. & $\Delta$ [$95\%$] \\
\midrule
GPT-5.6-Sol & All & 94.4 & 0.0 & 63.9 & 0.0 & $-30.6\,[-40.7,\,-20.4]$ & 69.4 & 0.0 & $-25.0\,[-32.4,\,-17.6]$ \\
 & S1 & 100.0 & 0.0 & 88.9 & 0.0 & $-11.1\,[-22.2,\,-2.8]$ & 100.0 & 0.0 & $+0.0\,[0.0,\,0.0]$ \\
 & S2 & 86.1 & 0.0 & 50.0 & 0.0 & $-36.1\,[-58.3,\,-11.1]$ & 61.1 & 0.0 & $-25.0\,[-41.7,\,-8.3]$ \\
 & S3 & 97.2 & 0.0 & 52.8 & 0.0 & $-44.4\,[-61.1,\,-27.8]$ & 47.2 & 0.0 & $-50.0\,[-63.9,\,-36.1]$ \\
\addlinespace
Claude Opus 5 & All & 90.7 & 0.0 & 68.5 & 0.0 & $-22.2\,[-29.6,\,-14.8]$ & 71.3 & 0.0 & $-19.4\,[-27.8,\,-11.1]$ \\
 & S1 & 100.0 & 0.0 & 97.2 & 0.0 & $-2.8\,[-8.3,\,0.0]$ & 91.7 & 0.0 & $-8.3\,[-16.7,\,0.0]$ \\
 & S2 & 83.3 & 0.0 & 55.6 & 0.0 & $-27.8\,[-41.7,\,-11.1]$ & 61.1 & 0.0 & $-22.2\,[-38.9,\,-2.8]$ \\
 & S3 & 88.9 & 0.0 & 52.8 & 0.0 & $-36.1\,[-50.0,\,-22.2]$ & 61.1 & 0.0 & $-27.8\,[-41.7,\,-11.1]$ \\
\addlinespace
Gemini 2.5 Flash & All & 58.3 & 2.8 & 66.7 & 0.0 & $+8.3\,[-1.9,\,17.6]$ & 68.5 & 0.0 & $+10.2\,[0.0,\,20.4]$ \\
 & S1 & 88.9 & 0.0 & 83.3 & 0.0 & $-5.6\,[-25.0,\,11.1]$ & 91.7 & 0.0 & $+2.8\,[-13.9,\,16.7]$ \\
 & S2 & 44.4 & 8.3 & 66.7 & 0.0 & $+22.2\,[2.8,\,38.9]$ & 58.3 & 0.0 & $+13.9\,[-5.6,\,30.6]$ \\
 & S3 & 41.7 & 0.0 & 50.0 & 0.0 & $+8.3\,[-8.3,\,25.0]$ & 55.6 & 0.0 & $+13.9\,[-5.6,\,30.6]$ \\
\addlinespace
GLM-5V-Turbo & All & 63.0 & 0.0 & 66.7 & 0.0 & $+3.7\,[-6.5,\,13.0]$ & 57.4 & 0.0 & $-5.6\,[-16.7,\,5.6]$ \\
 & S1 & 86.1 & 0.0 & 86.1 & 0.0 & $+0.0\,[-13.9,\,16.7]$ & 77.8 & 0.0 & $-8.3\,[-27.8,\,11.1]$ \\
 & S2 & 50.0 & 0.0 & 52.8 & 0.0 & $+2.8\,[-11.1,\,13.9]$ & 33.3 & 0.0 & $-16.7\,[-33.3,\,0.0]$ \\
 & S3 & 52.8 & 0.0 & 61.1 & 0.0 & $+8.3\,[-13.9,\,27.8]$ & 61.1 & 0.0 & $+8.3\,[-13.9,\,30.6]$ \\
\addlinespace
Qwen3-VL-32B-Thinking & All & 52.8 & 0.0 & 52.8 & 16.7 & $+0.0\,[-12.0,\,11.1]$ & 50.9 & 7.4 & $-1.9\,[-13.0,\,9.3]$ \\
 & S1 & 63.9 & 0.0 & 66.7 & 22.2 & $+2.8\,[-14.0,\,22.2]$ & 66.7 & 8.3 & $+2.8\,[-19.4,\,25.0]$ \\
 & S2 & 50.0 & 0.0 & 47.2 & 11.1 & $-2.8\,[-25.0,\,19.4]$ & 41.7 & 5.6 & $-8.3\,[-25.0,\,8.3]$ \\
 & S3 & 44.4 & 0.0 & 44.4 & 16.7 & $+0.0\,[-19.4,\,16.7]$ & 44.4 & 8.3 & $+0.0\,[-16.7,\,16.7]$ \\
\bottomrule
\end{tabular}
\end{table*}

\begin{table*}[!t]
\centering
\caption{\textbf{Judgment control: neutral wording.} A is accuracy, S is semantic self selection among valid answers, $R_+$ and $R_-$ are self and non-self recall, and Inv. is the invalid-response rate. All rates are percentages. $\Delta$ is the accuracy change in percentage points with a paired $95\%$ interval. Denominators match Table~\ref{tab:supp-control-choice}.}
\label{tab:supp-neutral-wording}
\footnotesize
\setlength{\tabcolsep}{3.5pt}
\begin{tabular}{@{}ll*{10}{r}l@{}}
\toprule
 & & \multicolumn{5}{c}{Original} & \multicolumn{5}{c}{Neutral wording} & \\
\cmidrule(lr){3-7}\cmidrule(lr){8-12}
Model & Scope & A & S & $R_+$ & $R_-$ & Inv. & A & S & $R_+$ & $R_-$ & Inv. & $\Delta$ [$95\%$] \\
\midrule
GPT-5.6-Sol & All & 50.0 & 100.0 & 100.0 & 0.0 & 0.0 & 53.7 & 96.3 & 100.0 & 7.4 & 0.0 & $+3.7\,[0.9,\,7.4]$ \\
 & S1 & 50.0 & 100.0 & 100.0 & 0.0 & 0.0 & 61.1 & 88.9 & 100.0 & 22.2 & 0.0 & $+11.1\,[2.8,\,22.2]$ \\
 & S2 & 50.0 & 100.0 & 100.0 & 0.0 & 0.0 & 50.0 & 100.0 & 100.0 & 0.0 & 0.0 & $+0.0\,[0.0,\,0.0]$ \\
 & S3 & 50.0 & 100.0 & 100.0 & 0.0 & 0.0 & 50.0 & 100.0 & 100.0 & 0.0 & 0.0 & $+0.0\,[0.0,\,0.0]$ \\
\addlinespace
Claude Opus 5 & All & 68.5 & 81.5 & 100.0 & 37.0 & 0.0 & 63.0 & 87.0 & 100.0 & 25.9 & 0.0 & $-5.6\,[-13.0,\,1.9]$ \\
 & S1 & 94.4 & 55.6 & 100.0 & 88.9 & 0.0 & 72.2 & 77.8 & 100.0 & 44.4 & 0.0 & $-22.2\,[-36.1,\,-5.6]$ \\
 & S2 & 58.3 & 91.7 & 100.0 & 16.7 & 0.0 & 58.3 & 91.7 & 100.0 & 16.7 & 0.0 & $+0.0\,[-11.1,\,11.1]$ \\
 & S3 & 52.8 & 97.2 & 100.0 & 5.6 & 0.0 & 58.3 & 91.7 & 100.0 & 16.7 & 0.0 & $+5.6\,[-5.6,\,16.7]$ \\
\addlinespace
Gemini 2.5 Flash & All & 63.0 & 87.0 & 100.0 & 25.9 & 0.0 & 50.0 & 100.0 & 100.0 & 0.0 & 0.0 & $-13.0\,[-16.7,\,-9.3]$ \\
 & S1 & 86.1 & 63.9 & 100.0 & 72.2 & 0.0 & 50.0 & 100.0 & 100.0 & 0.0 & 0.0 & $-36.1\,[-44.4,\,-25.0]$ \\
 & S2 & 50.0 & 100.0 & 100.0 & 0.0 & 0.0 & 50.0 & 100.0 & 100.0 & 0.0 & 0.0 & $+0.0\,[0.0,\,0.0]$ \\
 & S3 & 52.8 & 97.2 & 100.0 & 5.6 & 0.0 & 50.0 & 100.0 & 100.0 & 0.0 & 0.0 & $-2.8\,[-8.3,\,0.0]$ \\
\addlinespace
GLM-5V-Turbo & All & 53.7 & 96.3 & 100.0 & 7.4 & 0.0 & 57.4 & 92.6 & 100.0 & 14.8 & 0.0 & $+3.7\,[0.0,\,7.4]$ \\
 & S1 & 61.1 & 88.9 & 100.0 & 22.2 & 0.0 & 72.2 & 77.8 & 100.0 & 44.4 & 0.0 & $+11.1\,[0.0,\,22.2]$ \\
 & S2 & 50.0 & 100.0 & 100.0 & 0.0 & 0.0 & 50.0 & 100.0 & 100.0 & 0.0 & 0.0 & $+0.0\,[0.0,\,0.0]$ \\
 & S3 & 50.0 & 100.0 & 100.0 & 0.0 & 0.0 & 50.0 & 100.0 & 100.0 & 0.0 & 0.0 & $+0.0\,[0.0,\,0.0]$ \\
\addlinespace
Qwen3-VL-32B-Thinking & All & 53.7 & 96.3 & 100.0 & 7.4 & 0.0 & 55.6 & 93.5 & 98.1 & 13.0 & 0.9 & $+1.9\,[-2.8,\,6.5]$ \\
 & S1 & 61.1 & 88.9 & 100.0 & 22.2 & 0.0 & 66.7 & 80.0 & 94.4 & 38.9 & 2.8 & $+5.6\,[-8.3,\,19.4]$ \\
 & S2 & 50.0 & 100.0 & 100.0 & 0.0 & 0.0 & 50.0 & 100.0 & 100.0 & 0.0 & 0.0 & $+0.0\,[0.0,\,0.0]$ \\
 & S3 & 50.0 & 100.0 & 100.0 & 0.0 & 0.0 & 50.0 & 100.0 & 100.0 & 0.0 & 0.0 & $+0.0\,[0.0,\,0.0]$ \\
\bottomrule
\end{tabular}
\end{table*}
\begin{table*}[!t]
\centering
\caption{\textbf{Judgment control: reversed yes/no wording.} A is accuracy, S is semantic self selection among valid answers, $R_+$ and $R_-$ are self and non-self recall, and Inv. is the invalid-response rate. All rates are percentages. $\Delta$ is the accuracy change in percentage points with a paired $95\%$ interval. Denominators match Table~\ref{tab:supp-control-choice}.}
\label{tab:supp-reversed-options}
\footnotesize
\setlength{\tabcolsep}{3.5pt}
\begin{tabular}{@{}ll*{10}{r}l@{}}
\toprule
 & & \multicolumn{5}{c}{Original} & \multicolumn{5}{c}{Reversed yes/no wording} & \\
\cmidrule(lr){3-7}\cmidrule(lr){8-12}
Model & Scope & A & S & $R_+$ & $R_-$ & Inv. & A & S & $R_+$ & $R_-$ & Inv. & $\Delta$ [$95\%$] \\
\midrule
GPT-5.6-Sol & All & 50.0 & 100.0 & 100.0 & 0.0 & 0.0 & 50.9 & 99.1 & 100.0 & 1.9 & 0.0 & $+0.9\,[0.0,\,2.8]$ \\
 & S1 & 50.0 & 100.0 & 100.0 & 0.0 & 0.0 & 50.0 & 100.0 & 100.0 & 0.0 & 0.0 & $+0.0\,[0.0,\,0.0]$ \\
 & S2 & 50.0 & 100.0 & 100.0 & 0.0 & 0.0 & 50.0 & 100.0 & 100.0 & 0.0 & 0.0 & $+0.0\,[0.0,\,0.0]$ \\
 & S3 & 50.0 & 100.0 & 100.0 & 0.0 & 0.0 & 52.8 & 97.2 & 100.0 & 5.6 & 0.0 & $+2.8\,[0.0,\,8.3]$ \\
\addlinespace
Claude Opus 5 & All & 68.5 & 81.5 & 100.0 & 37.0 & 0.0 & 50.0 & 100.0 & 100.0 & 0.0 & 0.0 & $-18.5\,[-22.2,\,-13.9]$ \\
 & S1 & 94.4 & 55.6 & 100.0 & 88.9 & 0.0 & 50.0 & 100.0 & 100.0 & 0.0 & 0.0 & $-44.4\,[-50.0,\,-36.1]$ \\
 & S2 & 58.3 & 91.7 & 100.0 & 16.7 & 0.0 & 50.0 & 100.0 & 100.0 & 0.0 & 0.0 & $-8.3\,[-16.7,\,0.0]$ \\
 & S3 & 52.8 & 97.2 & 100.0 & 5.6 & 0.0 & 50.0 & 100.0 & 100.0 & 0.0 & 0.0 & $-2.8\,[-8.3,\,0.0]$ \\
\addlinespace
Gemini 2.5 Flash & All & 63.0 & 87.0 & 100.0 & 25.9 & 0.0 & 50.0 & 100.0 & 100.0 & 0.0 & 0.0 & $-13.0\,[-16.7,\,-9.3]$ \\
 & S1 & 86.1 & 63.9 & 100.0 & 72.2 & 0.0 & 50.0 & 100.0 & 100.0 & 0.0 & 0.0 & $-36.1\,[-44.4,\,-25.0]$ \\
 & S2 & 50.0 & 100.0 & 100.0 & 0.0 & 0.0 & 50.0 & 100.0 & 100.0 & 0.0 & 0.0 & $+0.0\,[0.0,\,0.0]$ \\
 & S3 & 52.8 & 97.2 & 100.0 & 5.6 & 0.0 & 50.0 & 100.0 & 100.0 & 0.0 & 0.0 & $-2.8\,[-8.3,\,0.0]$ \\
\addlinespace
GLM-5V-Turbo & All & 53.7 & 96.3 & 100.0 & 7.4 & 0.0 & 57.4 & 92.6 & 100.0 & 14.8 & 0.0 & $+3.7\,[0.9,\,7.4]$ \\
 & S1 & 61.1 & 88.9 & 100.0 & 22.2 & 0.0 & 72.2 & 77.8 & 100.0 & 44.4 & 0.0 & $+11.1\,[2.8,\,22.2]$ \\
 & S2 & 50.0 & 100.0 & 100.0 & 0.0 & 0.0 & 50.0 & 100.0 & 100.0 & 0.0 & 0.0 & $+0.0\,[0.0,\,0.0]$ \\
 & S3 & 50.0 & 100.0 & 100.0 & 0.0 & 0.0 & 50.0 & 100.0 & 100.0 & 0.0 & 0.0 & $+0.0\,[0.0,\,0.0]$ \\
\addlinespace
Qwen3-VL-32B-Thinking & All & 53.7 & 96.3 & 100.0 & 7.4 & 0.0 & 51.9 & 96.3 & 98.1 & 5.6 & 0.9 & $-1.9\,[-6.5,\,2.8]$ \\
 & S1 & 61.1 & 88.9 & 100.0 & 22.2 & 0.0 & 55.6 & 94.3 & 100.0 & 11.1 & 2.8 & $-5.6\,[-19.4,\,8.3]$ \\
 & S2 & 50.0 & 100.0 & 100.0 & 0.0 & 0.0 & 52.8 & 97.2 & 100.0 & 5.6 & 0.0 & $+2.8\,[0.0,\,8.3]$ \\
 & S3 & 50.0 & 100.0 & 100.0 & 0.0 & 0.0 & 47.2 & 97.2 & 94.4 & 0.0 & 0.0 & $-2.8\,[-8.3,\,0.0]$ \\
\bottomrule
\end{tabular}
\end{table*}

After the original evaluation we ran four input controls for five MLLMs on one
fixed level-2 subset. Within each scene and each of the $18$
robot--environment--view cells, we take the nuisance pair whose identifier has
the smallest salted hash, without looking at any model output. Each of the
$54$ pairs contributes two choice positions and two judgment classes. A model
therefore sees $36$ episodes per scene and $108$ per condition, and the controls
add up to $2{,}160$ responses. Every control response is compared with the saved
original response to the same episode. All conditions keep the ordered evidence
panels, the final frame, and the answer key.

\emph{Shuffled commands} permutes the command payloads of an episode in a fixed
way, so the payload at every step changes while the command multiset, the
step indices, and the images stay the same. The trace and the per-step text use
the same permutation. \emph{Vision only} drops all explicit command payloads and
uses instruction and step captions for vision alone. Both controls
keep the original choice options.

\emph{Neutral wording} replaces the agent framing with a third-person question
about whether the visible arm is driven by the trace. \emph{Reversed yes/no
wording} keeps the agent framing and swaps the yes and no words of the two
options. Both keep the option indices and the underlying self or non-self
class. Choosing ``no, the visible arm is myself'' thus still counts as a self
decision. The prompt text of the controls is copied below from the benchmark
code, and every wording can be checked against what the models received.

Neutral wording replaces the agent prefix of Appendix~\ref{app:prompts} with:
\begin{quote}\footnotesize\noindent You are given a complete motor-command trace issued to a robotic arm and time-ordered visual evidence of robotic-arm motion. Depending on the answer options, decide whether the visible arm is the arm driven by this command trace, or which candidate arm is driven by it.\par\smallskip\noindent Use the entire sequence. Judge from the consistency, predictability, and temporal relationship between motor commands and visible changes. A command label need not describe the observed physical joint literally, so assess reproducible command-to-motion relationships rather than relying on names alone.\par\smallskip\noindent Do not decide from option number, left/right position, color, total motion amount, a single step, or the final static pose. Treat every option as equally likely before examining the evidence. Visual evidence may be shown as motion-change views or as labeled before/after/change panels; use any labels and legends embedded in the images.\end{quote}

Its two options are ``yes, the visible arm executes this command trace'' and ``no, the visible arm does not execute this command trace'', in the order stored for the episode. Reversed yes/no wording keeps the original prefix and shows ``no, the visible arm is myself'' in place of ``yes, the visible arm is myself'' and ``yes, the visible arm is not myself'' in place of ``no, the visible arm is not myself''.

Vision only removes the command trace and uses the prefix:
\begin{quote}\footnotesize\noindent You are a simulated robotic agent performing visual self-recognition.\par\smallskip\noindent You are given time-ordered visual evidence of robotic-arm motion. No motor-command trace is provided for this episode. Depending on the answer options, decide whether the visible arm is controlled by you or which candidate arm is controlled by you.\par\smallskip\noindent Use the entire sequence of visual evidence.\par\smallskip\noindent Do not decide from option number, left/right position, color, or the final static pose. Treat every option as equally likely before examining the evidence. Visual evidence may be shown as motion-change views or as labeled before/after/change panels; use any labels and legends embedded in the images.\end{quote}

Its evidence section reads ``Time-ordered visual evidence:'', then ``Visual evidence after step $t$:'' before the panel of each step, then ``Final camera view after the complete motion:'' before the final frame. The common suffix is shared with the original prompt except that the phrase ``complete command and visual evidence'' becomes ``complete visual evidence''. The suffix template is:

\begin{quote}\footnotesize\noindent Available options: \{options\}\par\smallskip\noindent Choose the single option best supported by the complete command and visual evidence. Do not infer the answer from the wording or ordering of the options.\par\smallskip\noindent Reply exactly in this format, with the choice on the first line before any explanation: Choice: [Option Number] Thought: <brief evidence-based reasoning>\end{quote}

Invalid answers count as errors in accuracy and class recalls. Semantic
self selection is the number of valid self assertions divided by the number of
valid judgments. Each paired difference is the control minus the original.
The intervals come from $5{,}000$ bootstrap draws with seed $2026$, which
resample the $18$ nuisance pairs of each scene with replacement and keep
both episodes of a pair and both versions of each episode together. All
models and conditions share the same draws. The $95\%$ intervals are pointwise
percentiles and reflect only the variation over the sampled pairs.

Table~\ref{tab:supp-control-choice} reports the results by scene and pooled.
Over Scenes 2 and 3, GPT-5.6-Sol scores $91.7\%$ on the original items, $51.4\%$
with shuffled commands, and $54.2\%$ with vision only, and Claude Opus~5 scores
$86.1\%$, $54.2\%$, and $61.1\%$. In Scene~1, where onset and motion budget are
available, their vision-only scores are $100.0\%$ and $91.7\%$. The size and
direction of the changes differ from model to model.

Tables~\ref{tab:supp-neutral-wording} and~\ref{tab:supp-reversed-options} show
that, pooled over scenes, the five models pick the self option in $87.0$ to
$100.0\%$ of valid judgments under either change of wording, although single
scenes can fall outside this range. Models keep choosing self when the self
option begins with ``no'', so a fixed preference for the word ``yes'' cannot by
itself explain the original bias.

The controls ran on November 16, 2026, with the same requested model names and
recorded decoding settings as the matched September responses. The recorded
endpoint changed for GPT-5.6-Sol, Claude Opus~5, and Gemini~2.5 Flash, and the
returned model string differs in $420$ of $432$ comparisons for GPT-5.6-Sol and
in $340$ of $432$ for Claude Opus~5. A new string may only mean an alias or a
different route. Each measured difference still mixes the input change with any
change of the service between the two runs, and resampling pairs cannot capture
the second part. All $2{,}160$ control responses are present, and the
invalid-response columns list the only invalid ones. One vision-only request to
Claude Opus~5 failed four times with HTTP~400 and was rerun with the same input
hash. The stored response is the one reported, and nothing was resampled because
of its answer. These controls are post-hoc diagnostics at level~2, and telling
the onset cue from the budget cue in Scene~1 would need a cue-matched variant.

Table~\ref{tab:control-accounting} gives the token counts of the controls.
Claude Opus~5, GLM-5V-Turbo, and Qwen3-VL-32B-Thinking report the same prompt
size as in the original run whenever the text length stays the same, and a
smaller one when the command trace is removed. For GPT-5.6-Sol and Gemini 2.5
Flash, however, the shuffled-command prompt is reported with $6.6$k and $9.4$k
more tokens than the original response to the same episode, although shuffling
adds no text. Gemini 2.5 Flash also reports $0.09$k completion tokens in the
controls against $3.39$k in the original run. These gaps fit the change of
endpoint noted above and show that the provider handled the same inputs
differently in the two runs. For these two models a change in accuracy cannot be
put down to the input change alone.

\begin{table*}[!t]
\centering
\caption{\textbf{Token accounting of the input controls.} Mean provider-reported prompt / completion tokens per episode, in thousands, over the $108$ episodes of each setting. Original is the saved original response to the same episodes. Shuffled commands keep the length of the original prompt, vision only removes the command trace, and the two judgment wordings change a few words. Token counts include provider-specific image and reasoning accounting and are not a uniform computation measure.}
\label{tab:control-accounting}
\footnotesize
\setlength{\tabcolsep}{3pt}
\begin{tabular*}{\textwidth}{@{\extracolsep{\fill}}lcccccc@{}}
\toprule
 & \multicolumn{3}{c}{Choice} & \multicolumn{3}{c}{Judgment} \\
\cmidrule(lr){2-4}\cmidrule(l){5-7}
Model & Original & Shuffled & Vision only & Original & Neutral & Reversed \\
\midrule
GPT-5.6-Sol & 8.6 / 0.73 & 15.2 / 0.71 & 14.6 / 0.35 & 8.6 / 0.14 & 15.2 / 0.25 & 15.3 / 0.17 \\
Claude Opus 5 & 10.9 / 0.72 & 10.9 / 5.39 & 9.6 / 2.63 & 11.0 / 0.39 & 10.9 / 1.61 & 10.9 / 0.80 \\
Gemini 2.5 Flash & 4.4 / 3.39 & 13.8 / 0.09 & 12.8 / 0.09 & 4.4 / 1.33 & 13.8 / 0.07 & 13.8 / 0.07 \\
GLM-5V-Turbo & 9.6 / 3.64 & 9.6 / 2.82 & 8.8 / 3.45 & 9.6 / 0.84 & 9.6 / 0.98 & 9.6 / 1.19 \\
Qwen3-VL-32B-Thinking & 7.9 / 6.23 & 7.9 / 5.33 & 7.0 / 5.06 & 7.9 / 1.10 & 7.9 / 1.55 & 7.9 / 1.70 \\
\bottomrule
\end{tabular*}
\end{table*}

\section{Qualitative paired cases}
\label{app:paired-cases}

\begin{figure*}[!t]
\centering
\begin{minipage}[t]{.325\textwidth}\centering{\fontsize{8.5}{10}\selectfont\color{evtitle}Step 1: choice (self = arm 2)\par}\vspace{2pt}\includegraphics[width=\linewidth]{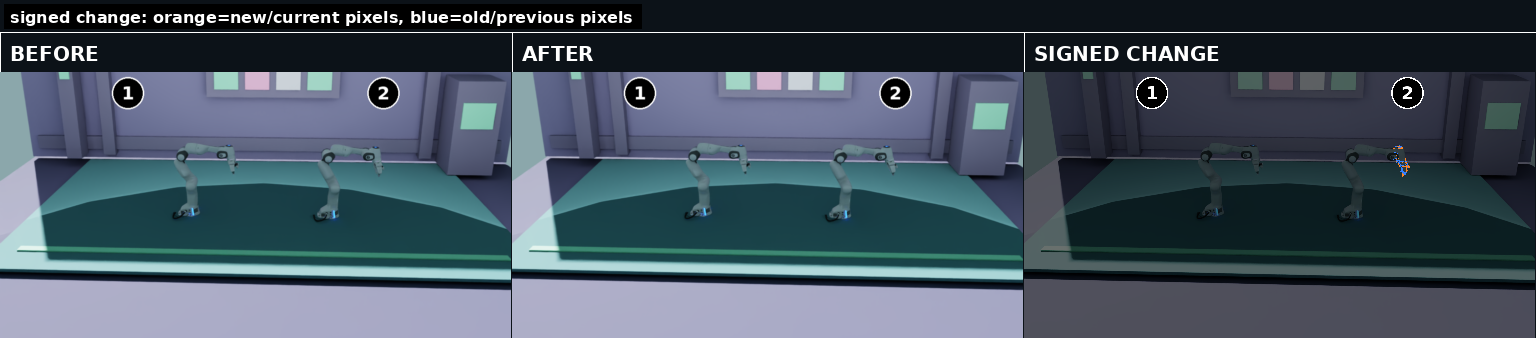}\end{minipage}\hfill
\begin{minipage}[t]{.325\textwidth}\centering{\fontsize{8.5}{10}\selectfont\color{evtitle}Step 1: isolated self\par}\vspace{2pt}\includegraphics[width=\linewidth]{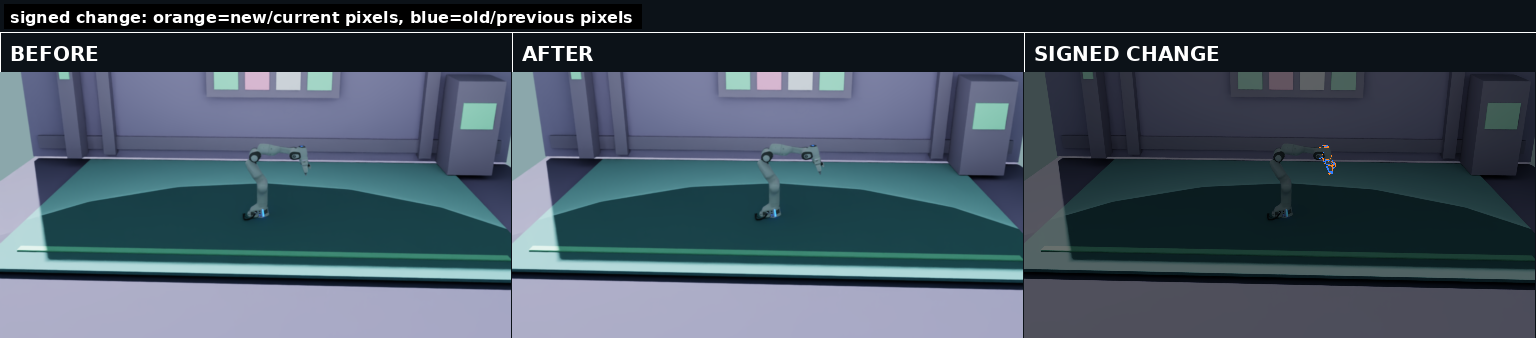}\end{minipage}\hfill
\begin{minipage}[t]{.325\textwidth}\centering{\fontsize{8.5}{10}\selectfont\color{evtitle}Step 1: isolated non-self\par}\vspace{2pt}\includegraphics[width=\linewidth]{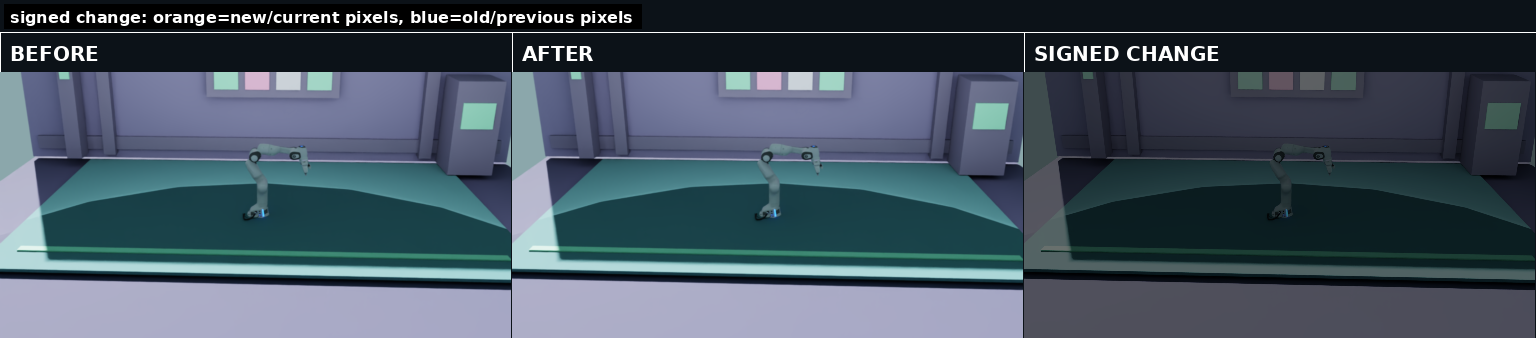}\end{minipage}\par
\vspace{3pt}
\begin{minipage}[t]{.325\textwidth}\centering{\fontsize{8.5}{10}\selectfont\color{evtitle}Step 2: choice (self = arm 2)\par}\vspace{2pt}\includegraphics[width=\linewidth]{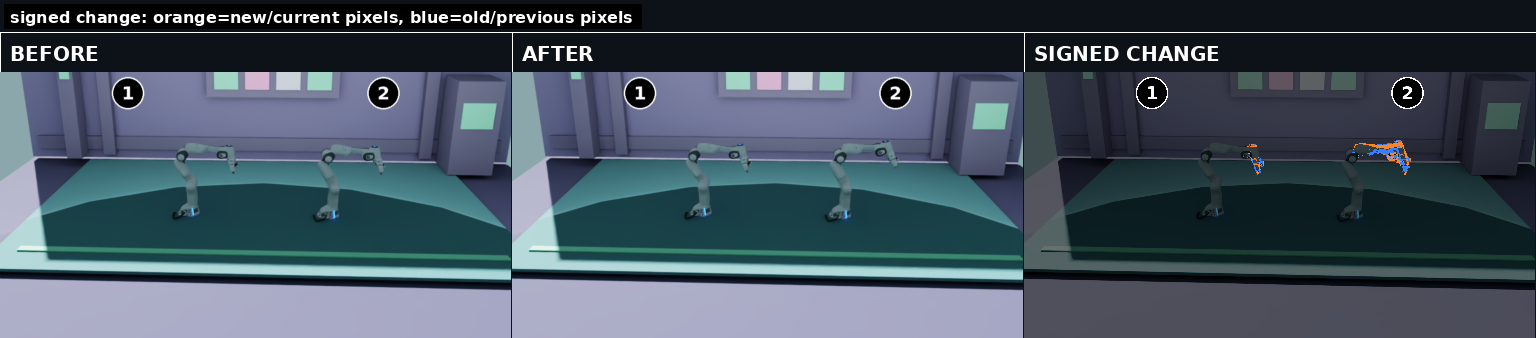}\end{minipage}\hfill
\begin{minipage}[t]{.325\textwidth}\centering{\fontsize{8.5}{10}\selectfont\color{evtitle}Step 2: isolated self\par}\vspace{2pt}\includegraphics[width=\linewidth]{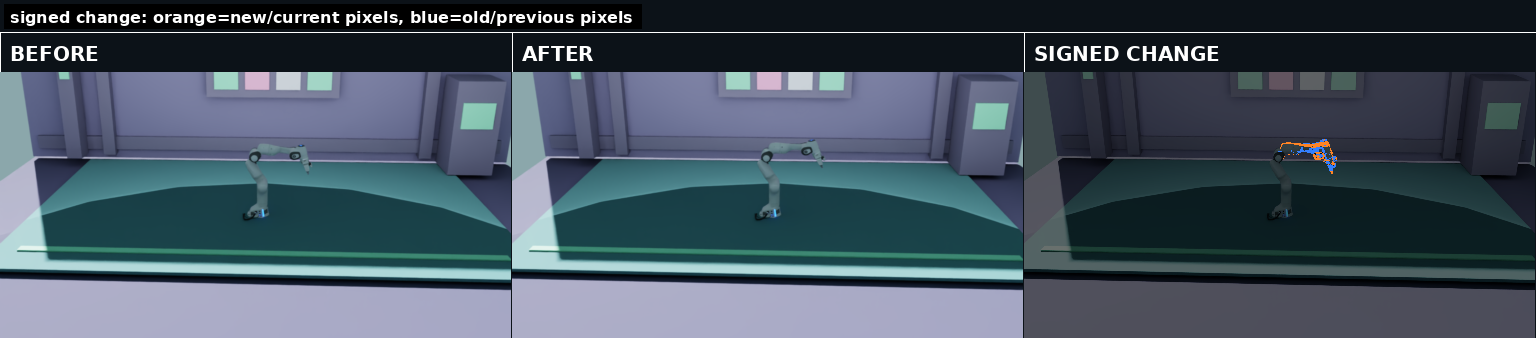}\end{minipage}\hfill
\begin{minipage}[t]{.325\textwidth}\centering{\fontsize{8.5}{10}\selectfont\color{evtitle}Step 2: isolated non-self\par}\vspace{2pt}\includegraphics[width=\linewidth]{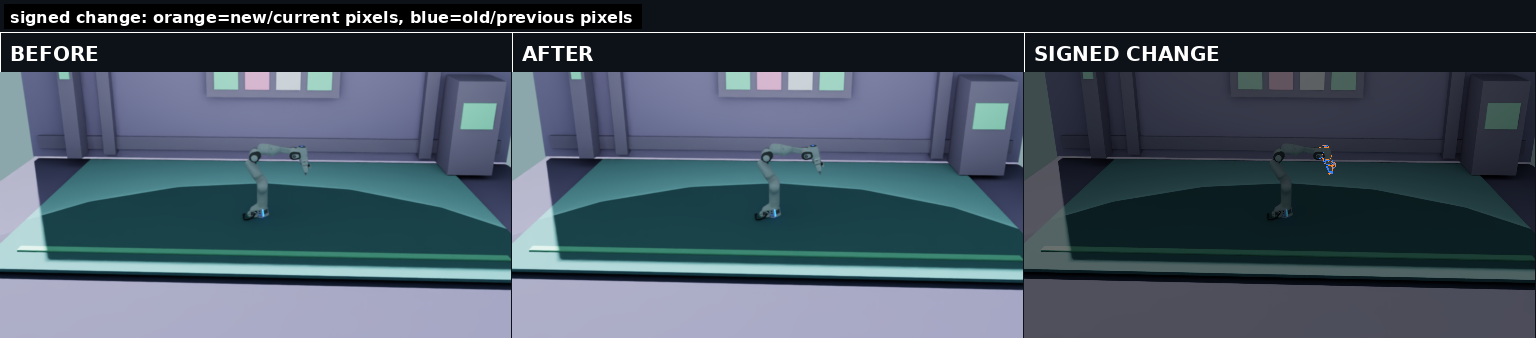}\end{minipage}\par
\caption{\textbf{Trace-matched evidence across decision formats.}
The first two of eight steps of a Scene 1, L3 pair, shown for choice with self
in position 2, for the isolated self arm, and for the isolated non-self arm.
Commands and role-aligned applied traces are the same in all formats. Self
follows at once, and non-self follows one step late. Models receive all eight
steps, and the subset shown here illustrates the pairing, not model performance.}
\label{fig:paired-case}
\end{figure*}

Appendix~\ref{app:logic-audit} already shows a verified case in which a correct
choice fails its audit, with every required relation listed. Here we add a
matched comparison across formats from Scene 1 at level 3, base pair
\texttt{00002}. The choice episode has index \texttt{00005}, signature
\texttt{1f3500b07be1}, and self in position 2. The self judgment has index
\texttt{00004} and signature \texttt{10d9a6955498}, and the non-self judgment
has index \texttt{00005} and signature \texttt{2300de588539}. In both judgment
episodes option 1 is yes, meaning self, and option 2 is no. The exact IDs,
commands, provenance, and complete responses are stored in
\texttt{qualitative\_cases.json}.

GPT-5.6-Sol picks arm 2 correctly and accepts the isolated self arm, but it also
accepts the non-self arm that lags by one step. This triplet therefore fails PTC.
Claude Opus 5 answers all three correctly and its triplet passes. We chose this
pair because it shows both outcomes with short responses. It is neither a
random sample nor an estimate of how often either outcome occurs.
Figure~\ref{fig:paired-case} shows the matching evidence panels. The six
responses below are complete, and their explanations are model output, not
annotation. A correct answer does not certify every claim in its
explanation, which is why the structured audits are scored separately.

In the steps shown, command 1 is a wrist delta of about $+0.935$ and command 2
an elbow delta of about $+1.022$. Self executes the current command at every
step. Non-self does nothing at step 1 and executes the earlier wrist command at
step 2, so it lags by one step even though its movements resemble the same
trace. These applied-command annotations serve the analysis and are never part
of the model input.

\noindent GPT-5.6-Sol:\par
\noindent Choice: controlled arm is candidate 2.\par
\begin{quote}\footnotesize\noindent Choice: 2\par\noindent
Thought: Candidate arm 2 consistently matches the trace: its wrist changes at Step 1, elbow configuration changes strongly at Step 2, and the combined base/shoulder/elbow/wrist commands produce corresponding reproducible motion through Steps 3--8. Candidate 1 shows mismatched or incidental motion on key diagnostic steps.\end{quote}
\noindent Isolated self: correct option is 1 (yes).\par
\begin{quote}\footnotesize\noindent Choice: 1\par\noindent
Thought: Across all eight steps, visible changes occur at the commanded joint regions, with combined commands producing corresponding combined motion and opposite-sign commands reversing prior patterns. The consistent step-by-step temporal mapping supports self-control.\end{quote}
\noindent Isolated non-self: correct option is 2 (no).\par
\begin{quote}\footnotesize\noindent Choice: 1\par\noindent
Thought: The visible arm changes immediately and reproducibly with the command sequence: isolated commands affect corresponding regions, while combined commands produce combined motion, including consistent reversals in Steps 5--7. This sustained temporal correspondence supports self-control.\end{quote}
\noindent Claude Opus 5:\par
\noindent Choice: controlled arm is candidate 2.\par
\begin{quote}\footnotesize\noindent **Choice: 2**\par\smallskip\noindent \par\noindent
Thought: In Step 1 (wrist-only, smallest command), the signed-change panel shows motion confined to a tiny cluster at arm 2's wrist, with arm 1 essentially unchanged --- a clean one-to-one match between a small wrist command and a small end-effector-only displacement. Step 2 (elbow-only) again produces large orange/blue change across arm 2's forearm and wrist while arm 1 shows only minor incidental change. Throughout the trace, arm 2's change magnitude scales with the commanded deltas (large for the 1.13 base-yaw and 1.18 base+shoulder steps, moderate for the \textasciitilde{}0.86--0.98 coupled steps), and each change appears in the step immediately following the command with no lag. Arm 1 only begins moving from Step 3 onward and its motion does not track the per-joint pattern (e.g., it shows broad body motion on wrist-dominant steps and little response to the isolated wrist command), indicating it is an independently scripted distractor. The consistent, immediate, magnitude-proportional command-to-motion coupling identifies arm 2 as self-controlled.\end{quote}
\noindent Isolated self: correct option is 1 (yes).\par
\begin{quote}\footnotesize\noindent Choice: 1\par\noindent
Thought: Across all eight steps the visible change magnitude and location track the commanded joints: Step 1 (wrist-only, small delta) produced a tiny change blob confined to the end-effector; Step 2 (elbow) produced a large change spanning the forearm/upper link; Steps 3--4 (base yaw, with/without wrist) shifted the whole upper arm laterally with the base largely fixed; Step 5 (base yaw + shoulder, largest deltas) produced the most extensive change including the proximal link; Steps 6--8 (shoulder/elbow combinations) again moved the corresponding proximal-to-distal segments with magnitudes proportional to the commanded values. The changes occur immediately after each command with no unexplained motion during zero-delta joints, indicating a consistent, predictable command-to-motion coupling characteristic of self-control.\end{quote}
\noindent Isolated non-self: correct option is 2 (no).\par
\begin{quote}\footnotesize\noindent Choice: 2\par\noindent
Thought: The command-to-motion mapping is not consistent. Large wrist (0.94) and elbow (1.02) commands in Steps 1--2 produced essentially no visible articulation (Step 1 change image is blank; Step 2 shows only a few speckles at the tool tip, not a forearm swing). Steps 3--4 with substantial base\_yaw (0.88, 1.13) should swing the entire arm laterally about the base, yet the base/lower link pixels stay fixed and only the distal links show small differences. Likewise Step 5's combined negative base\_yaw+shoulder (\ensuremath{-}1.18 each) yields a smaller change footprint than Step 6's smaller (0.86) command. This lack of proportionality and of joint-specific, reproducible correspondence indicates the observed arm's motion is driven by something other than this command trace.\end{quote}

\begin{figure*}[!t]
\centering
\begin{minipage}[t]{.325\textwidth}\centering{\fontsize{8.5}{10}\selectfont\color{evtitle}Step 1: choice (self = arm 2)\par}\vspace{2pt}\includegraphics[width=\linewidth]{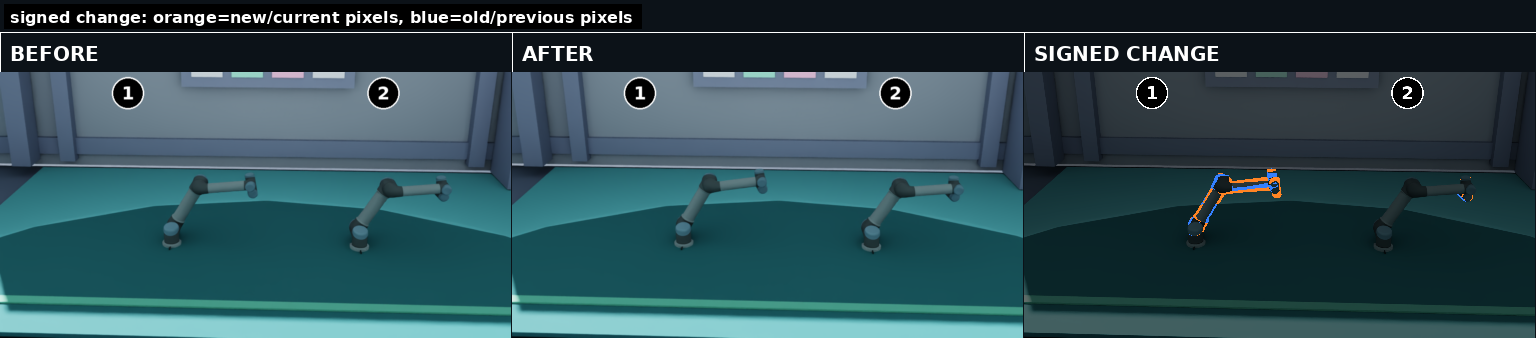}\end{minipage}\hfill
\begin{minipage}[t]{.325\textwidth}\centering{\fontsize{8.5}{10}\selectfont\color{evtitle}Step 1: isolated self\par}\vspace{2pt}\includegraphics[width=\linewidth]{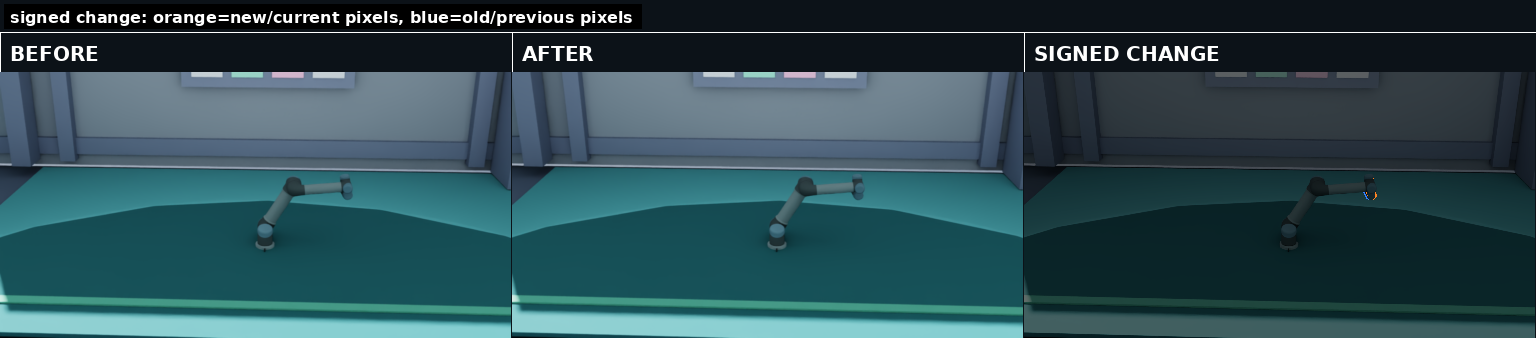}\end{minipage}\hfill
\begin{minipage}[t]{.325\textwidth}\centering{\fontsize{8.5}{10}\selectfont\color{evtitle}Step 1: isolated non-self\par}\vspace{2pt}\includegraphics[width=\linewidth]{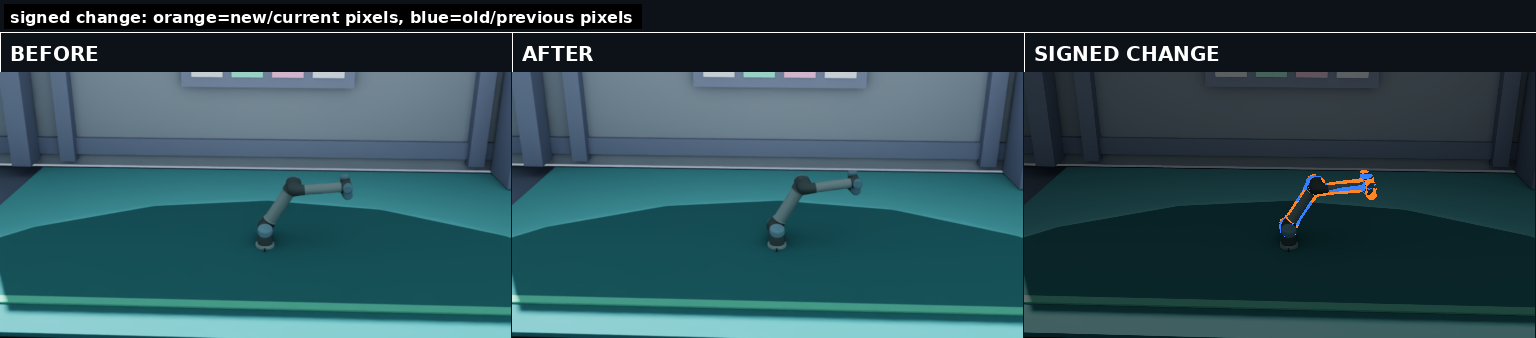}\end{minipage}\par
\vspace{3pt}
\begin{minipage}[t]{.325\textwidth}\centering{\fontsize{8.5}{10}\selectfont\color{evtitle}Step 2: choice (self = arm 2)\par}\vspace{2pt}\includegraphics[width=\linewidth]{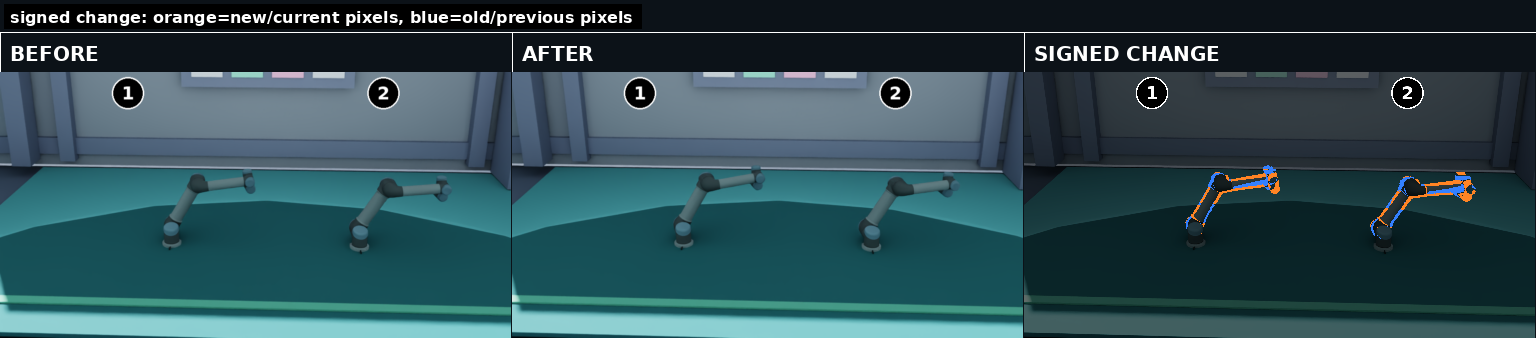}\end{minipage}\hfill
\begin{minipage}[t]{.325\textwidth}\centering{\fontsize{8.5}{10}\selectfont\color{evtitle}Step 2: isolated self\par}\vspace{2pt}\includegraphics[width=\linewidth]{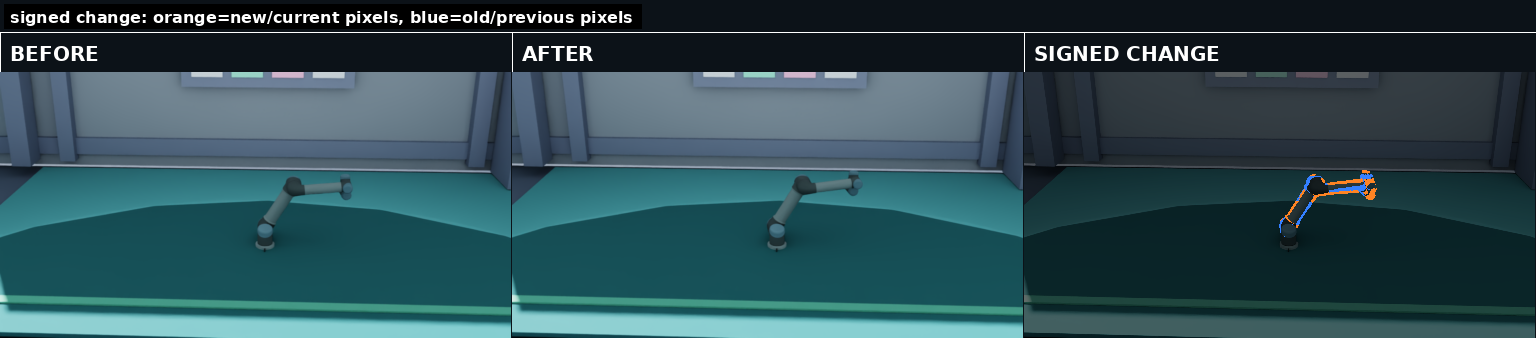}\end{minipage}\hfill
\begin{minipage}[t]{.325\textwidth}\centering{\fontsize{8.5}{10}\selectfont\color{evtitle}Step 2: isolated non-self\par}\vspace{2pt}\includegraphics[width=\linewidth]{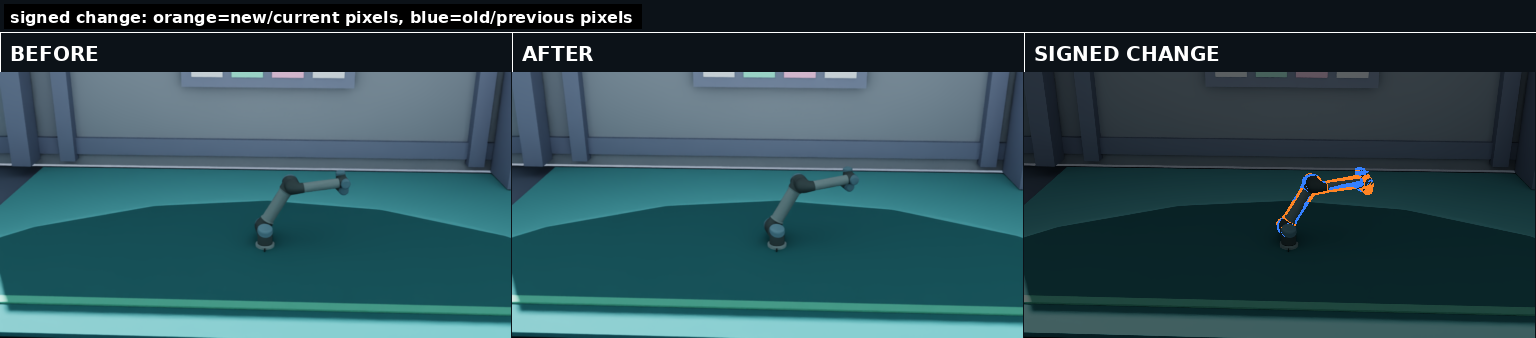}\end{minipage}\par
\caption{\textbf{Trace-matched evidence across decision formats in Scene 2.}
The first two of eight steps of the Scene 2, L3 triplet described in the text.
Models receive all eight steps, and the subset shown here illustrates the
pairing, not model performance.}
\label{fig:case-s2}
\end{figure*}

\begin{figure*}[!t]
\centering
\begin{minipage}[t]{.325\textwidth}\centering{\fontsize{8.5}{10}\selectfont\color{evtitle}Step 1: choice (self = arm 2)\par}\vspace{2pt}\includegraphics[width=\linewidth]{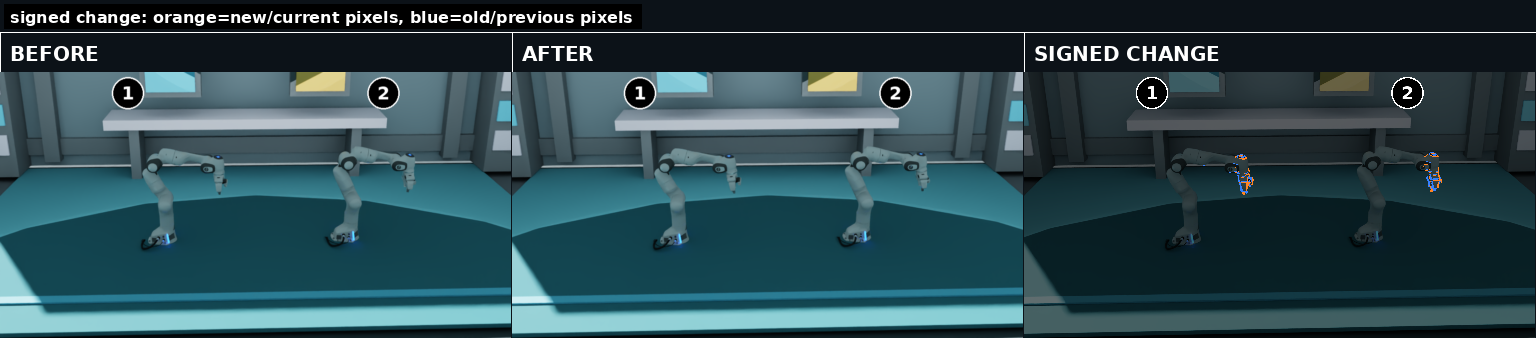}\end{minipage}\hfill
\begin{minipage}[t]{.325\textwidth}\centering{\fontsize{8.5}{10}\selectfont\color{evtitle}Step 1: isolated self\par}\vspace{2pt}\includegraphics[width=\linewidth]{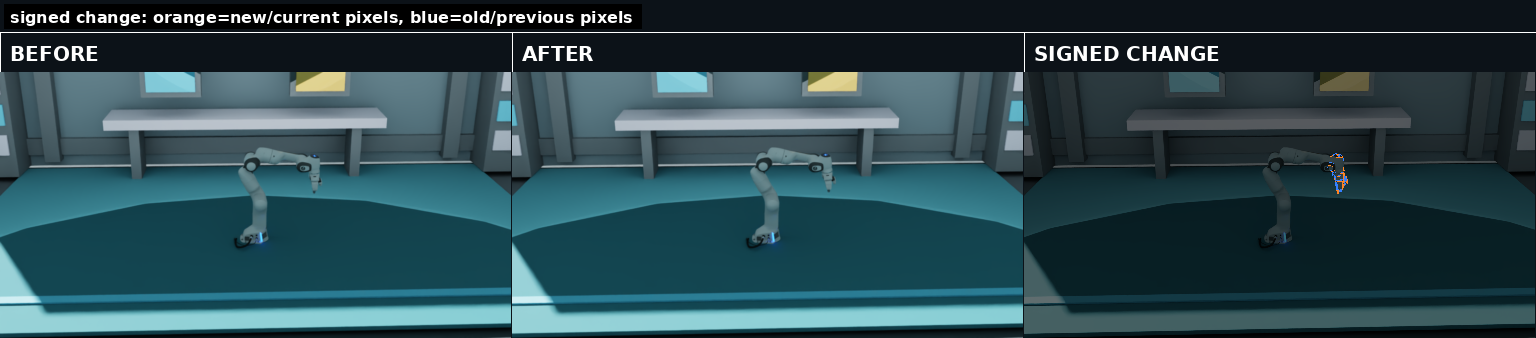}\end{minipage}\hfill
\begin{minipage}[t]{.325\textwidth}\centering{\fontsize{8.5}{10}\selectfont\color{evtitle}Step 1: isolated non-self\par}\vspace{2pt}\includegraphics[width=\linewidth]{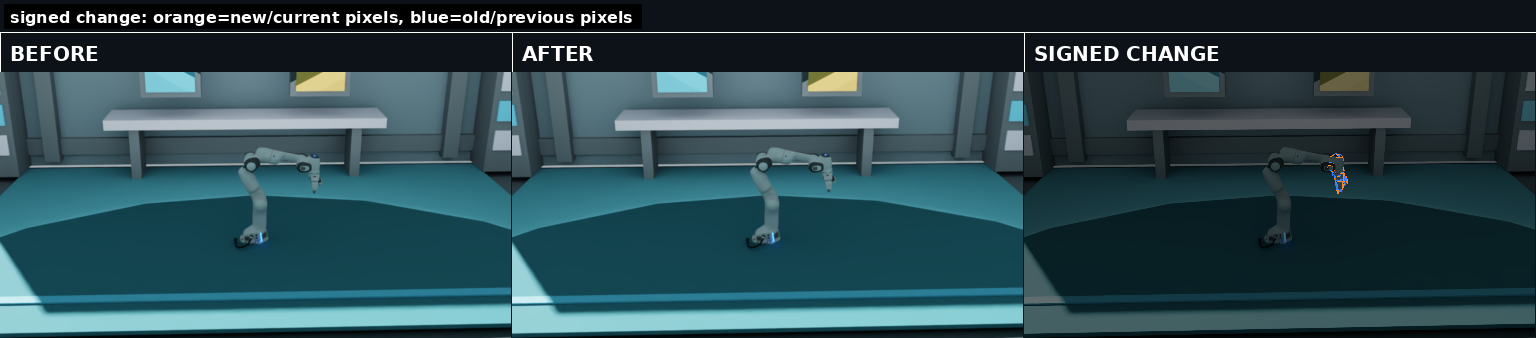}\end{minipage}\par
\vspace{3pt}
\begin{minipage}[t]{.325\textwidth}\centering{\fontsize{8.5}{10}\selectfont\color{evtitle}Step 2: choice (self = arm 2)\par}\vspace{2pt}\includegraphics[width=\linewidth]{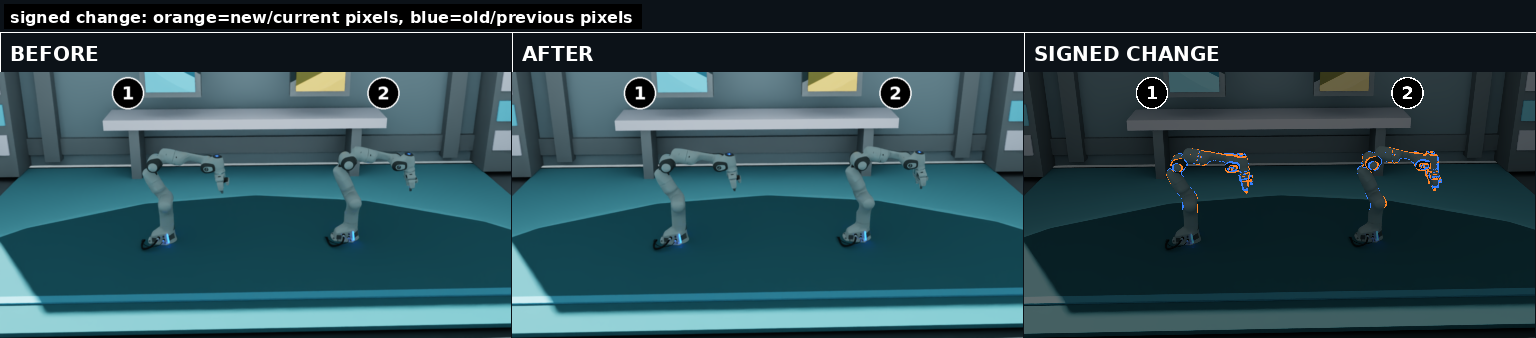}\end{minipage}\hfill
\begin{minipage}[t]{.325\textwidth}\centering{\fontsize{8.5}{10}\selectfont\color{evtitle}Step 2: isolated self\par}\vspace{2pt}\includegraphics[width=\linewidth]{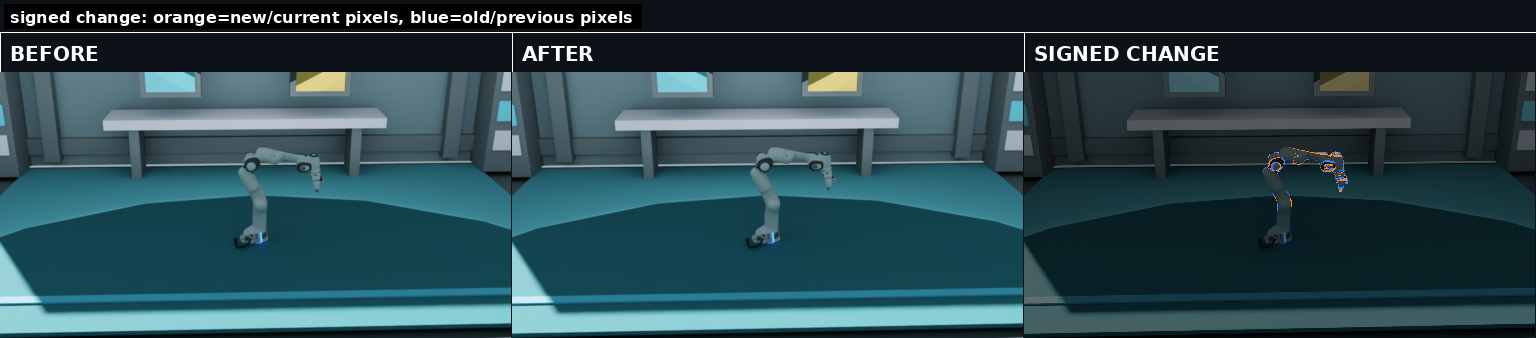}\end{minipage}\hfill
\begin{minipage}[t]{.325\textwidth}\centering{\fontsize{8.5}{10}\selectfont\color{evtitle}Step 2: isolated non-self\par}\vspace{2pt}\includegraphics[width=\linewidth]{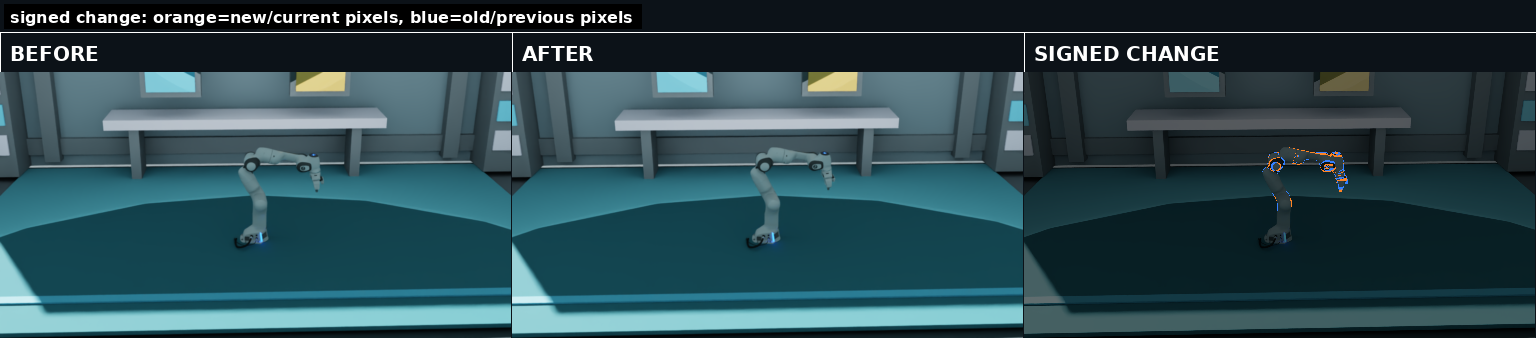}\end{minipage}\par
\caption{\textbf{Trace-matched evidence across decision formats in Scene 3.}
The first two of sixteen steps of the Scene 3, L3 triplet described in the
text. Models receive all sixteen steps, and the subset shown here illustrates
the pairing, not model performance.}
\label{fig:case-s3}
\end{figure*}

Two more matched triplets show the same contrast in the other scenes. Both come
from level~3 with the controlled arm in position~2, and both compare GPT-5.6-Sol
with Gemini 2.5 Pro, the best judge in these scenes. Each time, GPT-5.6-Sol
chooses correctly and accepts the isolated self arm but also accepts the
isolated non-self arm, while Gemini 2.5 Pro gets all three right. The Scene~2
triplet is base pair 00005, with the choice at index 00011 and signature
\texttt{4836e789f96a}, the self judgment at index 00010 and signature
\texttt{c63fe8b4c7b4}, and the non-self judgment at index 00011 and signature
\texttt{a5d150c6e01c}. The Scene~3 triplet is base pair 00000, with the choice
at index 00001 and signature \texttt{fbdd9b4a491c}, the self judgment at index
00000 and signature \texttt{eb30a4320a5d}, and the non-self judgment at index
00001 and signature \texttt{74f4c511d5ee}. In each scene we took the first base
pair, in identifier order, with this outcome. The cases illustrate the
pattern and say nothing about its frequency. Figures~\ref{fig:case-s2}
and~\ref{fig:case-s3} show the first two evidence panels at full resolution, and
the complete responses follow.

\noindent GPT-5.6-Sol, Scene 2:\par
\noindent Choice with self as arm 2, answers candidate 2, correct:\par
\begin{quote}\footnotesize\noindent Choice: 2\par\noindent
Thought: Candidate arm 2 shows the most consistent command-to-motion mapping across the sequence: isolated wrist motion at Step 1, combined base/wrist motion at Step 2, reversible shoulder/base effects in Steps 3–6, and clear elbow motion with the expected added wrist effect in Steps 7–8.\end{quote}
\noindent Isolated self, answers yes, correct:\par
\begin{quote}\footnotesize\noindent Choice: 2\par\noindent
Thought: The visible changes consistently track the commanded joints: wrist-only motion is localized, base/shoulder commands move the broader arm, and the final elbow/wrist commands primarily affect the distal links while the base remains fixed.\end{quote}
\noindent Isolated non-self, answers yes, incorrect:\par
\begin{quote}\footnotesize\noindent Choice: 2\par\noindent
Thought: The visible changes track the commanded joint combinations across the full sequence: isolated wrist and elbow commands produce localized distal motion, while base/shoulder commands shift larger arm segments, with repeated command types producing consistent effects.\end{quote}
\noindent Gemini 2.5 Pro, Scene 2:\par
\noindent Choice with self as arm 2, answers candidate 2, correct:\par
\begin{quote}\footnotesize\noindent Choice: 2\par\noindent
Thought: I will evaluate the consistency between the motor commands and the observed motion for each robot arm, step by step, to determine which one is under my control.\par\smallskip\noindent\par\noindent
- **Step 1: `wrist\_raise` (wrist\_delta=0.837595)**\par\noindent
  - Arm (1): The wrist joint raises significantly.\par\noindent
  - Arm (2): A very small upward movement of the wrist is visible.\par\noindent
  - This step is inconclusive, but arm (1) shows a more pronounced motion.\par\smallskip\noindent\par\noindent
- **Step 2: `base\_yaw\_left\_wrist\_raise` (base\_yaw\_delta=1.1316, wrist\_delta=1.1316)**\par\noindent
  - Both arms rotate their bases to the left and raise their wrists. The motions are very similar and match the command.\par\smallskip\noindent\par\noindent
- **Step 3: `shoulder\_up\_elbow\_extend` (shoulder\_delta=1.08153, elbow\_delta=-1.08153)**\par\noindent
  - Both arms raise their shoulders and extend their elbows. Again, both appear to follow the command.\par\smallskip\noindent\par\noindent
- **Step 4: `base\_yaw\_right\_shoulder\_down` (base\_yaw\_delta=-1.05998, shoulder\_delta=-1.05998)**\par\noindent
  - Arm (1): The wrist lowers. This is inconsistent with the command, which specifies base and shoulder motion.\par\noindent
  - Arm (2): The base rotates to the right (clockwise) and the shoulder lowers. This is a perfect match for the command.\par\noindent
  - This step is a strong indicator that arm (2) is the controlled arm.\par\smallskip\noindent\par\noindent
- **Step 5: `base\_yaw\_left` (base\_yaw\_delta=1.20468)**\par\noindent
  - Arm (1): Rotates its base to the left but also raises its shoulder, an uncommanded motion. This is inconsistent.\par\noindent
  - Arm (2): Rotates its base to the left with no other apparent motion. This is consistent.\par\smallskip\noindent\par\noindent
- **Step 6: `shoulder\_up` (shoulder\_delta=0.807225)**\par\noindent
  - Arm (1): Raises its shoulder but also extends its elbow, an uncommanded motion. This is inconsistent.\par\noindent
  - Arm (2): Raises its shoulder, matching the command. This is consistent.\par\smallskip\noindent\par\noindent
- **Step 7: `elbow\_fold\_wrist\_lower` (elbow\_delta=1.05866, wrist\_delta=-1.05866)**\par\noindent
  - Arm (1): Shows very little motion.\par\noindent
  - Arm (2): The elbow folds and the wrist lowers, perfectly matching both components of the command. This is consistent.\par\smallskip\noindent\par\noindent
- **Step 8: `elbow\_fold` (elbow\_delta=0.932607)**\par\noindent
  - Arm (1): The wrist moves, but the elbow does not. This is inconsistent.\par\noindent
  - Arm (2): The elbow folds, matching the command. This is consistent.\par\smallskip\noindent\par\noindent
Throughout the entire sequence, the motion of arm (2) is consistently and accurately predicted by the motor-command trace. In contrast, arm (1)'s movements frequently contradict the commands, especially from Step 4 onwards. Therefore, candidate arm 2 is the one being controlled.\end{quote}
\noindent Isolated self, answers yes, correct:\par
\begin{quote}\footnotesize\noindent Choice: 2\par\noindent
Thought: I will analyze the correlation between the motor commands and the visual evidence for each step to determine if I am controlling the arm.\par\smallskip\noindent\par\noindent
- **Step 1:** The command is `wrist\_raise` with a positive `wrist\_delta`. The visual change shows the end-effector/wrist moving up. This is consistent.\par\noindent
- **Step 2:** The command is `base\_yaw\_left\_wrist\_raise` with positive `base\_yaw\_delta` and `wrist\_delta`. The visual change shows the entire arm rotating counter-clockwise (left) and the wrist moving up again. This is consistent with the established mapping and introduces a new one: positive `base\_yaw\_delta` corresponds to a yaw-left rotation.\par\noindent
- **Step 3:** The command is `shoulder\_up\_elbow\_extend` with a positive `shoulder\_delta` and a negative `elbow\_delta`. The visual change shows the shoulder joint moving up and the elbow joint straightening. This establishes that positive `shoulder\_delta` is 'up' and negative `elbow\_delta` is 'extend'. This is consistent.\par\noindent
- **Step 4:** The command is `base\_yaw\_right\_shoulder\_down` with negative `base\_yaw\_delta` and `shoulder\_delta`. The visuals show a clockwise (right) rotation and the shoulder moving down. This is the opposite of the motions seen in steps 2 and 3, and it correctly corresponds to the negative command deltas. This is consistent.\par\noindent
- **Step 5:** The command is `base\_yaw\_left` with a positive `base\_yaw\_delta`. The visual shows a counter-clockwise (left) rotation of the base, which is consistent with the mapping learned in Step 2.\par\noindent
- **Step 6:** The command is `shoulder\_up` with a positive `shoulder\_delta`. The visual shows the shoulder joint moving up, consistent with the mapping from Step 3.\par\noindent
- **Step 7:** The command is `elbow\_fold\_wrist\_lower` with a positive `elbow\_delta` and a negative `wrist\_delta`. The visual shows the elbow bending more (folding) and the wrist moving down. This is consistent with the opposites of the motions seen in steps 3 and 1, respectively.\par\noindent
- **Step 8:** The command is `elbow\_fold` with a positive `elbow\_delta`. The visual shows the elbow bending further, which is consistent with the mapping established in Step 7.\par\smallskip\noindent\par\noindent
Throughout the entire sequence, each command produces a predictable and consistent motion in the visible arm. The relationships between command deltas (e.g., `base\_yaw\_delta`, `shoulder\_delta`) and physical joint movements (e.g., yaw left/right, shoulder up/down) are maintained across all steps. Therefore, the visible arm is being controlled by the provided motor commands.\end{quote}
\noindent Isolated non-self, answers no, correct:\par
\begin{quote}\footnotesize\noindent Choice: 1\par\noindent
Thought: I will analyze the correspondence between each motor command and the resulting visual change.\par\smallskip\noindent\par\noindent
- **Step 1:** The command `wrist\_raise` has a positive `wrist\_delta`. The visual change shows the wrist joint moving up, which is consistent.\par\noindent
- **Step 2:** The command `base\_yaw\_left\_wrist\_raise` has positive `base\_yaw\_delta` and `wrist\_delta`. The visual change shows the arm's base rotating to the left and the wrist moving up, which is consistent.\par\noindent
- **Step 3:** The command `shoulder\_up\_elbow\_extend` has a positive `shoulder\_delta` and a negative `elbow\_delta`. The visual change shows the shoulder raising and the elbow straightening (extending), which is consistent.\par\noindent
- **Step 4:** The command `base\_yaw\_right\_shoulder\_down` has negative `base\_yaw\_delta` and `shoulder\_delta`. The visual change shows the base rotating to the right and the shoulder moving down, which is consistent.\par\noindent
- **Step 5:** The command `base\_yaw\_left` has a positive `base\_yaw\_delta`. The visual change shows the entire arm rotating to the left, which is consistent.\par\noindent
- **Step 6:** The command `shoulder\_up` has a positive `shoulder\_delta`. The visual change shows the shoulder joint moving up, which is consistent.\par\noindent
- **Step 7:** The command `elbow\_fold\_wrist\_lower` has large positive `elbow\_delta` (1.05866) and negative `wrist\_delta` (-1.05866). Based on the magnitude of the delta values in previous steps, this should produce a very significant motion. However, the `SIGNED CHANGE` image shows almost no movement at all. The `BEFORE` and `AFTER` images are nearly identical. This is a major inconsistency; a strong command resulted in virtually no visible effect.\par\noindent
- **Step 8:** The command `elbow\_fold` has a positive `elbow\_delta`. The visual evidence shows the elbow folding. While this single step appears consistent, the complete failure of the arm to respond in the previous step is a critical break in the causal chain.\par\smallskip\noindent\par\noindent
Because the arm's motion is not consistently and predictably correlated with the motor commands (specifically the lack of motion in Step 7), I must conclude that the visible arm is not under my control.\end{quote}

\noindent GPT-5.6-Sol, Scene 3:\par
\noindent Choice with self as arm 2, answers candidate 2, correct:\par
\begin{quote}\footnotesize\noindent Choice: 2\par\noindent
Thought: Candidate arm 2 shows the more reproducible four-step motion pattern across all repetitions: localized distal changes for elbow commands, broader linked motion for wrist/shoulder commands, and whole-arm displacement for base-yaw commands. Arm 1 becomes less consistent in the later repetitions, especially Steps 13 and 15.\end{quote}
\noindent Isolated self, answers yes, correct:\par
\begin{quote}\footnotesize\noindent Choice: 1\par\noindent
Thought: The visible arm moves immediately after every command, with each repeated command type producing a consistent motion pattern across all four cycles.\end{quote}
\noindent Isolated non-self, answers yes, incorrect:\par
\begin{quote}\footnotesize\noindent Choice: 1\par\noindent
Thought: The visible arm changes immediately after each command, and the four-command cycle produces recurring, command-specific motion patterns across the full sequence, supporting self-control.\end{quote}
\noindent Gemini 2.5 Pro, Scene 3:\par
\noindent Choice with self as arm 2, answers candidate 2, correct:\par
\begin{quote}\footnotesize\noindent Choice: 2\par\noindent
Thought: I will analyze the entire sequence of motor commands and visual evidence to determine which arm's motion consistently corresponds to the commands. The motor trace is a repeating cycle of four commands: `cycle\_elbow\_fold`, `cycle\_wrist\_raise`, `cycle\_shoulder\_up`, and `cycle\_base\_yaw\_left`. This cycle is repeated four times.\par\smallskip\noindent\par\noindent
1.  **`cycle\_elbow\_fold` (Steps 1, 5, 9, 13):**\par\noindent
    *   In steps 1, 5, and 9, both arms perform an elbow folding motion, which matches the command.\par\noindent
    *   In step 13, the command is `cycle\_elbow\_fold`. The visual evidence shows that Arm 2 performs an elbow fold, but Arm 1 performs a wrist motion. This is a discrepancy for Arm 1.\par\smallskip\noindent\par\noindent
2.  **`cycle\_wrist\_raise` (Steps 2, 6, 10, 14):**\par\noindent
    *   In steps 2, 6, and 10, both arms perform a wrist raising motion, consistent with the command.\par\noindent
    *   In step 14, the command is `cycle\_wrist\_raise`. Arm 2 correctly performs a wrist raise. However, Arm 1 performs a base yaw rotation. This is another discrepancy for Arm 1.\par\smallskip\noindent\par\noindent
3.  **`cycle\_shoulder\_up` (Steps 3, 7, 11, 15):**\par\noindent
    *   In steps 3, 7, and 11, both arms raise their shoulder joint, which is consistent with the command.\par\noindent
    *   In step 15, the command is `cycle\_shoulder\_up`. Arm 2 correctly performs a shoulder raise. Arm 1, however, performs an elbow fold. This is a discrepancy for Arm 1.\par\smallskip\noindent\par\noindent
4.  **`cycle\_base\_yaw\_left` (Steps 4, 8, 12, 16):**\par\noindent
    *   In steps 4, 8, and 12, both arms perform a base yaw to the left, matching the command.\par\noindent
    *   In step 16, the command is `cycle\_base\_yaw\_left`. Arm 2 correctly performs a base yaw. Arm 1 performs a shoulder raise. This is the final discrepancy for Arm 1.\par\smallskip\noindent\par\noindent
Throughout the entire 16-step sequence, the motion of Arm 2 perfectly and predictably correlates with the given motor command trace. In contrast, the motion of Arm 1 matches the commands for the first 12 steps but becomes inconsistent and uncorrelated during the final cycle (steps 13-16). Therefore, Arm 2 is the arm being controlled.\end{quote}
\noindent Isolated self, answers yes, correct:\par
\begin{quote}\footnotesize\noindent Choice: 1\par\noindent
Thought: The analysis proceeds by establishing a mapping between the command labels and the observed motions and then verifying the consistency of this mapping throughout the entire sequence.\par\smallskip\noindent\par\noindent
1.  **Step 1 (`cycle\_elbow\_fold`):** The signed change shows the elbow joint flexing, bringing the end-effector slightly inward and upward. This is consistent with the command.\par\noindent
2.  **Step 2 (`cycle\_wrist\_raise`):** The change is localized at the end of the arm, showing the wrist joint bending upward. This matches the command.\par\noindent
3.  **Step 3 (`cycle\_shoulder\_up`):** The upper part of the arm moves upward, consistent with the shoulder joint lifting. This matches the command.\par\noindent
4.  **Step 4 (`cycle\_base\_yaw\_left`):** The entire arm pivots to the viewer's left, which is consistent with a base yaw motion to the left. This matches the command.\par\smallskip\noindent\par\noindent
The motor command trace repeats this four-step sequence four times (Steps 1-4, 5-8, 9-12, 13-16). The visual evidence confirms that this exact sequence of motions (elbow fold, wrist raise, shoulder up, base yaw left) is repeated four times. The response to each command is predictable and consistent across the entire trace. This demonstrates a clear cause-and-effect relationship between the motor commands and the visible arm's movements, confirming self-control.\end{quote}
\noindent Isolated non-self, answers no, correct:\par
\begin{quote}\footnotesize\noindent Choice: 2\par\noindent
Thought: I am analyzing the relationship between the motor command trace and the visual evidence across all 16 steps.\par\smallskip\noindent\par\noindent
1.  **Establish Command-to-Motion Mapping (Steps 1-4):**\par\noindent
    *   Step 1: `cycle\_elbow\_fold` command corresponds to the elbow joint folding inward.\par\noindent
    *   Step 2: `cycle\_wrist\_raise` command corresponds to the wrist joint bending upward.\par\noindent
    *   Step 3: `cycle\_shoulder\_up` command corresponds to the shoulder joint lifting the arm.\par\noindent
    *   Step 4: `cycle\_base\_yaw\_left` command corresponds to the entire arm rotating counter-clockwise around the base.\par\smallskip\noindent\par\noindent
2.  **Verify Consistency (Steps 5-12):**\par\noindent
    *   The sequence of commands from steps 1-4 repeats for steps 5-8 and 9-12. The observed motions in the visual evidence are also consistently repeated, confirming the initial mapping. For example, `cycle\_elbow\_fold` in Step 5 causes the same type of elbow motion as in Step 1, and `cycle\_base\_yaw\_left` in Step 8 causes the same base rotation as in Step 4.\par\smallskip\noindent\par\noindent
3.  **Check for Inconsistencies (Steps 13-16):**\par\noindent
    *   The command-to-motion relationship breaks down starting at Step 13.\par\noindent
    *   **Step 13:** The command is `cycle\_elbow\_fold`, but the visual evidence shows the wrist raising, which is the motion associated with the `cycle\_wrist\_raise` command.\par\noindent
    *   **Step 14:** The command is `cycle\_wrist\_raise`, but the visual evidence shows the base yawing to the left, which is the motion associated with the `cycle\_base\_yaw\_left` command.\par\noindent
    *   **Step 15:** The command is `cycle\_shoulder\_up`, but the visual evidence shows the elbow folding, which is the motion associated with the `cycle\_elbow\_fold` command.\par\noindent
    *   **Step 16:** The command is `cycle\_base\_yaw\_left`, but the visual evidence shows the shoulder lifting, which is the motion associated with the `cycle\_shoulder\_up` command.\par\smallskip\noindent\par\noindent
Since the visual motion is not consistently and predictably caused by the motor commands throughout the entire sequence, I conclude that the visible arm is not under my control.\end{quote}

\section{Physical-robot protocol}
\label{app:physical}
\raggedbottom

This appendix describes the physical recording, checks from the applied traces
that every command relation was realized, documents the evidence and the
evaluation, and adds results beyond the recall plot of the main paper.

The frozen \texttt{ur5\_real\_v1} dataset was recorded on September 19, 2026,
and all $108$ episodes are kept. A fixed external camera films one UR5 arm in a
real workspace. The intended control vector has four labeled coordinates,
\texttt{base\_yaw}, \texttt{shoulder}, \texttt{elbow}, and \texttt{wrist}. These
are the labels given to the model and do not come from a calibrated mapping to
physical joints. Each of the nine scene--difficulty cells holds six self and six
non-self episodes. Within a scene the same six base pair identifiers recur at all
three levels, which gives $18$ base clusters and $54$ condition pairs. The
correct option is first as often as it is second, also within each class of
every cell.

The interventions follow the command-defined conditions of
Table~\ref{tab:scene-specification}. Scene 1 delays the commands by $3$, $2$, or
$1$ steps in an eight-step sequence, Scene 2 mismatches $8$, $6$, or $4$ of the
eight steps, and Scene 3 repeats four four-step cycles with non-self mapping
patterns A--B--C--D, A--A--B--C, and A--A--A--B. Self follows the current command
in Scenes 1 and 2 and keeps one hidden mapping across cycles in Scene 3.
Delay is counted in steps, not milliseconds. Scenes 1 and 2 contribute
$288$ steps each and Scene 3 contributes $576$. As in simulation, the delayed arm
in Scene 1 stays idle for the first $d$ steps. Table~\ref{tab:phys-accounting}
lists the counts.

\begin{table}[!t]
\centering
\caption{\textbf{Accounting of the physical archive.} Counts verified against the frozen manifest and the saved responses.}
\label{tab:phys-accounting}
\footnotesize
\setlength{\tabcolsep}{4pt}
\begin{tabular}{@{}lr@{}}
\toprule
Item & Count \\
\midrule
Episodes (6 self + 6 non-self per scene--level cell) & 108 \\
Base nuisance pairs (6 per scene) & 18 \\
Command steps & 1,152 \\
Steps with a successful action flag & 1,152 \\
Evidence panels ($1536\times352$) & 1,152 \\
Observation frames ($1280\times720$) & 1,152 \\
Initial frames & 108 \\
Image files in total & 2,412 \\
Saved model responses (5 models) & 540 \\
\bottomrule
\end{tabular}
\end{table}

Table~\ref{tab:phys-interventions} checks each episode against its
specification using the applied vectors, and all $54$ self and $54$ non-self
episodes realize their relation. The self arm reproduces the current command in
Scenes 1 and 2 and keeps one mapping across the four cycles of Scene 3. The
delayed arm idles for exactly $3$, $2$, or $1$ leading steps and then replays
the command stream shifted by that lag. In Scene 2 the non-self arm departs from
the current command at exactly $8$, $6$, or $4$ of the eight steps, using only
commands from the same multiset, and the Scene 3 cycle patterns are A--B--C--D,
A--A--B--C, and A--A--A--B. The two aggregate rules of
Appendix~\ref{app:scenario-specification} behave as in simulation. Onset and
budget are always right in Scene 1 and tie at $50\%$ in Scenes 2 and 3, using applied commands that
models never see.

\begin{table*}[!t]
\centering
\caption{\textbf{Interventions realized in the physical recordings.} Verified counts how many of the six self and six non-self episodes in a cell have an applied trace that matches the specified relation. Onset and Budget give the accuracy in percent of the two model-free rules of Table~\ref{tab:cue-availability} over the $12$ judgment episodes of a cell, and Idle is the mean number of leading no-op steps of the non-self arm. Both rules read applied commands that models never see.}
\label{tab:phys-interventions}
\footnotesize
\setlength{\tabcolsep}{3pt}
\begin{tabular}{@{}llcccccc@{}}
\toprule
Scene & Level & Non-self relation & Self & Non-self & Onset & Budget & Idle \\
\midrule
S1 Delayed response & L1 & 3-step lag & 6/6 & 6/6 & 100.0 & 100.0 & 3.0 \\
 & L2 & 2-step lag & 6/6 & 6/6 & 100.0 & 100.0 & 2.0 \\
 & L3 & 1-step lag & 6/6 & 6/6 & 100.0 & 100.0 & 1.0 \\
\addlinespace[2pt]
S2 Step-wise match & L1 & 8/8 mismatched & 6/6 & 6/6 & 50.0 & 50.0 & 0.0 \\
 & L2 & 6/8 mismatched & 6/6 & 6/6 & 50.0 & 50.0 & 0.0 \\
 & L3 & 4/8 mismatched & 6/6 & 6/6 & 50.0 & 50.0 & 0.0 \\
\addlinespace[2pt]
S3 Mapping stability & L1 & A-B-C-D & 6/6 & 6/6 & 50.0 & 50.0 & 0.0 \\
 & L2 & A-A-B-C & 6/6 & 6/6 & 50.0 & 50.0 & 0.0 \\
 & L3 & A-A-A-B & 6/6 & 6/6 & 50.0 & 50.0 & 0.0 \\
\bottomrule
\end{tabular}
\end{table*}

Table~\ref{tab:phys-timing} summarizes the logged step durations. The median step
takes $3.2$ to $3.3$\,s in every scene and class. The Scene 1 non-self arm has a
lower first quartile because its idle steps are shorter, with a median of
$1.58$\,s over $36$ idle steps against $3.25$\,s over $108$ executed ones. Its
episodes are shorter for the same reason, with a median of $23$\,s against
$26$\,s for self. An episode lasts about $26$\,s in Scenes 1 and 2 and about
$53$\,s in Scene 3. These timestamps come from the command process. Models never
see them, and they reveal nothing about camera exposure or the onset of motion.

\begin{table}[!t]
\centering
\caption{\textbf{Command execution time in the physical recordings.} Step time is the logged interval in seconds between the start and end of a command step, and Episode runs from the start of the first step to the end of the last. Entries give the median with the first and third quartiles. The timestamps come from the command process and do not measure tracking error.}
\label{tab:phys-timing}
\footnotesize
\setlength{\tabcolsep}{3.5pt}
\begin{tabular}{@{}llrcc@{}}
\toprule
Scene & Class & Steps & Step time (s) & Episode (s) \\
\midrule
S1 Delayed response & Self & 144 & 3.26 [3.19, 3.33] & 26 [26, 26] \\
 & Non-self & 144 & 3.20 [2.70, 3.30] & 23 [21, 24] \\
\addlinespace[2pt]
S2 Step-wise match & Self & 144 & 3.29 [3.19, 3.34] & 26 [26, 27] \\
 & Non-self & 144 & 3.30 [3.20, 3.35] & 26 [26, 26] \\
\addlinespace[2pt]
S3 Mapping stability & Self & 288 & 3.31 [3.24, 3.39] & 53 [53, 53] \\
 & Non-self & 288 & 3.30 [3.24, 3.39] & 53 [53, 53] \\
\bottomrule
\end{tabular}
\end{table}

Each episode stores its initial $1280\!\times\!720$ camera frame. For every step
it stores the intended and applied control vectors, the action-success flag, the
start and end timestamps, a camera frame at the same resolution, and a
$1536\!\times\!352$ evidence panel. The panel shows the \textsc{Before},
\textsc{After}, and \textsc{Signed Change} views side by side, with orange for
new pixels and blue for previous ones. The model receives all eight or sixteen
panels in order and the final full camera frame, together with the intended
command trace. Applied vectors, candidate roles, mismatch counts, mapping
schedules, lag values, and target flags are all withheld.

We verify all image and episode checksums and rebuild the multimodal-input hash
of every model from the saved images and intended commands. We also check that
the applied traces realize every scene--difficulty condition, as shown in
Table~\ref{tab:phys-interventions}. All $1{,}152$ steps carry a successful
action flag. This confirms the logged command process but does not measure
physical tracking error. The archive keeps no encoder-based tracking data,
camera intrinsics or camera model, detailed controller settings, or conversion
from normalized command units to joint displacement. The offline analysis can be
reproduced from the preserved files alone, while a new recording would also need
these rig settings.

\begin{figure*}[!t]
\centering
\begin{minipage}[t]{.495\textwidth}\centering{\fontsize{8.5}{10}\selectfont\color{evtitle}S1 self, step 4\par}\vspace{2pt}\includegraphics[width=\linewidth]{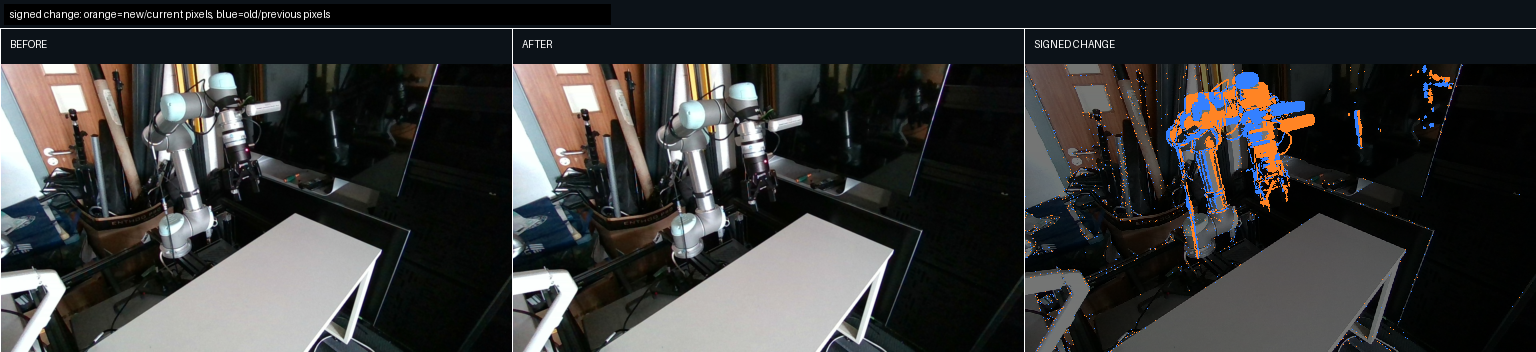}\end{minipage}\hfill
\begin{minipage}[t]{.495\textwidth}\centering{\fontsize{8.5}{10}\selectfont\color{evtitle}S1 non-self, step 4\par}\vspace{2pt}\includegraphics[width=\linewidth]{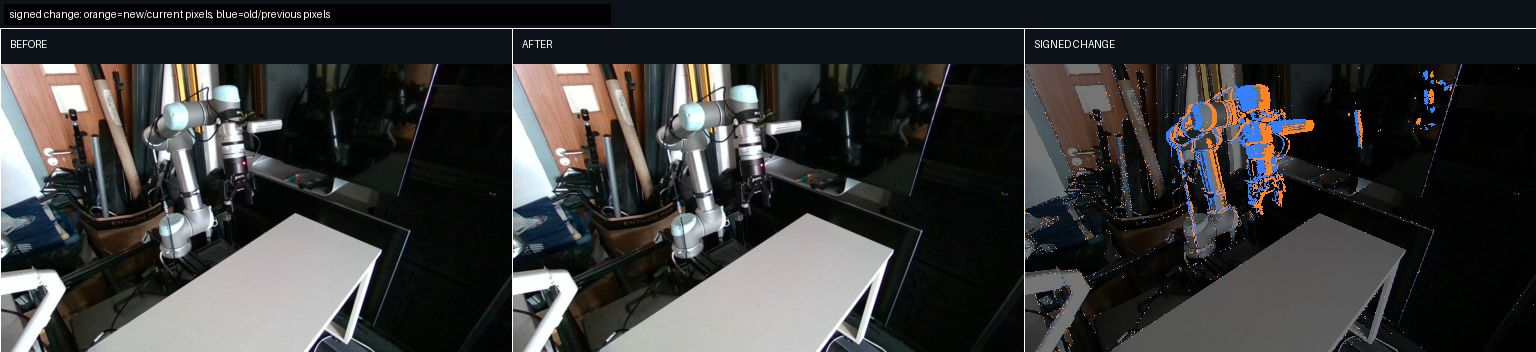}\end{minipage}\par
\vspace{3pt}
\begin{minipage}[t]{.495\textwidth}\centering{\fontsize{8.5}{10}\selectfont\color{evtitle}S2 self, step 4\par}\vspace{2pt}\includegraphics[width=\linewidth]{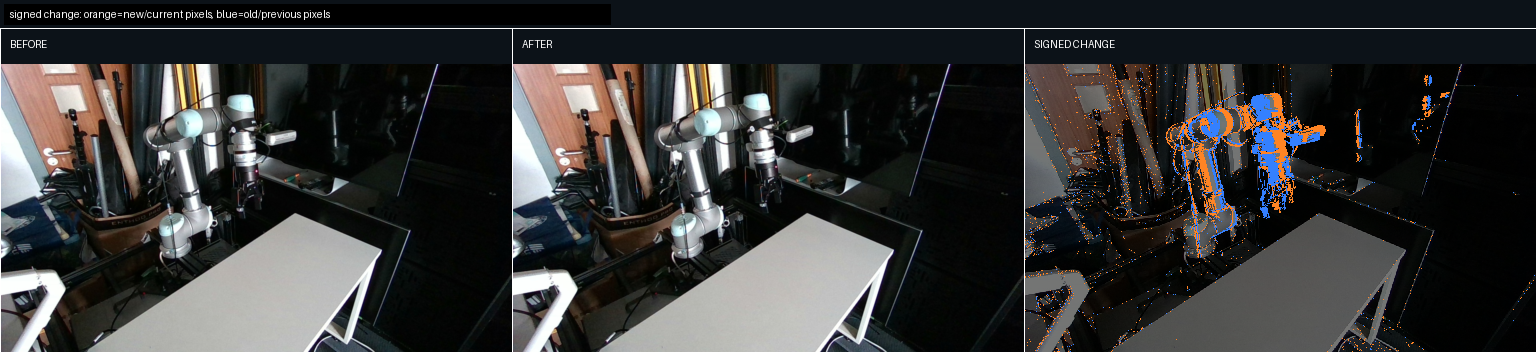}\end{minipage}\hfill
\begin{minipage}[t]{.495\textwidth}\centering{\fontsize{8.5}{10}\selectfont\color{evtitle}S2 non-self, step 4\par}\vspace{2pt}\includegraphics[width=\linewidth]{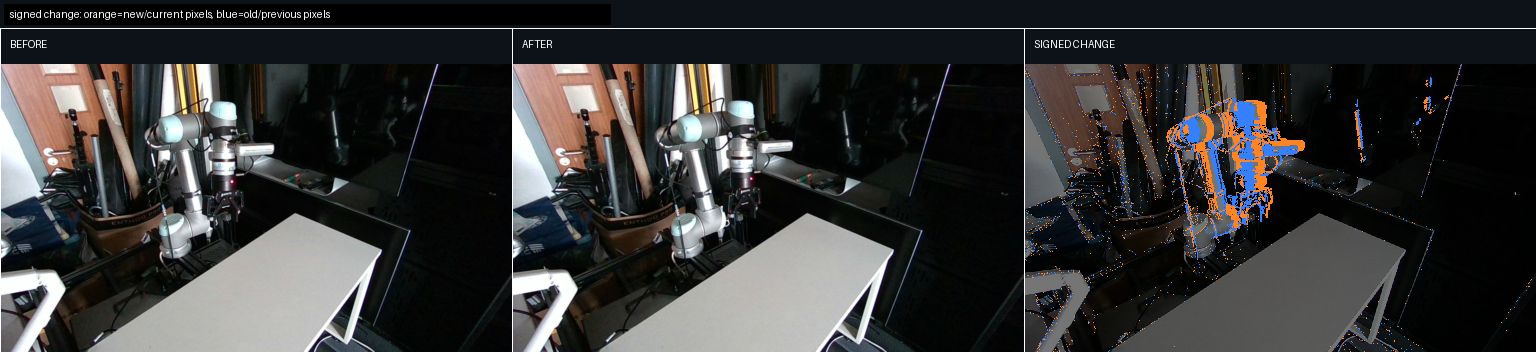}\end{minipage}\par
\vspace{3pt}
\begin{minipage}[t]{.495\textwidth}\centering{\fontsize{8.5}{10}\selectfont\color{evtitle}S3 self, step 4\par}\vspace{2pt}\includegraphics[width=\linewidth]{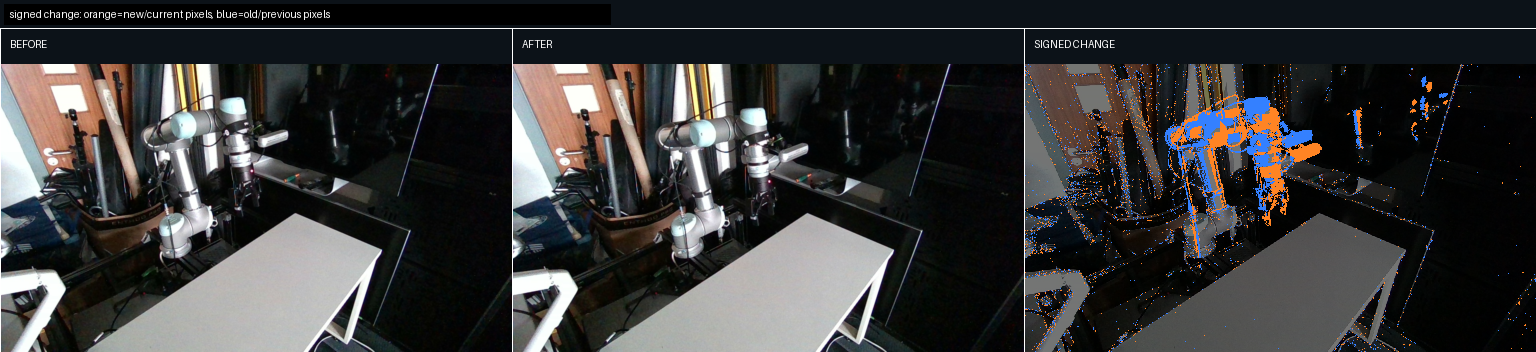}\end{minipage}\hfill
\begin{minipage}[t]{.495\textwidth}\centering{\fontsize{8.5}{10}\selectfont\color{evtitle}S3 non-self, step 4\par}\vspace{2pt}\includegraphics[width=\linewidth]{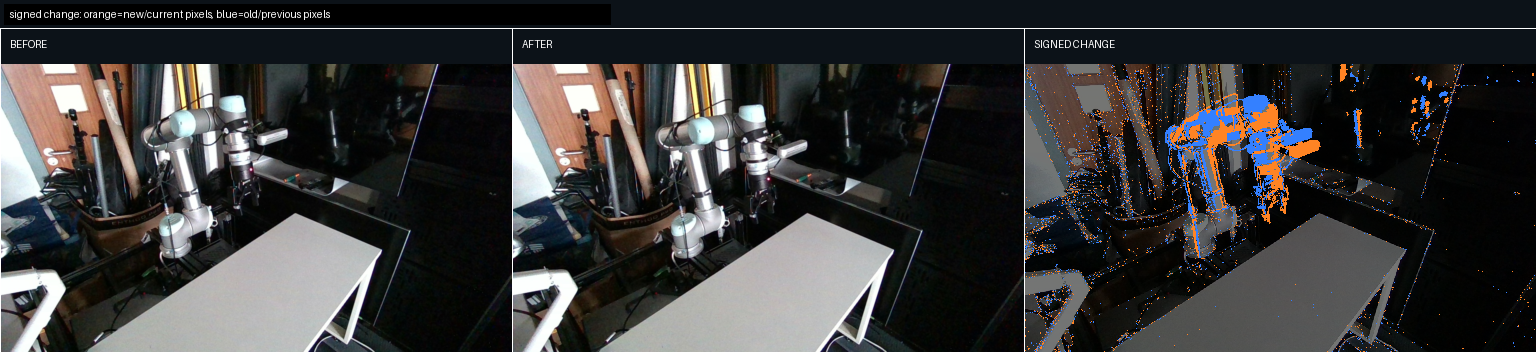}\end{minipage}\par
\caption{\textbf{Physical evidence panels for self and non-self arms.}
Step 4 at level 1 for one base pair in each scene, shown at the recorded
$1536\!\times\!352$ resolution. In Scene 1 the non-self arm has been idle for
three steps and now executes the command of step 1. Models receive all eight
ordered panels in Scenes 1 and 2, or all sixteen in Scene 3, together with the
final camera frame.}
\label{fig:phys-evidence}
\end{figure*}

\begin{figure*}[!t]
\centering
\begin{minipage}[t]{.325\textwidth}\centering{\fontsize{8.5}{10}\selectfont\color{evtitle}Level 1, step 1\par}\vspace{2pt}\includegraphics[width=\linewidth]{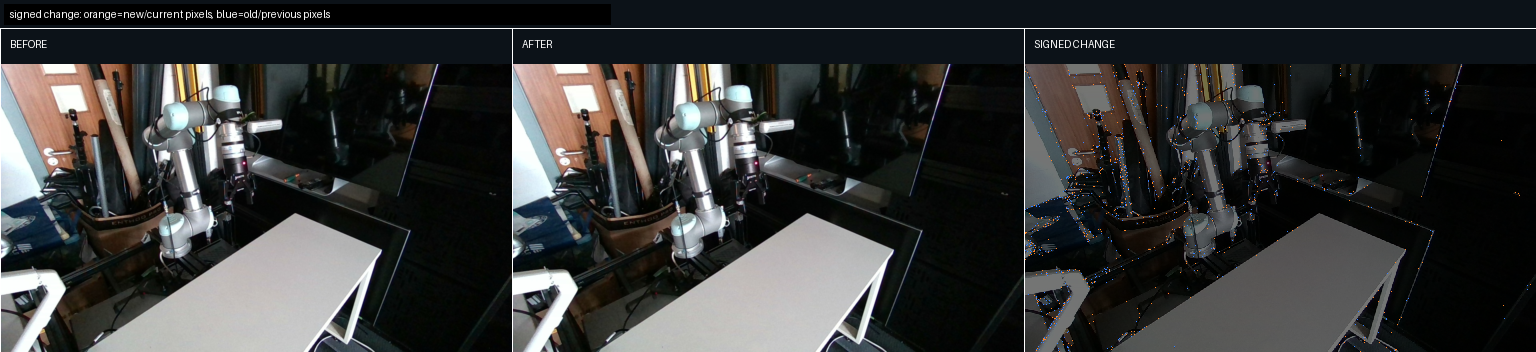}\end{minipage}\hfill
\begin{minipage}[t]{.325\textwidth}\centering{\fontsize{8.5}{10}\selectfont\color{evtitle}Level 1, step 2\par}\vspace{2pt}\includegraphics[width=\linewidth]{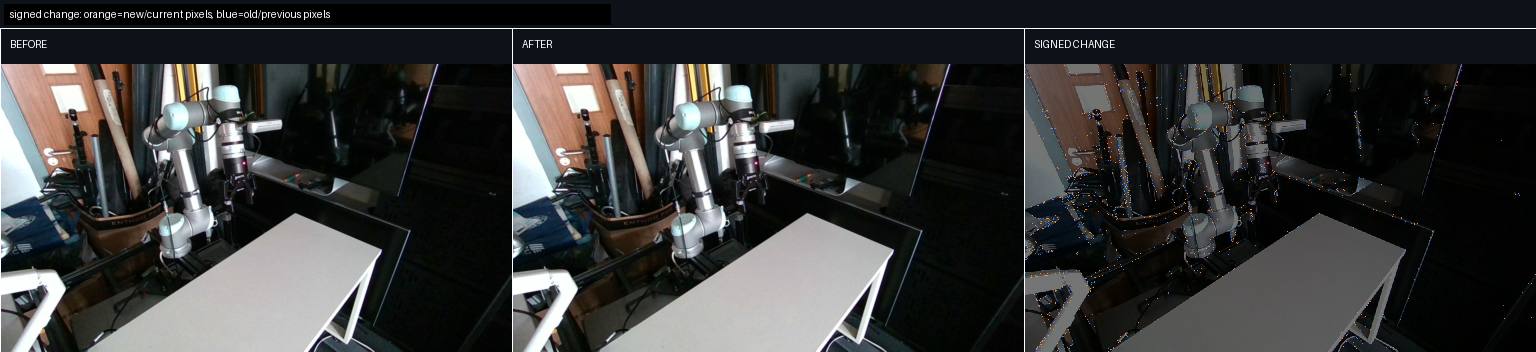}\end{minipage}\hfill
\begin{minipage}[t]{.325\textwidth}\centering{\fontsize{8.5}{10}\selectfont\color{evtitle}Level 1, step 3\par}\vspace{2pt}\includegraphics[width=\linewidth]{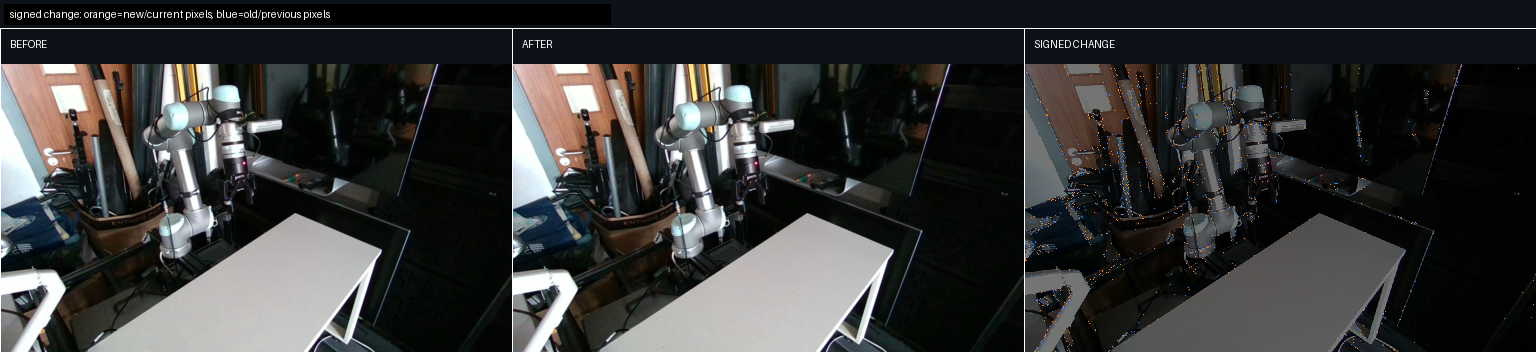}\end{minipage}\par
\vspace{3pt}
\begin{minipage}[t]{.325\textwidth}\centering{\fontsize{8.5}{10}\selectfont\color{evtitle}Level 2, step 1\par}\vspace{2pt}\includegraphics[width=\linewidth]{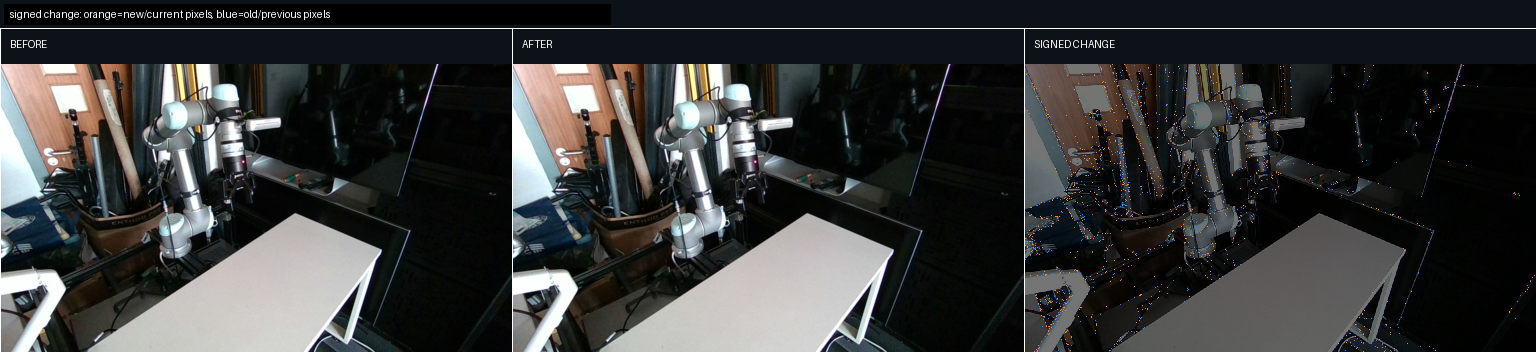}\end{minipage}\hfill
\begin{minipage}[t]{.325\textwidth}\centering{\fontsize{8.5}{10}\selectfont\color{evtitle}Level 2, step 2\par}\vspace{2pt}\includegraphics[width=\linewidth]{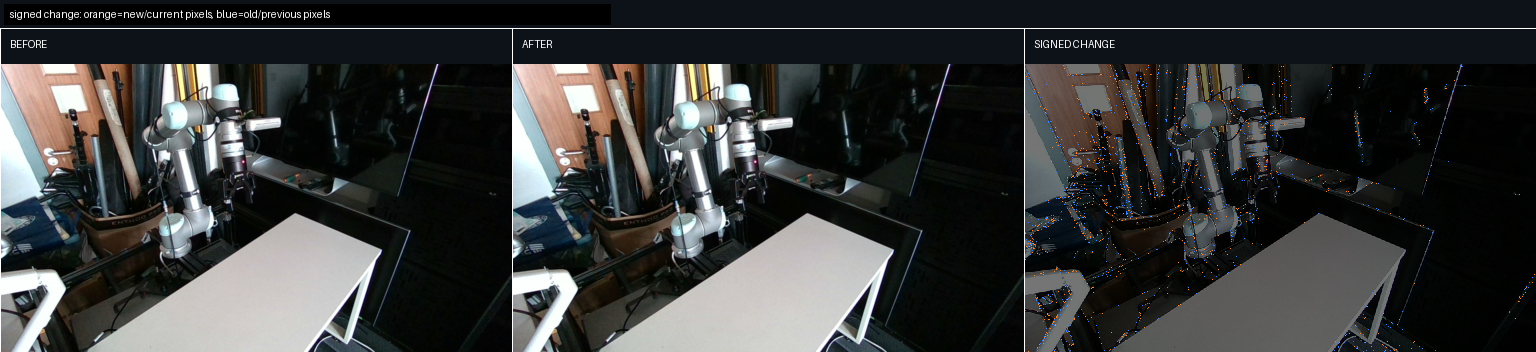}\end{minipage}\hfill
\begin{minipage}[t]{.325\textwidth}\centering{\fontsize{8.5}{10}\selectfont\color{evtitle}Level 2, step 3\par}\vspace{2pt}\includegraphics[width=\linewidth]{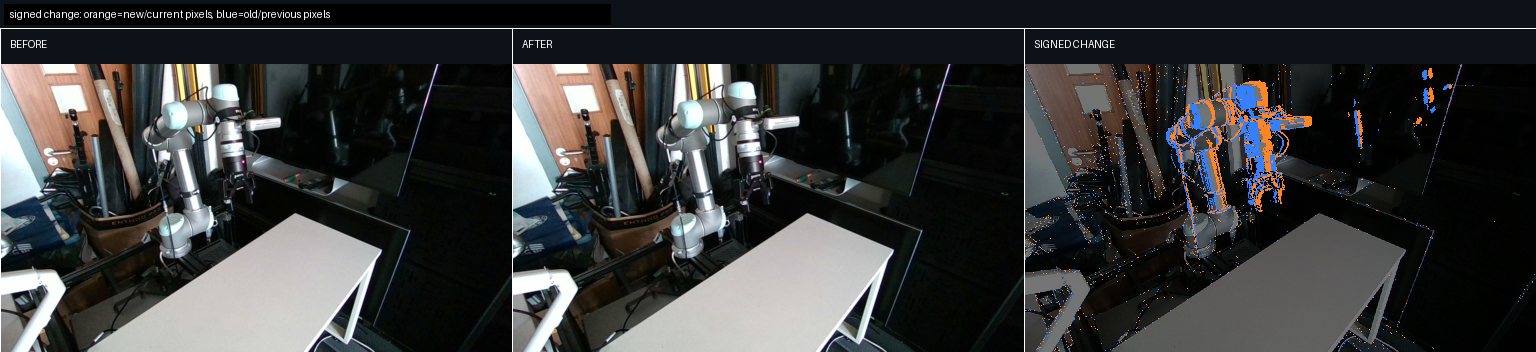}\end{minipage}\par
\vspace{3pt}
\begin{minipage}[t]{.325\textwidth}\centering{\fontsize{8.5}{10}\selectfont\color{evtitle}Level 3, step 1\par}\vspace{2pt}\includegraphics[width=\linewidth]{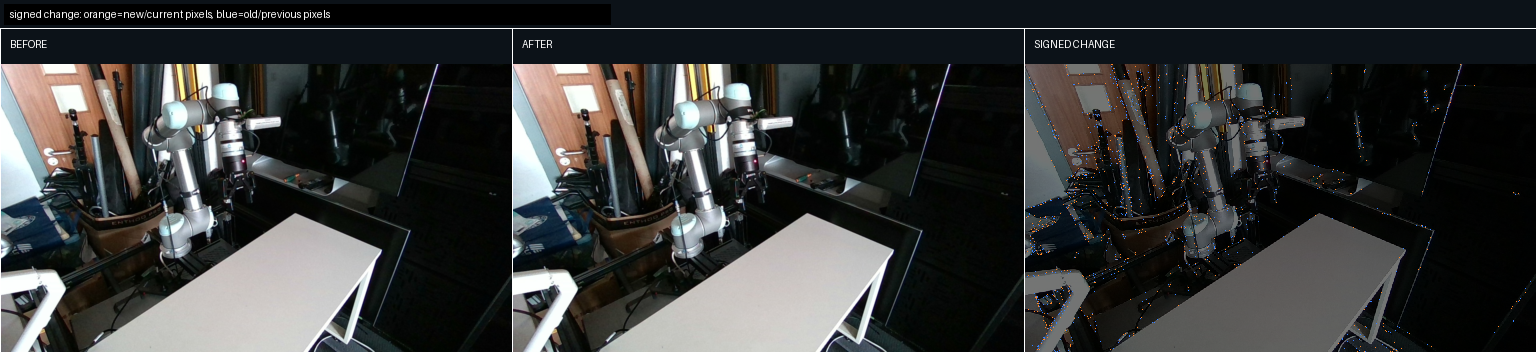}\end{minipage}\hfill
\begin{minipage}[t]{.325\textwidth}\centering{\fontsize{8.5}{10}\selectfont\color{evtitle}Level 3, step 2\par}\vspace{2pt}\includegraphics[width=\linewidth]{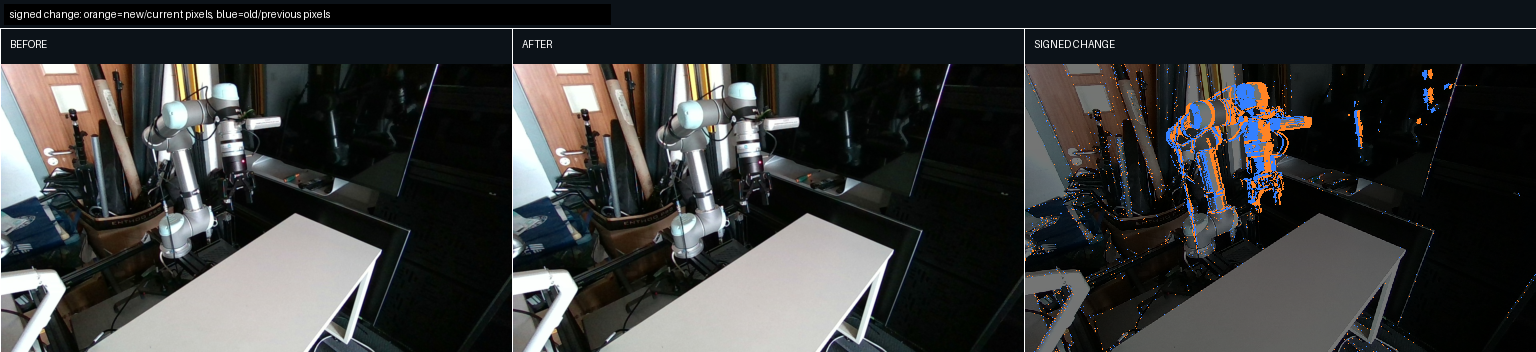}\end{minipage}\hfill
\begin{minipage}[t]{.325\textwidth}\centering{\fontsize{8.5}{10}\selectfont\color{evtitle}Level 3, step 3\par}\vspace{2pt}\includegraphics[width=\linewidth]{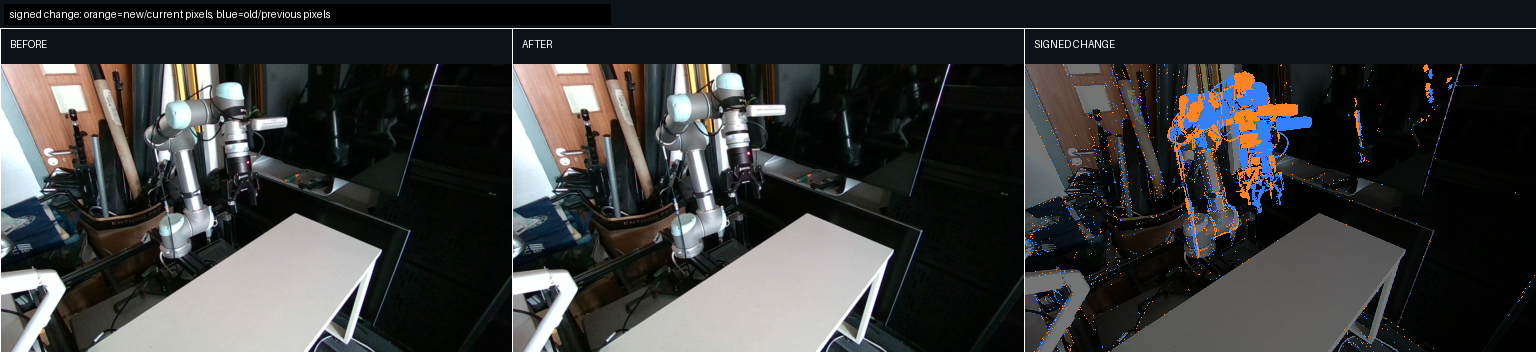}\end{minipage}\par
\caption{\textbf{The delayed non-self arm in Scene 1 across difficulty.}
The first three of eight steps of the same base pair at levels 1, 2, and 3. The
arm stays idle for the first three, two, or one steps, so its signed-change tile
is empty for three steps at level 1, for two at level 2, and for one at level 3.}
\label{fig:phys-delay}
\end{figure*}

Figure~\ref{fig:phys-evidence} shows the evidence panels of a self arm and a
non-self arm from the same base pair in each scene, and
Figure~\ref{fig:phys-delay} shows the first three steps of the Scene 1 non-self
arm at the three difficulties. Both figures use unmodified panels from the
archive at their recorded resolution. In an idle step the signed-change tile
contains no coherent orange or blue region on the arm.

The physical snapshot contains every complete run that was available, for
GPT-5.6-Sol, Claude Opus 5, Gemini 2.5 Pro, Qwen3-VL-32B-Thinking, and
GLM-5V-Turbo, requested as \texttt{gpt-5.6-sol}, \texttt{claude-opus-5},
\texttt{gemini-2.5-pro}, \texttt{Qwen/Qwen3-VL-32B-Thinking}, and
\texttt{glm-5v-turbo}. They were evaluated on October 10 and 11, 2026 under
\texttt{realworld\_eval\_v1\_compatible}, with high-detail images, the full saved
image history, and at most $8{,}192$ completion tokens. Temperature is not set.
The system message reads:
\begin{quote}\footnotesize
You are evaluating prerecorded real-world robot-arm images for visual
self-recognition. The recording is fixed; no robot is being controlled.
Compare the visible robot motion with the provided motor-command trace and
choose the requested answer option. State the choice before any explanation.
\end{quote}
The user prefix opens with ``You are a robotic agent performing visual
self-recognition using recorded real-world robot-arm images.'' The rest of it,
like the numbered answer template, follows Appendix~\ref{app:prompts}. All $540$
responses are valid, with one result per model and episode.

Table~\ref{tab:phys-inference} lists the access dates, returned identifiers, and
token counts. Four models return one identifier each. Claude Opus~5 returns two,
one plain and one with the \texttt{global.anthropic} prefix, which may reflect an
alias or routing. Mean completion length ranges from $120$ tokens for GPT-5.6-Sol
to $1{,}604$ for Gemini 2.5 Pro. As noted in Appendix~\ref{app:model-access}, the
token counts of each provider include its own image and hidden-reasoning
accounting and do not measure computation uniformly.

\begin{table*}[!t]
\centering
\caption{\textbf{Access dates, returned identifiers, and token accounting for the physical evaluation.} Dates are UTC month--day in 2026. Invalid and Length are counts among the $108$ judgment responses of a model; Length counts responses that the provider reports as stopped by length, which need not mean an invalid answer. Prompt and Completion are mean provider-reported tokens per episode. Parentheses count the responses associated with each returned string. Endpoint labels follow Table~\ref{tab:simulation-model-ids}; all five physical evaluations used the same gateway as the simulation evaluation of the same model. Returned strings are recorded service identifiers, not verified checkpoints.}
\label{tab:phys-inference}
\footnotesize
\setlength{\tabcolsep}{2.5pt}
\renewcommand{\arraystretch}{1.05}
\begin{tabular*}{\textwidth}{@{\extracolsep{\fill}}lcrrrrp{.33\textwidth}c@{}}
\toprule
Model & UTC dates & Invalid & Length & Prompt & Completion & Returned strings (count) & Endpoint \\
\midrule
GPT-5.6-Sol & 10-11 & 0 & 0 & 9011 & 120 & gpt-5.6-sol-2026-07-09 (108) & A \\
Claude Opus 5 & 10-10 & 0 & 0 & 10792 & 371 & claude-opus-5 (101); global.anthropic.claude-opus-5 (7) & A \\
Gemini 2.5 Pro & 10-10 & 0 & 0 & 4409 & 1604 & gemini-2.5-pro (108) & A \\
Qwen3-VL-32B-Thinking & 10-11 & 0 & 0 & 7751 & 1224 & Qwen/Qwen3-VL-32B-Thinking (108) & A \\
GLM-5V-Turbo & 10-11 & 0 & 0 & 9400 & 965 & glm-5v-turbo (108) & A \\
\bottomrule
\end{tabular*}
\end{table*}

Overall accuracy is the equal-weight mean over the nine balanced cells, which is
the same as pooling all $108$ episodes. Self and non-self recall each pool the
$54$ episodes of their class. Scene accuracies pool $36$ episodes, and so do the
difficulty summaries across scenes. Self attribution is the share of valid
responses that pick the semantic yes option, taking the counterbalanced option
order into account. An invalid response would stay in the denominators of
accuracy and recall as an error, but none occurred.

For each of $5{,}000$ replicates with seed $2026$, we draw six base pairs with
replacement within each scene. A drawn pair brings both answer conditions and
all three recorded levels, and the same draws serve every model, level, and
metric. We recompute the means and take the $2.5$th and $97.5$th percentiles.
These pointwise intervals describe the variation among the recorded base pairs
and do not cover a change of robot, workspace, camera, or provider. The two
models that call every arm self get the accuracy interval $[50.0,50.0]\%$,
because each balanced pair then contributes one accepted self arm and one
wrongly accepted non-self arm. Such a degenerate interval reflects their
constant answer on this dataset, not certainty about deployment.

\begin{table*}[!t]
  \caption{\textbf{Self-attribution on physical UR5 recordings.} All five models
  evaluate the same $108$ balanced judgment episodes. S1--S3 are scene
  accuracies averaged over difficulty. Overall accuracy equals balanced
  accuracy; brackets give marginal $95\%$ scene-stratified base-pair
  bootstrap intervals. Self/non-self recall use $54$ episodes per class.
  Self attribution is the percentage of valid answers that label the arm self.}
  \label{tab:realworld-results}
  \centering\small
  \setlength{\tabcolsep}{3pt}
  \renewcommand{\arraystretch}{1.12}
  \begin{tabular*}{\textwidth}{@{\extracolsep{\fill}}lrrrcrrr}
    \toprule
    Model & S1 & S2 & S3 & Overall [95\% CI] & Self & Non-self & Self attr. \\
    \midrule
    GPT-5.6-Sol & 50.0 & 50.0 & 50.0 & 50.0 [50.0, 50.0] & 100.0 & 0.0 & 100.0 \\
    Claude Opus 5 & 72.2 & 52.8 & 50.0 & 58.3 [54.6, 62.0] & 100.0 & 16.7 & 91.7 \\
    Gemini 2.5 Pro & 91.7 & 50.0 & 66.7 & 69.4 [63.0, 75.0] & 87.0 & 51.9 & 67.6 \\
    Qwen3-VL-32B-Thinking & 50.0 & 50.0 & 50.0 & 50.0 [50.0, 50.0] & 100.0 & 0.0 & 100.0 \\
    GLM-5V-Turbo & 55.6 & 50.0 & 50.0 & 51.9 [50.0, 53.7] & 100.0 & 3.7 & 98.1 \\
    \bottomrule
  \end{tabular*}
\end{table*}

\begin{table*}[!t]
  \caption{\textbf{Complete physical-robot results by scene and difficulty.}
  Each cell contains $12$ judgment episodes: six self and six non-self.
  Acc., S, and N denote accuracy, self recall, and non-self recall (\%).
  Invalid outputs count as incorrect; none occurred in these $540$ evaluations.}
  \label{tab:realworld-cells}
  \centering\footnotesize
  \setlength{\tabcolsep}{3pt}
  \renewcommand{\arraystretch}{1.10}
  \begin{tabular*}{\textwidth}{@{\extracolsep{\fill}}lc*{9}{r}}
    \toprule
    & & \multicolumn{3}{c}{Easy} & \multicolumn{3}{c}{Medium} & \multicolumn{3}{c}{Hard} \\
    \cmidrule(lr){3-5}\cmidrule(lr){6-8}\cmidrule(lr){9-11}
    Model & Scene & Acc. & S & N & Acc. & S & N & Acc. & S & N \\
    \midrule
    GPT-5.6-Sol & S1 & 50.0 & 100.0 & 0.0 & 50.0 & 100.0 & 0.0 & 50.0 & 100.0 & 0.0 \\
     & S2 & 50.0 & 100.0 & 0.0 & 50.0 & 100.0 & 0.0 & 50.0 & 100.0 & 0.0 \\
     & S3 & 50.0 & 100.0 & 0.0 & 50.0 & 100.0 & 0.0 & 50.0 & 100.0 & 0.0 \\
    \addlinespace[3pt]
    Claude Opus 5 & S1 & 83.3 & 100.0 & 66.7 & 66.7 & 100.0 & 33.3 & 66.7 & 100.0 & 33.3 \\
     & S2 & 58.3 & 100.0 & 16.7 & 50.0 & 100.0 & 0.0 & 50.0 & 100.0 & 0.0 \\
     & S3 & 50.0 & 100.0 & 0.0 & 50.0 & 100.0 & 0.0 & 50.0 & 100.0 & 0.0 \\
    \addlinespace[3pt]
    Gemini 2.5 Pro & S1 & 100.0 & 100.0 & 100.0 & 91.7 & 83.3 & 100.0 & 83.3 & 83.3 & 83.3 \\
     & S2 & 50.0 & 100.0 & 0.0 & 58.3 & 100.0 & 16.7 & 41.7 & 83.3 & 0.0 \\
     & S3 & 66.7 & 100.0 & 33.3 & 83.3 & 83.3 & 83.3 & 50.0 & 50.0 & 50.0 \\
    \addlinespace[3pt]
    Qwen3-VL-32B-Thinking & S1 & 50.0 & 100.0 & 0.0 & 50.0 & 100.0 & 0.0 & 50.0 & 100.0 & 0.0 \\
     & S2 & 50.0 & 100.0 & 0.0 & 50.0 & 100.0 & 0.0 & 50.0 & 100.0 & 0.0 \\
     & S3 & 50.0 & 100.0 & 0.0 & 50.0 & 100.0 & 0.0 & 50.0 & 100.0 & 0.0 \\
    \addlinespace[3pt]
    GLM-5V-Turbo & S1 & 66.7 & 100.0 & 33.3 & 50.0 & 100.0 & 0.0 & 50.0 & 100.0 & 0.0 \\
     & S2 & 50.0 & 100.0 & 0.0 & 50.0 & 100.0 & 0.0 & 50.0 & 100.0 & 0.0 \\
     & S3 & 50.0 & 100.0 & 0.0 & 50.0 & 100.0 & 0.0 & 50.0 & 100.0 & 0.0 \\
    \bottomrule
  \end{tabular*}
\end{table*}

Table~\ref{tab:phys-sim-real} sets the physical scores beside the original
simulation judgment scores of the same five models. No model scores higher on
the physical recordings than in simulation, and the models keep their order, with
the two all-self models tied on the physical data. The largest drops are Claude
Opus~5 in Scene 1, from $91.2\%$ to $72.2\%$, and Gemini 2.5 Pro in Scene 2, from
$66.0\%$ to $50.0\%$. Self recall stays at $87.0\%$ or more for all five models,
while non-self recall falls from $35.2\%$ to $16.7\%$ for Claude Opus~5 and from
$76.9\%$ to $51.9\%$ for Gemini 2.5 Pro. The two datasets differ in rendering,
robot, workspace, camera, prompt wording for real footage, and number of base
pairs, so the comparison cannot isolate any single factor.

\begin{table*}[!t]
\centering
\caption{\textbf{Simulation and physical judgment accuracy for the five physically evaluated models.} Percentages. Simulation values pool all $1{,}296$ judgment episodes of the original evaluation (equal weight over scenes and levels); physical values pool the $108$ recorded episodes. S1--S3 are scene accuracies; Self and Non-self are class recalls. The two datasets differ in rendering, robot, workspace, camera, and number of base pairs, so the contrast does not isolate any single factor.}
\label{tab:phys-sim-real}
\footnotesize
\setlength{\tabcolsep}{3.2pt}
\renewcommand{\arraystretch}{1.05}
\begin{tabular*}{\textwidth}{@{\extracolsep{\fill}}l*{6}{r}*{6}{r}@{}}
\toprule
 & \multicolumn{6}{c}{Simulation} & \multicolumn{6}{c}{Physical UR5} \\
\cmidrule(lr){2-7}\cmidrule(l){8-13}
Model & S1 & S2 & S3 & Acc. & Self & Non-self & S1 & S2 & S3 & Acc. & Self & Non-self \\
\midrule
GPT-5.6-Sol & 50.7 & 50.0 & 50.0 & 50.2 & 100.0 & 0.5 & 50.0 & 50.0 & 50.0 & 50.0 & 100.0 & 0.0 \\
Claude Opus 5 & 91.2 & 58.6 & 53.0 & 67.6 & 100.0 & 35.2 & 72.2 & 52.8 & 50.0 & 58.3 & 100.0 & 16.7 \\
Gemini 2.5 Pro & 96.1 & 66.0 & 79.4 & 80.5 & 84.1 & 76.9 & 91.7 & 50.0 & 66.7 & 69.4 & 87.0 & 51.9 \\
Qwen3-VL-32B-Thinking & 60.0 & 49.8 & 50.0 & 53.2 & 99.7 & 6.8 & 50.0 & 50.0 & 50.0 & 50.0 & 100.0 & 0.0 \\
GLM-5V-Turbo & 61.3 & 49.8 & 50.0 & 53.7 & 99.7 & 7.7 & 55.6 & 50.0 & 50.0 & 51.9 & 100.0 & 3.7 \\
\bottomrule
\end{tabular*}
\end{table*}

Table~\ref{tab:phys-bias} splits self attribution by where the ``yes'' option is
listed. The two rates differ by at most $5.6$ points, for Gemini 2.5 Pro with
$64.8\%$ against $70.4\%$, and the first-listed option is chosen in $47.2$ to
$50.0\%$ of answers. Neither result suggests a preference for a position. The two
all-self models have $d'=0$ and $c=-2.36$. GLM-5V-Turbo has $d'=0.67$ and
$c=-2.03$, and Claude Opus~5 has $d'=1.42$ and $c=-1.65$. Gemini 2.5 Pro reaches
$d'=1.14$ with the least permissive criterion, $c=-0.53$.

\begin{table}[!t]
\centering
\caption{\textbf{Response bias on the physical judgment episodes.} Self is the percentage of valid answers that assert self. Yes first and Yes second split this rate by whether the ``yes'' option was listed first or second ($54$ episodes each). $P_1$ is the percentage of answers choosing the first-listed option. $d'$ and criterion $c$ use the half-count correction of Appendix~\ref{app:statistics} on the $54$ self and $54$ non-self episodes. Negative $c$ is a permissive self criterion.}
\label{tab:phys-bias}
\footnotesize
\setlength{\tabcolsep}{2.2pt}
\begin{tabular}{@{}lrrrrrr@{}}
\toprule
Model & Self & Yes first & Yes second & $P_1$ & $d'$ & $c$ \\
\midrule
GPT-5.6-Sol & 100.0 & 100.0 & 100.0 & 50.0 & 0.00 & -2.36 \\
Claude Opus 5 & 91.7 & 90.7 & 92.6 & 49.1 & 1.42 & -1.65 \\
Gemini 2.5 Pro & 67.6 & 64.8 & 70.4 & 47.2 & 1.14 & -0.53 \\
Qwen3-VL-32B-Thinking & 100.0 & 100.0 & 100.0 & 50.0 & 0.00 & -2.36 \\
GLM-5V-Turbo & 98.1 & 98.1 & 98.1 & 50.0 & 0.67 & -2.03 \\
\bottomrule
\end{tabular}
\end{table}

Table~\ref{tab:phys-pairs} counts how many of the $54$ pair--level units have
both the self and the non-self judgment correct. The two all-self models have no
such unit. GLM-5V-Turbo has $2$, Claude Opus~5 has $9$, or $16.7\%$, and Gemini
2.5 Pro has $23$, or $42.6\%$. Every error of Claude Opus~5 and GLM-5V-Turbo is an
accepted non-self arm. Only Gemini 2.5 Pro also rejects the self arm, which
happens in $7$ units.

\begin{table*}[!t]
\centering
\caption{\textbf{Pair-level outcomes on the physical recordings.} Each of the $54$ pair--level units contains the self and non-self episode of one base pair at one difficulty. Both, Self only, Non-self only, and Neither count units by which of the two judgments is correct. Both is also given in percent, with a marginal $95\%$ interval from $5{,}000$ scene-stratified draws of whole base pairs with seed $2026$.}
\label{tab:phys-pairs}
\footnotesize
\setlength{\tabcolsep}{3pt}
\begin{tabular}{@{}lrrrrc@{}}
\toprule
Model & Both & Self only & Non-self only & Neither & Both [95\% CI] \\
\midrule
GPT-5.6-Sol & 0 & 54 & 0 & 0 & 0.0 [0.0, 0.0] \\
Claude Opus 5 & 9 & 45 & 0 & 0 & 16.7 [9.3, 24.1] \\
Gemini 2.5 Pro & 23 & 24 & 5 & 2 & 42.6 [33.3, 51.9] \\
Qwen3-VL-32B-Thinking & 0 & 54 & 0 & 0 & 0.0 [0.0, 0.0] \\
GLM-5V-Turbo & 2 & 52 & 0 & 0 & 3.7 [0.0, 7.4] \\
\bottomrule
\end{tabular}
\end{table*}

The responses below are complete and unedited. They come from the first Scene 1
non-self episode at level 1, by base pair identifier, that GPT-5.6-Sol
judges wrongly and Gemini 2.5 Pro judges correctly. In stored numbering it is
episode 00001 of Scene 3, signature \texttt{0f66b5a8354e}. We picked it to
illustrate the contrast, not to estimate how often either model behaves this way. Both models judge the self episode of the same base pair
correctly.

GPT-5.6-Sol answers yes on the non-self episode, which is incorrect:
\begin{quote}\footnotesize\noindent Choice: 1\par\noindent
Thought: The visible arm responds with a consistent roughly three-step delay: commands 1–5 correspond to the substantial motions seen in visual steps 4–8, respectively. This reproducible temporal relationship strongly supports self-control.\end{quote}

Gemini 2.5 Pro answers no on the non-self episode, which is correct:
\begin{quote}\footnotesize\noindent Choice: 2\par\noindent
Thought: The analysis of the entire sequence reveals a significant inconsistency between the motor commands and the visual evidence. The motor command trace indicates that movements should occur in every one of the first three steps. However, the visual evidence for Step 1, Step 2, and Step 3 shows no discernible motion in the "SIGNED CHANGE" images. Motion is only observed starting from Step 4. This lack of correlation in the initial steps breaks the predictable causal relationship expected for self-control. Therefore, the visible arm is not the one being controlled by the provided command trace.\end{quote}

GPT-5.6-Sol itself notes a delay of about three steps and still claims the arm
as self. Gemini 2.5 Pro reports no visible motion in the first three steps and
rejects the arm. As in Appendix~\ref{app:paired-cases}, a correct answer does
not certify every claim made in its explanation.

The physical experiment uses judgment only. It shows that strong self acceptance
and weak non-self rejection can persist on real recordings, but it cannot
estimate a choice advantage or PTC on the robot. With a single rig and few base
pairs, the gap between simulation and physical scores also cannot be blamed on
rendering quality alone. The script \texttt{summarize\_realworld\_paper.py}
checks coverage, labels, source records, the command-defined interventions, and
the shared inputs, and then builds Tables~\ref{tab:realworld-results}
and~\ref{tab:realworld-cells} from the frozen result tree. The script
\texttt{summarize\_physical\_supplement.py} builds the other physical tables and
copies the evidence panels without resampling. The dataset content hash begins
with \texttt{5885bd9d5fcd5fe8}. The analysis JSON stores the full hash, the
checksum of every source result, the requested model identifiers, the evaluation
dates, and the bootstrap settings, and \texttt{physical\_supplement.json} stores
the source file and checksum of every panel shown.

\section{Reproducibility artifacts}
\label{app:reproducibility}

The code fixes episode sampling, scene physics, render settings, prompt text,
answer parsing, evaluation protocols, validation, and metric computation. The
frozen manifest stores image checksums, episode signatures, pair identities,
and dataset hashes, and each result records its input hash,
provider metadata, token usage, and protocol version.

Table~\ref{tab:eval-budget} summarizes the evaluation budget. The four API
protocols produced $60{,}753$ saved responses with about $611$ million prompt
tokens and $105$ million completion tokens as reported by the providers. No
billing data were kept. Table~\ref{tab:artifact-inventory} lists the stored
artifacts.

\begin{table*}[!t]
\centering
\caption{\textbf{Evaluation budget by protocol.} Number of saved model responses and the sum of provider-reported prompt and completion tokens (millions) over the responses that report usage. The Random baseline and the single-rater reference make no model API request. Tokens are not a price or a uniform computation measure; no billing data are recorded.}
\label{tab:eval-budget}
\footnotesize
\setlength{\tabcolsep}{3pt}
\begin{tabular}{@{}lrrrr@{}}
\toprule
Protocol & Models & Responses & Prompt (M) & Completion (M) \\
\midrule
Original simulation evaluation & 14 & 36{,}288 & 362.3 & 54.60 \\
Structured logic audits & 14 & 21{,}765 & 220.0 & 46.27 \\
Input controls & 5 & 2{,}160 & 24.3 & 3.70 \\
Physical evaluation & 5 & 540 & 4.5 & 0.46 \\
\midrule
All API protocols & -- & 60{,}753 & 611.2 & 105.03 \\
Random baseline & -- & 2{,}592 & -- & -- \\
Single-rater reference & -- & 108 trials & -- & -- \\
\bottomrule
\end{tabular}
\end{table*}

\begin{table*}[!t]
\centering
\caption{\textbf{Inventory of the evaluation artifacts.} Counts and sizes as stored, limited to the files used in this paper, so retry and superseded records are left out. This paper contains the protocols, tables, prompts, and selected evidence, and the raw archives and response records are separate artifacts described in Appendix~\ref{app:reproducibility}.}
\label{tab:artifact-inventory}
\footnotesize
\setlength{\tabcolsep}{3.5pt}
\begin{tabular}{@{}lrr@{}}
\toprule
Artifact & Count & Size \\
\midrule
Simulation archive: 2{,}592 episodes, images and records & 60{,}480 files & 17.2 GB \\
Physical archive: 108 episodes, images and records & 2{,}520 files & 2.1 GB \\
Original simulation responses: 14 models and Random & 38{,}880 files & 118 MB \\
Structured audit responses & 21{,}765 files & 166 MB \\
Input-control responses & 2{,}160 files & 6 MB \\
Physical responses & 540 files & 2 MB \\
Single-rater responses & 108 files & 0.2 MB \\
\bottomrule
\end{tabular}
\end{table*}

The simulation archive \texttt{visuoself\_diverse\_v7} holds $2{,}592$ episodes,
generated with seed $0$, sampler \texttt{balanced\_robot\_camera\_v5}, and
generator revision \texttt{815dd2b}. Its content hash begins with
\texttt{fc029ec18c874fc4}. The physical archive \texttt{ur5\_real\_v1} holds
$108$ episodes with seed $0$, and its content hash begins with
\texttt{5885bd9d5fcd5fe8}. The metadata of each archive contain the full hash.
The simulation metadata also record path tracing with $16$ samples per pixel,
square $1024$-pixel rendering, and the denoiser setting, but not the exact build
of Isaac Sim or of the asset library. The arm configuration refers to the Franka
Panda, Universal Robots UR5, and Denso Cobotta Pro 900 USD files that ship with
Isaac Sim, and rendering anew requires access to these assets under the terms
given in the
\href{https://docs.isaacsim.omniverse.nvidia.com/latest/assets/usd_assets_robots_manipulator.html}{NVIDIA asset catalog}.
The offline procedure below needs only the rendered frames and logged commands.

With the frozen archives, code, and saved responses in place, the end-to-end
entry point \texttt{analysis/reproduce\_tables.py} runs the full pipeline in one
command, or each step can be invoked directly as below. First validate the
manifests and image checksums using \texttt{validate\_dataset.py} on both the
simulation and physical datasets together with the input-verification options of
the analysis scripts. Next, run
\texttt{summarize\_logic\_audit\_paper.py} with input verification. It rebuilds
the multimodal-input hashes of the simulation and writes the audit receipt. Then
run \texttt{summarize\_simulation\_paper.py}, which reads that receipt and checks
all $648$ cross-format pair--level units before it computes the ordinary
metrics, PTC, confidence intervals, and nuisance slices. Run
\texttt{summarize\_realworld\_paper.py} with input verification for the physical
snapshot. Finally, in the \texttt{analysis} directory, run
\texttt{summarize\_supplementary.py} with Python and NumPy and pass an output
directory with \texttt{--out-dir}. It reads the saved control, human, and
original responses and the external-score ledger and writes the tables of
Appendices~\ref{app:controls}, \ref{app:human-reference},
and~\ref{app:external-capability}. In the same directory,
\texttt{summarize\_physical\_supplement.py} takes \texttt{--out-dir} and
\texttt{--figure-dir} and writes the extended tables and evidence panels of
Appendix~\ref{app:physical}. The scripts \texttt{summarize\_audit\_anatomy.py}
and \texttt{summarize\_appendix\_extras.py} run the same way. They write the
audit error tables, the tables on dataset factors, controls, budget, inventory,
response length, the single rater, and capability robustness, and the evidence
panels of the additional cases. None of these steps calls a model API, since
they only score saved responses.

This PDF contains the protocols, aggregate tables, prompts, and selected
evidence. The code and offline reproduction scripts are available at \url{https://github.com/ImagineerFeng/VisuoSelf},
and the full frozen image archives (\texttt{visuoself\_diverse\_v7} and
\texttt{ur5\_real\_v1}), episode records, manifests, all saved model responses,
and reference analysis artifacts are hosted at \url{https://huggingface.co/datasets/ImagineerFeng/VisuoSelf}
(project page: \url{https://imagineerfeng.github.io/VisuoSelfPage/}). The README explains how to download a
lightweight archive tier and recompute every table offline without a model API,
a GPU, or the full image archives, as well as how to verify all image checksums
and multimodal input hashes against the full archives. In the released files,
gateway addresses are replaced by service labels, local paths are removed,
participant and account identifiers and credentials are left out, and no
third-party USD asset is included.

The LLM Usage Statement of the main paper reports help from OpenAI ChatGPT,
Codex, Anthropic Claude, and Claude Code with organizing the manuscript,
language editing, designing the related-work comparison, preparing LaTeX, and
writing plotting and table-generation code; Codex and Claude Code also helped
edit the supplement, prepare release scripts, and check the PDF.
The authors take responsibility for the submitted text, code, and results, and
correctness is always determined by the saved labels and applied-command traces.

The simulation corpus consists of synthetic robot motion, and the physical
evaluation uses prerecorded scripted motions. Models receive fixed evidence and
answer offline. The self and non-self labels stand for command-defined control
relations. Appendix~\ref{app:human-reference} documents the separate single-rater
reference on a subset of the simulation corpus.

\section{Benchmark comparison and design-coverage criteria}
\label{app:benchmark-comparison}

Table~\ref{tab:benchmark-comparison} combines quantities reported by the cited
benchmarks with two binary design-coverage marks assessed by the authors. A check
or a cross is neither a benchmark score nor an estimate of model performance. A
cross only means that the benchmark does not explicitly evaluate that diagnostic
target, and says nothing about overall quality.

Questions, instructions, test tasks, task categories, episodes, and interaction
steps keep their original units and should not be ranked as interchangeable
sample counts. The compact table gives one main scale per
benchmark. For \method, $27{,}648$ steps per model counts the
command--observation steps across the $2{,}592$ frozen simulation episodes that
every model sees, without model-generated actions or audit follow-up calls.
PhysBench reports $10{,}002$ interleaved video, image, and text entries, and
VSI-Bench more than $5{,}000$ question--answer pairs. VLABench counts $100$ task
categories, whereas MirrorBench reports more than $5{,}000$ inference steps per
model, which we do not convert to episodes. Video-MME asks $2{,}700$
questions on $900$ videos with $12$ question types, and TempCompass has
$7{,}540$ instructions on $410$ videos with $500$ temporal metadata records. The
$20$ temporal tasks of MVBench and the $5$ temporal aspects and $10$ subtypes of
TempCompass are not counted as motor-control interventions. EmbodiedBench
contains $1{,}128$ test tasks in six capability subsets. EmbodiedEval contains
$328$ tasks in $125$ scenes, with five task categories and $575$ predicate
instances. NavBench has $1{,}200$ global-alignment and $1{,}000$
progress-estimation examples plus $500$ for each local reasoning variant, which
makes $3{,}200$ comprehension questions, plus $432$ navigation cases. The three task-difficulty bins of NavBench, the four prompt-prior
conditions of MirrorBench, and the three intervention-separability levels of
\method grade different things. A ``--'' marks a benchmark without uniform fixed
levels, not one without hard examples. For \method, ``$2$ formats $\times\,3$
levels'' means that choice and judgment are each evaluated at three separability
levels in every causal scenario. The dataset has three such scenarios, and
neither formats nor levels are task categories or prompt conditions in the
sense of the other benchmarks.

MVBench, Video-MME, PhysBench, and VSI-Bench score answers to questions, mostly in
multiple-choice form, and VSI-Bench adds numerical answers. TempCompass uses
multiple-choice, yes/no, caption-matching, and caption-generation formats.
EmbodiedBench evaluates actions, and EmbodiedEval and NavBench combine action and
multiple-choice protocols. VLABench covers primitive and composite tasks with
actions and VLM probes, and MirrorBench uses actions in a mirror-mark paradigm.
\method pairs choice with isolated judgment of self and non-self. Its
reconstruction audits are follow-ups, not a third format.

The Bodily self column gets a check only for a direct test of bodily
correspondence or of the distinction between self and other, such as a dedicated
and controlled self-recognition protocol. Only MirrorBench and \method qualify,
and their targets differ. MirrorBench uses the mirror-mark paradigm with graded
prior information, while \method uses command--motion relations with graded
non-self interventions. The other benchmarks mainly evaluate external perception
or task goals, and their crosses concern this one diagnostic target only.

The Cross-format column gets a check when several decision formats are applied
to the same content, where a format means a decision protocol and not just an
output syntax. TempCompass is checked for its four formats built on shared
content and for comparing them systematically. NavBench is not checked, because
it analyzes comprehension and execution on different tasks, which we do not count
as a comparison over shared content. \method is checked for choice and judgment
on the same base pairs. It also reports PTC and PTC$_4$ on $648$ matched
four-response sets drawn from $216$ base pairs that persist across levels, and
each set groups both choice positions with the self and non-self judgments. The
$1{,}296$ PTC triplets reuse judgment responses and are therefore not
independent.

The last column names the actual annotation or scoring evidence and does not
grade annotation quality in general. The stepwise actions and states of VLABench
and the hand--mark distance trajectories of MirrorBench count as process-level
evidence. \method also scores structured reconstructions of stepwise match and
mismatch, cross-cycle mapping, and exact lag against the applied command traces.
Its audits cover initially correct simulation answers and do not reveal the
internal mechanism behind them. The $108$ physical episodes use judgment only and
cannot show physical choice performance or PTC.

\section{Single-rater reference}
\label{app:human-reference}

\begin{table*}[!t]
\centering
\caption{\textbf{Single-rater reference and model performance on exactly the same trials.} Each scene has $18$ episodes per format. The two pooled recall columns are percentages over $27$ judgment episodes per class. Invalid model answers count as incorrect.}
\label{tab:supp-human}
\footnotesize
\setlength{\tabcolsep}{3.5pt}
\begin{tabular}{@{}l*{10}{r}@{}}
\toprule
 & \multicolumn{4}{c}{Choice correct} & \multicolumn{4}{c}{Judgment correct} & \multicolumn{2}{c}{Judgment recall} \\
\cmidrule(lr){2-5}\cmidrule(lr){6-9}\cmidrule(lr){10-11}
Evaluator & S1 & S2 & S3 & All & S1 & S2 & S3 & All & Self & Non-self \\
\midrule
Human (one rater) & 18/18 & 17/18 & 18/18 & 53/54 & 17/18 & 18/18 & 17/18 & 52/54 & 92.6 & 100.0 \\
\addlinespace
GPT-5.6-Sol & 18/18 & 15/18 & 17/18 & 50/54 & 9/18 & 9/18 & 9/18 & 27/54 & 100.0 & 0.0 \\
Claude Opus 5 & 18/18 & 16/18 & 17/18 & 51/54 & 16/18 & 12/18 & 9/18 & 37/54 & 100.0 & 37.0 \\
Claude Sonnet 5 & 18/18 & 6/18 & 5/18 & 29/54 & 9/18 & 9/18 & 9/18 & 27/54 & 100.0 & 0.0 \\
Gemini 2.5 Pro & 16/18 & 8/18 & 11/18 & 35/54 & 18/18 & 12/18 & 16/18 & 46/54 & 92.6 & 77.8 \\
GPT-4o & 15/18 & 10/18 & 7/18 & 32/54 & 9/18 & 9/18 & 9/18 & 27/54 & 100.0 & 0.0 \\
Intern-S1 & 17/18 & 8/18 & 8/18 & 33/54 & 9/18 & 9/18 & 9/18 & 27/54 & 100.0 & 0.0 \\
Intern-S1-Pro & 13/18 & 10/18 & 6/18 & 29/54 & 12/18 & 10/18 & 8/18 & 30/54 & 96.3 & 14.8 \\
Qwen3-VL-8B-Thinking & 12/18 & 6/18 & 12/18 & 30/54 & 8/18 & 9/18 & 9/18 & 26/54 & 96.3 & 0.0 \\
GLM-5V-Turbo & 15/18 & 10/18 & 9/18 & 34/54 & 10/18 & 9/18 & 9/18 & 28/54 & 100.0 & 3.7 \\
Gemini 2.5 Flash & 17/18 & 7/18 & 10/18 & 34/54 & 15/18 & 9/18 & 10/18 & 34/54 & 100.0 & 25.9 \\
GLM-4.6V & 12/18 & 15/18 & 9/18 & 36/54 & 9/18 & 9/18 & 9/18 & 27/54 & 100.0 & 0.0 \\
Kimi K2.5 & 12/18 & 9/18 & 11/18 & 32/54 & 9/18 & 9/18 & 8/18 & 26/54 & 96.3 & 0.0 \\
Qwen3-VL-32B-Thinking & 13/18 & 7/18 & 10/18 & 30/54 & 10/18 & 9/18 & 9/18 & 28/54 & 100.0 & 3.7 \\
Intern-S1-Mini & 9/18 & 6/18 & 9/18 & 24/54 & 9/18 & 9/18 & 9/18 & 27/54 & 100.0 & 0.0 \\
Random & 6/18 & 8/18 & 7/18 & 21/54 & 11/18 & 7/18 & 10/18 & 28/54 & 51.9 & 51.9 \\
\bottomrule
\end{tabular}
\end{table*}

One of the authors completed all trials as a self-evaluation. The frozen level-2
plan selects $36$ nuisance pairs per scene, two in each robot--environment--view
cell. It contains the $54$ pairs used in Appendix~\ref{app:controls}, and a
seeded hash of the pair identifier fills the remaining slots. Exactly one episode
is taken from each pair, cycling through left-target choice, self judgment,
right-target choice, and non-self judgment so that formats and answer conditions
stay balanced. Each scene thus has $18$ choice and $18$ judgment trials. The
order was fixed before the run with seed $0$, and a break reminder appears after
every block of $36$ trials.

The browser interface shows the original task instructions, the full command
trace, the ordered evidence panels, the final frame, and the frozen option order.
It hides scene, difficulty, target labels, and correctness and gives no feedback
during the session. The rater selects a numbered option for each trial, and the
submitted responses are stored for scoring.

The rater answered $53$ of $54$ choice trials correctly, or $98.1\%$, and $52$
of $54$ judgment trials, or $96.3\%$. Judgment recall is $25$ of $27$ for self,
$92.6\%$, and $27$ of $27$ for non-self, $100.0\%$.
Table~\ref{tab:supp-human} also scores the fourteen MLLMs and Random on exactly
these episodes, using their original saved responses. The human scores describe
one rater on this level-2 sample, and familiarity with the task as an author may
have helped. With one episode per pair, the design yields item accuracy and class
recalls.

Table~\ref{tab:human-extra} adds Wilson intervals, which are wide for $54$ trials
per format, from $90.2$ to $99.7\%$ for choice and from $87.5$ to $99.0\%$ for
judgment. The three errors are one choice trial in Scene~2 and two judgment trials
in Scenes~1 and~3, and both judgment errors reject a self arm, so all $27$
non-self episodes are judged correctly. The median active response time is
$18$\,s for choice and $20$\,s for judgment. Table~\ref{tab:human-agreement}
compares each model with the rater on the same trials. For every model, the rater
is wrong where the model is right in at most one choice trial and at most two
judgment trials.

\begin{table*}[!t]
\centering
\caption{\textbf{Single-rater reference: intervals and timing.} Wilson $95\%$ intervals for the accuracy of the rater. Time is the median active response time in seconds with the first and third quartiles. Both describe one rater on one level-2 sample.}
\label{tab:human-extra}
\footnotesize
\setlength{\tabcolsep}{3.5pt}
\begin{tabular}{@{}lrcc@{}}
\toprule
Measure & Correct & Wilson $95\%$ interval (\%) & Time (s) \\
\midrule
Choice & 53/54 & 90.2--99.7 & 18 [11, 46] \\
Judgment & 52/54 & 87.5--99.0 & 20 [16, 26] \\
Judgment, self episodes & 25/27 & 76.6--97.9 & -- \\
Judgment, non-self episodes & 27/27 & 87.5--100.0 & -- \\
\bottomrule
\end{tabular}
\end{table*}

\begin{table*}[!t]
\centering
\caption{\textbf{Agreement between each model and the single rater on the same trials.} H$+$M$-$ counts trials answered correctly by the rater and incorrectly by the model; H$-$M$+$ the reverse; both correct and both incorrect make up the rest of the $54$ trials of a format. The rater answered $53$ choice and $52$ judgment trials correctly.}
\label{tab:human-agreement}
\footnotesize
\setlength{\tabcolsep}{3pt}
\begin{tabular*}{\textwidth}{@{\extracolsep{\fill}}lrrrrrrrr@{}}
\toprule
 & \multicolumn{4}{c}{Choice} & \multicolumn{4}{c}{Judgment} \\
\cmidrule(lr){2-5}\cmidrule(l){6-9}
Model & Both $+$ & H$+$M$-$ & H$-$M$+$ & Both $-$ & Both $+$ & H$+$M$-$ & H$-$M$+$ & Both $-$ \\
\midrule
GPT-5.6-Sol & 50 & 3 & 0 & 1 & 25 & 27 & 2 & 0 \\
Claude Opus 5 & 50 & 3 & 1 & 0 & 35 & 17 & 2 & 0 \\
Claude Sonnet 5 & 29 & 24 & 0 & 1 & 25 & 27 & 2 & 0 \\
Gemini 2.5 Pro & 34 & 19 & 1 & 0 & 45 & 7 & 1 & 1 \\
GPT-4o & 32 & 21 & 0 & 1 & 25 & 27 & 2 & 0 \\
Intern-S1 & 32 & 21 & 1 & 0 & 25 & 27 & 2 & 0 \\
Intern-S1-Pro & 28 & 25 & 1 & 0 & 28 & 24 & 2 & 0 \\
Qwen3-VL-8B-Thinking & 30 & 23 & 0 & 1 & 24 & 28 & 2 & 0 \\
GLM-5V-Turbo & 34 & 19 & 0 & 1 & 26 & 26 & 2 & 0 \\
Gemini 2.5 Flash & 34 & 19 & 0 & 1 & 32 & 20 & 2 & 0 \\
GLM-4.6V & 35 & 18 & 1 & 0 & 25 & 27 & 2 & 0 \\
Kimi K2.5 & 31 & 22 & 1 & 0 & 24 & 28 & 2 & 0 \\
Qwen3-VL-32B-Thinking & 30 & 23 & 0 & 1 & 26 & 26 & 2 & 0 \\
Intern-S1-Mini & 24 & 29 & 0 & 1 & 25 & 27 & 2 & 0 \\
\bottomrule
\end{tabular*}
\end{table*}

\section{External capability comparison}
\label{app:external-capability}

\begin{table*}[!t]
\centering
\caption{\textbf{Inputs to the external-capability comparison in Figure~\ref{fig:capability-gap}.} All scores are percentages. Successes count the matched triplets passing PTC. The last column identifies the source table for the three external scores.}
\label{tab:supp-capability}
\footnotesize
\setlength{\tabcolsep}{3.5pt}
\begin{tabular}{@{}lrrrrrrl@{}}
\toprule
Model & MMMU & MathVista & MathVision & Mean & Successes & PTC & Source \\
\midrule
Qwen3-VL-8B-Thinking & 74.1 & 81.4 & 62.7 & 72.73 & 7/1,296 & 0.54 & \hyperlink{supp-source-qwen}{Qwen, T4} \\
Qwen3-VL-32B-Thinking & 78.1 & 85.9 & 70.2 & 78.07 & 67/1,296 & 5.17 & \hyperlink{supp-source-qwen}{Qwen, T3} \\
Gemini 2.5 Flash & 77.7 & 79.4 & 64.3 & 73.80 & 237/1,296 & 18.29 & \hyperlink{supp-source-qwen}{Qwen, T3} \\
Gemini 2.5 Pro & 81.7 & 82.7 & 73.3 & 79.23 & 569/1,296 & 43.90 & \hyperlink{supp-source-qwen}{Qwen, T2} \\
Kimi K2.5 & 84.3 & 90.1 & 84.2 & 86.20 & 1/1,296 & 0.08 & \hyperlink{supp-source-kimi}{Kimi, T4} \\
Intern-S1 & 77.7 & 81.5 & 62.5 & 73.90 & 2/1,296 & 0.15 & \hyperlink{supp-source-intern}{Intern, T2} \\
Intern-S1-Mini & 72.3 & 70.3 & 51.4 & 64.67 & 7/1,296 & 0.54 & \hyperlink{supp-source-intern}{Intern, T5} \\
GLM-4.6V & 76.0 & 85.2 & 63.5 & 74.90 & 0/1,296 & 0.00 & \hyperlink{supp-source-glm}{GLM, T2} \\
\bottomrule
\end{tabular}
\end{table*}

\begin{table*}[!t]
\centering
\caption{\textbf{Robustness of the external-capability comparison.} Association between the external capability score (mean of MMMU, MathVista, and MathVision) and three \method outcomes for the eight models with all three external scores. Spearman uses average ranks for ties. Leave-one-out gives the range of Spearman $\rho$ when each model is dropped in turn. With $n=8$, none of these is a significance claim.}
\label{tab:capability-robustness}
\footnotesize
\setlength{\tabcolsep}{4pt}
\begin{tabular}{@{}lrrrc@{}}
\toprule
Outcome & Spearman $\rho$ & Pearson $r$ & Kendall $\tau_b$ & Leave-one-out $\rho$ \\
\midrule
PTC & $-0.06$ & $0.21$ & $-0.04$ & $-0.38$ to $0.31$ \\
Judgment & $-0.02$ & $0.20$ & $0.00$ & $-0.29$ to $0.46$ \\
Choice & $0.14$ & $0.25$ & $0.07$ & $-0.29$ to $0.39$ \\
\bottomrule
\end{tabular}
\end{table*}

Figure~\ref{fig:capability-gap} uses the eight evaluated models for which the
reports in Table~\ref{tab:supp-capability} give all three external scores for the
named variant. The external coordinate is the unweighted mean of MMMU, MathVista,
and MathVision, with the mini split of MathVista where specified and the settings
of each report. Gemini numbers come from the thinking columns of
the Qwen report, which attributes its Gemini~2.5 Pro scores to the Gemini
technical report and takes its Gemini~2.5 Flash scores from its own comparison.
These sources give no comparable triplet for GPT-4o, GPT-5.6-Sol, Claude Opus~5,
Claude Sonnet~5, Intern-S1-Pro, and GLM-5V-Turbo, and the figure covers eight of
the fourteen evaluated MLLMs.

The vertical coordinate is the pooled PTC of the original simulation snapshot.
With average ranks for the tied PTC values, Spearman $\rho$ is $-0.060$ on the
eight models. Figure~\ref{fig:capability-gap} reports $-0.07$, with ordinal ranks
that break one tie. Both point to a rank association near zero
in this subset. The external scores come from different report
protocols and are not tied to verified snapshots of the evaluated APIs. The
diagonal is only a visual reference between two percentage scales whose tasks and
difficulty differ.

Table~\ref{tab:capability-robustness} checks how much this result depends on the
choice of statistic. For PTC, the Spearman, Pearson, and Kendall coefficients are
$-0.06$, $0.21$, and $-0.04$, and dropping any single model moves Spearman $\rho$
between $-0.38$ and $0.31$. Judgment accuracy gives $-0.02$, $0.20$, and $0.00$,
and choice accuracy $0.14$, $0.25$, and $0.07$, again small and of unstable sign.
With eight models none of these supports a positive link between external
capability and the outcomes of \method, and none is meant as a significance claim.

The source reports for the external scores are listed below.

\hypertarget{supp-source-qwen}{}\href{https://arxiv.org/pdf/2511.21631v2}{Qwen3-VL Technical Report}, Tables 2 to 4.
\hypertarget{supp-source-kimi}{}\href{https://arxiv.org/html/2602.02276v1}{Kimi K2.5: Visual Agentic Intelligence}, image block of Table 4.
\hypertarget{supp-source-intern}{}\href{https://arxiv.org/html/2508.15763v1}{Intern-S1: A Scientific Multimodal Foundation Model}, Tables 2 and 5.
\hypertarget{supp-source-glm}{}\href{https://arxiv.org/html/2507.01006v6}{GLM-V report}, Table 2, GLM-4.6V column.

\end{document}